\documentclass[10pt,twocolumn,letterpaper]{article}

\usepackage[pagenumbers]{cvpr}

\usepackage{cuted}
\usepackage{caption}
\usepackage{tikz}
\usetikzlibrary{arrows.meta,positioning,calc}
\usepackage{amsthm}
\usepackage{algorithm}
\usepackage{algpseudocode}
\usepackage{multirow}
\usepackage{makecell}
\usepackage{pifont}
\usepackage{microtype}

\newtheorem{theorem}{Theorem}
\newtheorem{proposition}{Proposition}
\theoremstyle{remark}

\newcommand{\cmark}{\ding{51}}
\newcommand{\xmark}{\ding{55}}
\newcommand{\ba}{\mathbf{a}}
\newcommand{\gb}{\bar\gamma}

\definecolor{cvprblue}{rgb}{0.21,0.49,0.74}
\usepackage[pagebackref,breaklinks,colorlinks,allcolors=cvprblue]{hyperref}

\def\confName{CVPR}
\def\confYear{2027}

\title{DIAL: Diffusion Post-Training for Inference-Time Adjustable Alignment\\by Reward Importance and Strength}

\author{Masato Ishii \qquad Akio Hayakawa \qquad Takashi Shibuya \qquad Yuki Mitsufuji\\
Sony Group Corporation\\
{\tt\small \{Masato.A.Ishii, Akio.Hayakawa, Takashi.Tak.Shibuya, Yuhki.Mitsufuji\}@sony.com}}

\begin{document}

\maketitle
\begin{strip}
\centering
\vspace{-1.6em}
\includegraphics[width=\linewidth]{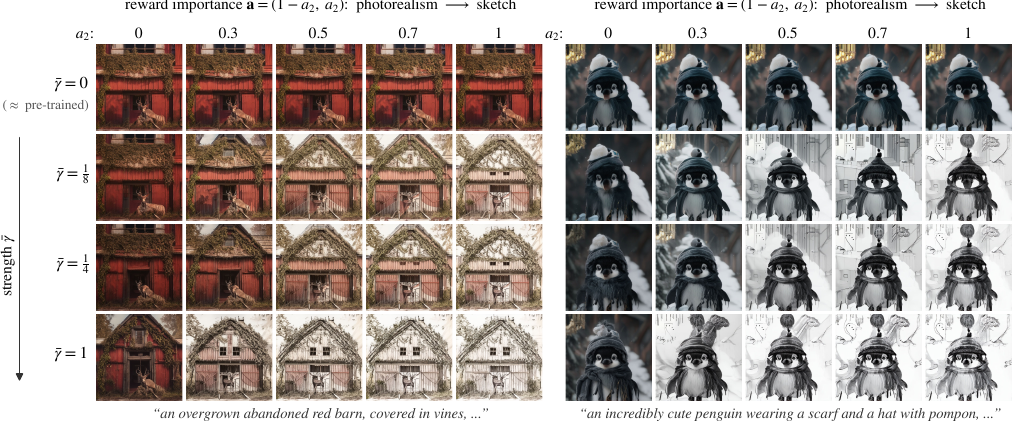}
\captionsetup{hypcap=false}
\captionof{figure}{\textbf{Samples of a single DIAL model.} One text-to-image
model takes the reward importance \(\ba\)
(columns, from photorealism to sketch) and the strength \(\gb\in[0,1]\) (rows)
as inputs. The images of each prompt share the seed. At \(\gb=0\), the model
stays close to the pre-trained model for every \(\ba\). As \(\gb\) increases,
the outputs become more specialized to the reward specified by \(\ba\).}
\captionsetup{hypcap=true}
\label{fig:teaser}
\vspace{-0.4em}
\end{strip}

\begin{abstract}
Reward fine-tuning adapts a diffusion model to rewards combined with fixed
weights and to a fixed degree of specialization. However, both are preferences
that vary with the user and the prompt in practice. We present DIAL (\textbf{D}iffusion post-training for \textbf{I}nference-time
\textbf{A}djustable a\textbf{L}ignment), an online method that learns a single
model conditioned on two controls chosen at inference time. The reward importance weights the rewards, and the strength sets how far the model departs from the pre-trained model. To this end, we modify an existing online reinforcement learning method in three ways. We reparameterize its objective so that the model can also be trained at zero strength, compute the reward scale once from the pre-trained
model, and anchor the trained model to the pre-trained one. We theoretically show that, with these modifications, each pair of control values specifies a stationary policy of training. Moreover, for small strengths, the distribution that maximizes the weighted reward under a KL penalty toward the pre-trained model approximately satisfies the stationary condition, and a larger strength corresponds to a weaker penalty. Experiments on
text-to-image and video-to-audio generation show that the two controls change the samples as intended. At full strength, the model is
competitive with dedicated multi-reward methods.
\end{abstract}

\section{Introduction}
\label{sec:intro}

Reward-based alignment has become a standard step in building diffusion
and flow models. For this purpose, various methods have been proposed, such as reinforcement
learning
\cite{black2024ddpo,fan2023dpok,liu2025flowgrpo,xue2025dancegrpo,zheng2026diffusionnft},
reward backpropagation
\cite{xu2023imagereward,clark2024draft,domingoenrich2025adjoint},
and preference optimization \cite{wallace2024diffusiondpo}. However, these methods produce a model specialized for a single objective. When several rewards are optimized, they are combined with
weights fixed at training time, and the degree of specialization is fixed as
well. In practice, both are preferences rather than constants. Rewards often
conflict, for example photorealism versus a sketch style in text-to-image
generation, and the desired trade-off depends on the user and the prompt. Moreover, strong specialization toward
imperfect reward models causes over-optimization and reward hacking
\cite{gao2023overoptimization,clark2024draft,zhang2024confronting}. How far the
model should move from the pre-trained model is therefore itself a choice for the user. With current methods, changing either choice
requires post-training again.

Existing approaches to inference-time control address only part of this
problem. Weight interpolation \cite{rame2023rewardedsoups}, model blending
\cite{cheng2026diffusionblend}, and sampling-time combinations of a base and a
fine-tuned model \cite{jin2025rlg,liu2024dera} require separately fine-tuned
models.
They need a large memory and, in many cases, extra
network evaluations at every sampling step. Preference-conditioned training learns a
single model that takes the reward importance as input
\cite{jang2025mcdpo,golan2026paretoslider}, but its strength is fixed at
training time. For language models, conditioned language policies also control the degree of
specialization \cite{wang2024clp}. For online reinforcement learning of diffusion models,
however, no existing method makes the stationary policy of training depend on the strength as well as the reward importance.

We propose DIAL (\textbf{D}iffusion post-training for \textbf{I}nference-time
\textbf{A}djustable a\textbf{L}ignment), an online method built on DiffusionNFT
\cite{zheng2026diffusionnft}. DIAL
learns a single model conditioned on two control variables
(\cref{fig:teaser}). The reward importance gives the relative weight of each reward. On the other hand, the strength, a value from 0 to 1, sets how strongly the model specializes toward the weighted reward.
Both are chosen at inference time, and generation needs only one network
evaluation per sampling step.

Unlike prior preference-conditioned models, DIAL is designed so that both controls are theoretically grounded. To this end, we modify
DiffusionNFT in three ways.
\begin{enumerate}[label=(\arabic*)]
    \item We reparameterize its objective so that the loss can be computed correctly even at zero strength.
    \item We identify a requirement for this theoretically grounded control, which prior methods overlook. Specifically, the reward normalization must not depend on the policy being
    trained. The within-group normalization of widely used reinforcement learning
    frameworks, including DiffusionNFT, violates this requirement. We therefore compute the reward scale from the
    pre-trained model and freeze it before training.
    \item We add an anchor, a loss term that pulls the model toward the pre-trained model. Prior work uses such a term as a regularizer \cite{fan2025orwcfm,zhu2026diffusion,golan2026paretoslider}. In DIAL, however, it also lets the strength set the degree of specialization. Without it, the strength changes only how fast the model
    specializes during training, not how strongly it specializes at inference.
\end{enumerate}
With these changes, we theoretically show that each pair of control values specifies a stationary policy of training. In particular, for small strengths, the pre-trained distribution tilted by the weighted reward, with a tilt proportional to the strength, approximately satisfies the stationary condition.

Our contributions are as follows:
\begin{itemize}
    \item We propose DIAL, an online post-training method that learns a single
    diffusion model conditioned on the reward importance and the strength. Its
    loss is simple, and zero strength approximately recovers the
    pre-trained model.
    \item We derive the stationary condition of training for every strength
    and show that, for small strengths, the tilted distribution above
    approximately satisfies it. It maximizes the weighted reward under a
    penalty for moving away from the pre-trained model, with a penalty weight inversely proportional to the strength. We also show that this property requires a reward
    scale that does not depend on the policy. In contrast, with the within-group
    normalization of prior work, the effective strength drifts as the policy
    specializes.
    \item Experiments on text-to-image and video-to-audio generation show that
    one DIAL model at full strength is competitive with the latest
    preference-conditioned model \cite{golan2026paretoslider} and inference-time
    combinations of single-reward models,
and that increasing the strength raises the rewards continuously. At an equal target reward near full strength, DIAL keeps more of the pre-trained model's generation quality than the preference-conditioned model in text-to-image, and more of the other reward than all of them in video-to-audio.
\end{itemize}

\section{Related Work}
\label{sec:related}

\begin{table}[t]
\centering
\caption{\textbf{Inference-time control for \(K\)
rewards.} Diffusion Blend's strength is its weight \(\lambda\)
(\cref{sec:exp_setup}). NFE: network evaluation.}
\label{tab:glance}
\footnotesize
\setlength{\tabcolsep}{1.9pt}
\begin{tabular}{lcccc}
\toprule
Method & \makecell{Fine-tuned\\models} & \makecell{Importance\\at test} & \makecell{Strength\\at test} & \makecell{NFEs\\per step}\\
\midrule
Single-reward fine-tuning & 1 per setting & \xmark & \xmark & 1\\
Rewarded Soups \cite{rame2023rewardedsoups} & \(K\) & \cmark & \xmark & 1\textsuperscript{\(\dagger\)}\\
Diffusion Blend \cite{cheng2026diffusionblend} & \(K\) & \cmark & \cmark & \(K{+}1\)\\
ParetoSlider \cite{golan2026paretoslider} & 1 & \cmark & \xmark & 1\\
\textbf{DIAL (ours)} & 1 & \cmark & \cmark & 1\\
\bottomrule
\multicolumn{5}{l}{\scriptsize\textsuperscript{\(\dagger\)}after re-merging the weights for each \(\ba\).}
\end{tabular}
\end{table}

\paragraph{Reward fine-tuning of diffusion models.}
Policy-gradient methods treat the denoising process as a Markov decision
process \cite{black2024ddpo,fan2023dpok,liu2025flowgrpo,xue2025dancegrpo}.
DiffusionNFT \cite{zheng2026diffusionnft} instead contrasts positive and
negative generations on the forward process. Since it requires no likelihood computation and
supports any sampler, it is efficient and versatile. Other work backpropagates differentiable rewards
\cite{xu2023imagereward,clark2024draft}, adapts direct
preference optimization \cite{wallace2024diffusiondpo}, or regresses onto
reward-weighted samples \cite{lee2023aligning,fan2025orwcfm,xue2025awm,lee2026rsm}.
KL-regularized fine-tuning
\cite{korbak2022kl,uehara2024finetuning,domingoenrich2025adjoint} targets the
reward-tilted distribution, proportional to
\(\pi_{\mathrm{ref}}(x_0)\exp(\tau r(x_0))\), where \(\pi_{\mathrm{ref}}\) is the pre-trained distribution and \(1/\tau\), the weight of the KL penalty
toward it, sets the strength of fine-tuning. This target is theoretically appealing, since it is the optimal
trade-off between the reward and the closeness to \(\pi_{\mathrm{ref}}\).
Stochastic optimal control reaches this distribution only with a memoryless
noise schedule \cite{domingoenrich2025adjoint}. It has also been shown that one DiffusionNFT update tilts
the old policy exactly \cite{zhu2026diffusion}. In contrast, we show that, with a reference anchor, the tilted pre-trained distribution
approximately satisfies the stationary condition of DIAL's training for small strengths, with any sampler. Moreover, these methods train one model per
objective, whereas DIAL learns the whole family in one.

\paragraph{Multi-reward and controllable alignment.}
In text-to-image generation, Parrot \cite{lee2024parrot} aligns a model with
multiple rewards at a single Pareto-optimal trade-off, and ReCAST
\cite{chen2026recast} schedules per-reward weights over denoising steps.
Neither lets the user choose the reward importance at inference. Policies
conditioned on the reward importance allow this choice and can cover a Pareto
front with a single network \cite{abels2019dynamic,yang2019envelope}. For
language and diffusion models, Rewards-in-Context \cite{yang2024ric} conditions on reward targets.
Conditioned language policies \cite{wang2024clp} also condition on the KL
weight, but only for language models. MCDPO \cite{jang2025mcdpo} conditions Diffusion-DPO \cite{wallace2024diffusiondpo} on the reward
importance, but offline. The closest work, ParetoSlider
\cite{golan2026paretoslider}, conditions DiffusionNFT online. It normalizes
each reward within its rollout group and
regularizes toward the reference
model at a fixed coefficient. We differ in two respects. First, we add the strength as a control and
characterize the distribution that it sets (\cref{sec:tilt}). Second, we
freeze the reward scale at the reference model, so that the effective strength
and reward importance do not drift (\cref{sec:normalization}).

\paragraph{Inference-time control.}
Diffusion Blend \cite{cheng2026diffusionblend} fine-tunes one model per basis
reward and blends their denoising processes. It controls both the reward
importance and a KL-like strength,
but needs one network evaluation per reward plus one for the reference at every step to set both. Reinforcement learning guidance \cite{jin2025rlg} and decoding-time
realignment \cite{liu2024dera} combine a base and a fine-tuned model during
sampling to adjust the strength of a single objective, again at an extra
network evaluation per step. Sequential Monte Carlo \cite{kim2025das} samples
the tilted distribution without fine-tuning, at the cost of generating many
samples in parallel and evaluating their rewards.
Rewarded Soups \cite{rame2023rewardedsoups} merges models fine-tuned on different rewards to set the
reward importance, and scaling a LoRA adapter \cite{gandikota2024sliders} or interpolating with the pre-trained weights
\cite{wortsman2022wiseft} sets the strength.
Both work after training at one network evaluation per step, but they require one fine-tuned model per reward and
lack a theoretical guarantee on the resulting distribution.
Among the methods in \cref{tab:glance}, only DIAL takes both controls as inputs of one fine-tuned model.
\Cref{app:related} discusses additional related work.

\section{Background: DiffusionNFT}
\label{sec:prelim}

Diffusion \cite{ho2020ddpm,song2021score} and flow models
\cite{lipman2023flow,liu2023rectified} generate a sample by integrating a
velocity field from noise to data. DiffusionNFT \cite{zheng2026diffusionnft} is an online reinforcement learning
method for post-training these models. Let \(c\) be a condition, such as a text
prompt. Let \(v^{\mathrm{old}}\) be
the velocity field of the current data-collection policy with parameters
\(\theta_{\mathrm{old}}\), and \(\pi_{\mathrm{old}}(x_0\mid c)\) the
distribution that it generates. We use the rectified-flow forward process
\(x_t=(1-t)x_0+t\epsilon\) with \(\epsilon\sim\mathcal{N}(0,I)\) and
\(t\in[0,1]\), whose target velocity is \(v=\epsilon-x_0\). DiffusionNFT
represents a reward as an optimality probability
\(r(x_0,c)\in[0,1]\) and contrasts the positive distribution
\(\pi^+\propto r\,\pi_{\mathrm{old}}\) with \(\pi_{\mathrm{old}}\). The
difference between their velocity fields, multiplied by the posterior mean
reward \(\mathbb{E}_{\pi_{\mathrm{old}}}[r\mid x_t,c]\), is the reward-induced
guidance direction, which equals a scaled posterior covariance (\cref{app:posterior}),
\begin{equation}
\Delta(x_t,c,t)
=-\tfrac{1}{t}\operatorname{Cov}_{\pi_{\mathrm{old}}}\big(r(x_0,c),\,x_0\mid x_t,c\big).
\label{eq:delta_cov_main}
\end{equation}
It moves the predicted clean sample toward samples of higher reward.
DiffusionNFT trains a velocity model \(v_\theta\) with parameters \(\theta\)
through the implicit policies
\(v_\theta^\pm=(1\mp\beta)v^{\mathrm{old}}\pm\beta v_\theta\), where
\(\beta>0\) is a hyperparameter. It minimizes
\begin{equation}
\mathcal{L}_{\mathrm{NFT}}(\theta)=\mathbb{E}\big[r\|v_\theta^+-v\|^2
+(1-r)\|v_\theta^--v\|^2\big],
\label{eq:nft_loss}
\end{equation}
where the expectation is taken over \(c\), \(x_0\sim\pi_{\mathrm{old}}(\cdot\mid c)\),
\(t\), and \(\epsilon\). Under unlimited data and capacity and forward consistency, i.e., if \(v^{\mathrm{old}}\) is the velocity field of \(\pi_{\mathrm{old}}\) (\cref{app:forward_disc}), its minimizer is
\(v^{\mathrm{old}}+(2/\beta)\Delta\), which moves the old policy along the
guidance direction. After each round of optimization, the old parameters are
updated by an exponential moving average (EMA),
\(\theta_{\mathrm{old}}\leftarrow\eta\theta_{\mathrm{old}}+(1-\eta)\theta\),
with decay rate \(\eta\in[0,1)\). Since \(\beta\) is fixed in training, the degree of
specialization is fixed as well.

\section{Method}
\label{sec:method}

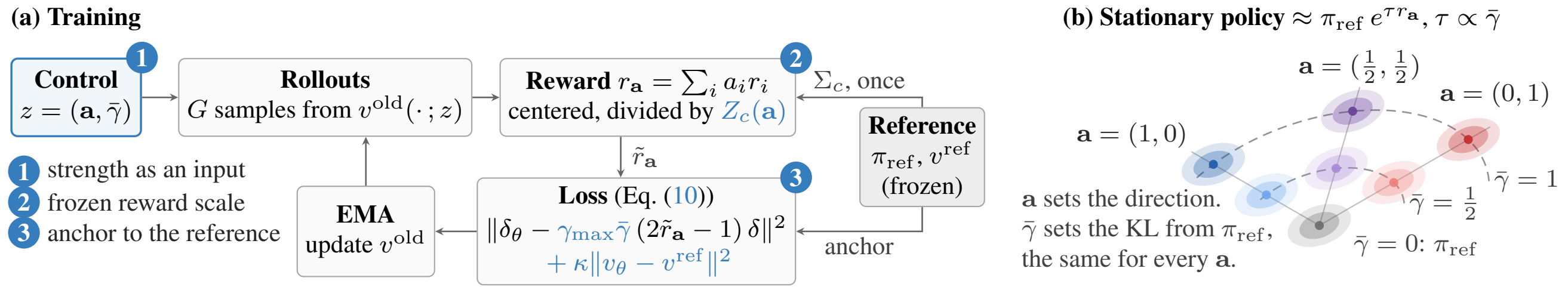
\begin{figure*}[t]
\centering
\definecolor{gHalf}{HTML}{6DA7EC}\definecolor{gOne}{HTML}{1C5CAB}\definecolor{refgray}{HTML}{6B6B6B}
\definecolor{rHalf}{HTML}{EF7F7A}\definecolor{rOne}{HTML}{C62828}\definecolor{pHalf}{HTML}{A98BD6}\definecolor{pOne}{HTML}{6A3D9A}
\begin{tikzpicture}[font=\footnotesize,
  box/.style={draw=black!35, rounded corners=2pt, line width=0.4pt, fill=black!2, align=center,
    inner sep=2.6pt, minimum height=0.86cm},
  new/.style={draw=cvprblue, line width=0.65pt, fill=cvprblue!7},
  arr/.style={-{Stealth[length=2.6pt,width=2.4pt]}, line width=0.5pt, black!60},
  badge/.style={circle, fill=cvprblue, text=white, font=\footnotesize\bfseries, inner sep=0pt, minimum size=10pt},
  lab/.style={font=\footnotesize, text=black!75, align=center},
  ptitle/.style={font=\footnotesize, anchor=base west, inner sep=0pt}]
\node[ptitle] at (0,1.5) {\textbf{(a) Training}};
\node[box, new, anchor=west] (z) at (0,0.7) {\textbf{Control}\\ \(z=(\ba,\gb)\)};
\node[box, anchor=west] (roll) at ([xshift=0.4cm]z.east) {\textbf{Rollouts}\\ \(G\) samples from \(v^{\mathrm{old}}(\cdot\,;z)\)};
\node[box, anchor=west] (rew) at ([xshift=0.3cm]roll.east) {\textbf{Reward} \(r_{\ba}=\sum_ia_ir_i\)\\ centered, divided by \textcolor{cvprblue}{\(Z_c(\ba)\)}};
\node[box, anchor=north east, minimum height=1.0cm] (loss) at ([yshift=-0.45cm]rew.south east) {\textbf{Loss} (\cref{eq:loss_option1})\\[1pt]
  \(\|\delta_\theta-\textcolor{cvprblue}{\gamma_{\max}\gb}\,(2\tilde r_{\ba}-1)\,\delta\|^2\)\\[1pt]
  \(\textcolor{cvprblue}{{}+\kappa\|v_\theta-v^{\mathrm{ref}}\|^2}\)};
\coordinate (emax) at ([xshift=0.45cm]roll.south);
\node[box, minimum height=1.0cm] (ema) at (emax |- loss) {\textbf{EMA}\\ update \(v^{\mathrm{old}}\)};
\coordinate (mid) at ($(rew.south)!0.5!(loss.north)$);
\node[box, fill=black!7, anchor=west] (ref) at ([xshift=0.7cm]rew.east |- mid) {\textbf{Reference}\\ \(\pi_{\mathrm{ref}}\), \(v^{\mathrm{ref}}\)\\ (frozen)};
\draw[arr] (z) -- (roll);
\draw[arr] (roll) -- (rew);
\coordinate (rl) at ([xshift=-0.3cm]rew.south);
\draw[arr] (rl) -- node[right, lab] {\(\tilde r_{\ba}\)} (rl |- loss.north);
\draw[arr] (loss) -- (ema);
\draw[arr] (ema) -- (emax);
\draw[arr] (ref.north) |- node[pos=0.75, above, lab, inner sep=1.5pt] {\(\Sigma_c\), once} (rew.east);
\draw[arr] (ref.south) |- node[pos=0.75, below, lab, inner sep=1.5pt] {anchor} (loss.east);
\node[badge] at (z.north east) {1};
\node[badge] at (rew.north east) {2};
\node[badge] at (loss.north east) {3};
\foreach \n/\t [count=\k] in {1/strength as an input, 2/frozen reward scale, 3/anchor to the reference} {
  \node[badge] (l\n) at (0.15,{-0.12-0.34*(\k-1)}) {\n};
  \node[anchor=west, font=\footnotesize, text=black!85, inner sep=1pt] at ([xshift=1pt]l\n.east) {\t};
}
\node[ptitle] at (11.65,1.5) {\textbf{(b) Stationary policy} \(\approx\pi_{\mathrm{ref}}\,e^{\tau r_{\ba}}\), \(\tau\propto\gb\)};
\begin{scope}[shift={(14.5,-0.72)}]
  \draw[black!42, densely dashed, line width=0.5pt, rotate=20] plot[domain=-9:124, samples=70, smooth] ({0.979*cos(\x)}, {0.580*sin(\x)});
  \draw[black!42, densely dashed, line width=0.5pt, rotate=20] plot[domain=-9:124, samples=70, smooth] ({1.958*cos(\x)}, {1.160*sin(\x)});
  \draw[black!25, line width=0.4pt] (0,0) -- (-1.417,0.818);
  \fill[gHalf, opacity=0.16, rotate around={20:(-0.587,0.339)}] (-0.587,0.339) ellipse (0.365 and 0.216);
  \fill[gHalf, opacity=0.32, rotate around={20:(-0.587,0.339)}] (-0.587,0.339) ellipse (0.230 and 0.136);
  \fill[gHalf, opacity=0.9] (-0.587,0.339) circle (0.05);
  \fill[gOne, opacity=0.16, rotate around={20:(-1.174,0.678)}] (-1.174,0.678) ellipse (0.365 and 0.216);
  \fill[gOne, opacity=0.32, rotate around={20:(-1.174,0.678)}] (-1.174,0.678) ellipse (0.230 and 0.136);
  \fill[gOne, opacity=0.9] (-1.174,0.678) circle (0.05);
  \node[lab, anchor=south east, inner sep=1pt, text=black!85] at (-1.417,0.818) {\(\ba=(1,0)\)};
  \draw[black!25, line width=0.4pt] (0,0) -- (0.448,1.535);
  \fill[pHalf, opacity=0.16, rotate around={20:(0.185,0.633)}] (0.185,0.633) ellipse (0.365 and 0.216);
  \fill[pHalf, opacity=0.32, rotate around={20:(0.185,0.633)}] (0.185,0.633) ellipse (0.230 and 0.136);
  \fill[pHalf, opacity=0.9] (0.185,0.633) circle (0.05);
  \fill[pOne, opacity=0.16, rotate around={20:(0.369,1.267)}] (0.369,1.267) ellipse (0.365 and 0.216);
  \fill[pOne, opacity=0.32, rotate around={20:(0.369,1.267)}] (0.369,1.267) ellipse (0.230 and 0.136);
  \fill[pOne, opacity=0.9] (0.369,1.267) circle (0.05);
  \node[lab, anchor=south, inner sep=1pt, text=black!85] at (0.448,1.535) {\(\ba=(\frac12,\frac12)\)};
  \draw[black!25, line width=0.4pt] (0,0) -- (1.892,1.093);
  \fill[rHalf, opacity=0.16, rotate around={20:(0.825,0.476)}] (0.825,0.476) ellipse (0.365 and 0.216);
  \fill[rHalf, opacity=0.32, rotate around={20:(0.825,0.476)}] (0.825,0.476) ellipse (0.230 and 0.136);
  \fill[rHalf, opacity=0.9] (0.825,0.476) circle (0.05);
  \fill[rOne, opacity=0.16, rotate around={20:(1.650,0.953)}] (1.650,0.953) ellipse (0.365 and 0.216);
  \fill[rOne, opacity=0.32, rotate around={20:(1.650,0.953)}] (1.650,0.953) ellipse (0.230 and 0.136);
  \fill[rOne, opacity=0.9] (1.650,0.953) circle (0.05);
  \node[lab, anchor=south, inner sep=1pt, text=black!85] at (1.95,1.27) {\(\ba=(0,1)\)};
  \fill[refgray, opacity=0.16, rotate around={20:(0.000,0.000)}] (0.000,0.000) ellipse (0.365 and 0.216);
  \fill[refgray, opacity=0.32, rotate around={20:(0.000,0.000)}] (0.000,0.000) ellipse (0.230 and 0.136);
  \fill[refgray, opacity=0.9] (0.000,0.000) circle (0.05);
  \node[lab, anchor=west, inner sep=1.5pt, text=black!75] at (1.879,0.491) {\(\gb=1\)};
  \node[lab, anchor=west, inner sep=1.5pt, text=black!75] at (0.939,0.245) {\(\gb=\frac12\)};
  \node[lab, anchor=west, inner sep=1pt, text=black!75] at (0.34,-0.22) {\(\gb=0\): \(\pi_{\mathrm{ref}}\)};

  \node[lab, anchor=south west, align=left, text=black!75] at (-3.42,-0.64) {\(\ba\) sets the direction.\\ \(\gb\) sets the KL from \(\pi_{\mathrm{ref}}\),\\ the same for every \(\ba\).};
\end{scope}
\end{tikzpicture}
\caption{\textbf{Overview of DIAL.} (a)~Training. Gray parts follow DiffusionNFT
(\cref{sec:prelim}), and blue parts are the three changes. (b)~Stationary policy
for each control (\cref{prop:tilt}), sketched for a Gaussian reference and
linear rewards. Dashed ellipses have equal KL from \(\pi_{\mathrm{ref}}\).}
\label{fig:method}
\end{figure*}

\Cref{fig:method} gives an overview of DIAL.

\subsection{Goal}
\label{sec:goal}

Given \(K\) rewards \(r_1,\ldots,r_K\) with \(r_i(x_0,c)\in[0,1]\), we learn a
conditional velocity model \(v_\theta(x_t,c,t;z)\) with control
\(z=(\ba,\gb)\). The reward importance \(\ba\) lies on the simplex and
defines the weighted reward \(r_{\ba}=\sum_ia_ir_i\). The normalized strength
\(\gb\in[0,1]\) sets how far the model moves from the reference \(v^{\mathrm{ref}}\), the pre-trained model where post-training starts. At \(\gb=0\), the model should recover \(v^{\mathrm{ref}}\), and
\(\gb=1\) gives the strongest specialization, fixed in training.

For each \(z\), our target is the reward-tilted distribution
\begin{equation}
\pi_{\ba}^{\tau}(x_0\mid c)\propto\pi_{\mathrm{ref}}(x_0\mid c)
\exp\!\big(\tau\,r_{\ba}(x_0,c)\big),\quad\tau\propto\gb,
\label{eq:target}
\end{equation}
where \(\tau\ge0\) is the inverse temperature. This family has the properties
expected from the two controls. At \(\tau=0\), it is the reference distribution.
As \(\tau\) grows, both the expected reward and the divergence from the reference
increase. Moreover, no distribution improves every reward over a member of the
family without diverging more from the reference (\cref{app:tilt_details}). By
the Gibbs variational principle \cite{korbak2022kl},
\(\pi_{\ba}^{\tau}\) is the solution of the KL-regularized reward maximization
\begin{equation}
\pi_{\ba}^{\tau}=\operatorname*{arg\,max}_{\pi}\Big\{\mathbb{E}_{\pi}[r_{\ba}]
-\tfrac{1}{\tau}\mathrm{KL}\big(\pi(\cdot\mid c)\,\|\,\pi_{\mathrm{ref}}(\cdot\mid c)\big)\Big\}.
\label{eq:klrl}
\end{equation}

In the rest of this section, we first modify DiffusionNFT so that its stationary policy becomes a velocity field set by \(\ba\) and \(\gb\) (\cref{sec:controlled,sec:normalization,sec:anchor}). Then, we show that the velocity field of \(\pi_{\ba}^{\tau}\) satisfies the stationary condition to first order in \(\tau\) (\cref{sec:tilt}). The former
alone gives a model that responds to the controls, and the latter gives the
theoretical support for what each control produces.

Simply feeding \(z\) to DiffusionNFT as an extra input fails
due to the following three problems. First, zero strength corresponds
to \(\beta\to\infty\), which \cref{eq:nft_loss} cannot handle. Second,
within-group normalization ties the effective strength to the policy being
trained, so that \(\gb\) alone no longer sets the strength at convergence. Third, the strength changes only how fast the model specializes, not
where training converges.
\Cref{sec:controlled,sec:normalization,sec:anchor} remove them one by one.

\subsection{Strength as an Input}
\label{sec:controlled}

To properly handle zero strength in the loss, we write the DiffusionNFT
strength as \(\gamma:=1/\beta\) and divide the loss in
\cref{eq:nft_loss} by \(\beta^2\), which leaves its minimizer unchanged. The
network receives the normalized value \(\gb:=\gamma/\gamma_{\max}\in[0,1]\) for
a fixed maximal strength \(\gamma_{\max}\), and we refer to \(\gb=1\) as full strength.
We define the velocity residuals
\begin{equation}
\delta_\theta^z=v_\theta(\cdot;z)-v^{\mathrm{old}}(\cdot;z),\quad
\delta^z=v-v^{\mathrm{old}}(\cdot;z).
\label{eq:residuals}
\end{equation}
The loss of a sample \(x_0\)
generated by the old policy under \(z\) then becomes
\begin{equation}
r_{\ba}\|\delta_\theta^z-\gamma\delta^z\|^2
+(1-r_{\ba})\|\delta_\theta^z+\gamma\delta^z\|^2.
\label{eq:controlled_nft}
\end{equation}
For \(\gamma>0\), this is DiffusionNFT up to a positive factor. At
\(\gamma=0\), it reduces to \(\|\delta_\theta^z\|^2\), which is minimized by \(v^{\mathrm{old}}\). Zero strength thus leaves the model
unchanged. Since the posterior covariance in \cref{eq:delta_cov_main} is linear
in the reward, the guidance direction of the weighted reward
decomposes as
\begin{equation}
\Delta_{\ba}^z=\textstyle\sum_{i=1}^{K}a_i\Delta_i^z,
\label{eq:linear_decomp}
\end{equation}
where \(\Delta_i^z\) is the direction of \(r_i\) under the
old policy for \(z\). The minimizer of \cref{eq:controlled_nft} is
\(v^{\mathrm{old}}+2\gamma\sum_ia_i\Delta_i^z\) (\cref{prop:per_iter}). Thus,
\(\ba\) sets the update direction, and \(\gb\) its size.

\subsection{A Policy-Independent Reward Scale}
\label{sec:normalization}

Since DiffusionNFT interprets a reward as a probability, raw scores must be
mapped to \(r_i\in[0,1]\) by fixed transformations. The weighted reward is then
centered within each rollout group and rescaled by a constant \(Z_c(\ba)>0\),
\begin{equation}
\tilde r_{\ba}
=\tfrac12+\tfrac12\operatorname{clip}\!\Big(
\tfrac{r_{\ba}(x_0,c)-\bar r_{\ba}^z(c)}{Z_c(\ba)},-1,1\Big),
\label{eq:normalization}
\end{equation}
where \(\bar r_{\ba}^z(c)\) is the mean over the \(G\) samples of the group
generated under \(z\). Centering does not change the update direction, because
a covariance is invariant to shifts of the reward. As a result, the effective
strength is \(\gamma/Z_c(\ba)\) (\cref{prop:normalization}). The stationary
analysis in \cref{sec:tilt} requires that \(Z_c(\ba)\) does \emph{not depend on
the policy being trained}. We therefore compute it from the reference model
before training,
\begin{equation}
Z_c(\ba)=\zeta\max\!\big(s_c(\ba),s_{\min}\big),\quad
s_c(\ba)=\operatorname{std}_{\pi_{\mathrm{ref}}}[r_{\ba}].
\label{eq:zc}
\end{equation}
Here, \(\zeta\ge1\) is the clipping width, and \(s_{\min}>0\) is a floor for
numerical stability. We compute \(s_c(\ba)=\sqrt{\ba^{\top}\Sigma_c\ba}\)
from the reward covariance \(\Sigma_c\) under
\(\pi_{\mathrm{ref}}(\cdot\mid c)\). A single estimate of \(\Sigma_c\) from
reference rollouts thus gives \(s_c(\ba)\) for every \(\ba\). Our experiments averaged \(\Sigma_c\) over 128 training prompts with 24 reference rollouts each (\cref{app:aggregation}). Up to \(\zeta\)
and the floor, this is within-group normalization of the weighted reward with only the scale \emph{frozen at the reference}.

The typical within-group normalization instead divides by the spread of the
current rollouts. As the policy specializes, this spread shrinks and the
effective strength grows. The temperature at convergence then
depends on the converged policy itself and no longer follows \(\gb\)
(\cref{app:within_group}). Normalizing each reward separately, as in
ParetoSlider, also shifts the effective reward importance toward the reward
that improves more (\cref{app:toy_results}).
Our policy-independent scale avoids both problems and keeps both controls theoretically grounded
(\cref{sec:tilt}), while it weakens the learning signal late in training.

\subsection{Anchor and Final Loss}
\label{sec:anchor}
\label{sec:final_loss}

So far, we have considered one round with a fixed old policy. In online training, however, the old policy is updated
after each round (\cref{sec:prelim}). With a hard update (\(\eta=0\)), unlimited capacity, large groups, and inactive clipping,
each round updates the model as
\(v^{(k+1)}=v^{(k)}+(\gamma/Z_c(\ba))\sum_ia_i\Delta_i^{z,(k)}\). This
iteration is stationary only where \(\sum_ia_i\Delta_i^{z,(k)}=0\), for every
\(\gamma>0\). The strength therefore cannot set where training converges. Moreover,
the \(\gb=0\) term ties the model only to its own EMA. Updates at \(\gb>0\) can
then leak into \(\gb=0\) through the shared parameters
(\cref{fig:toy_overview}a). We therefore anchor the model to the frozen
reference \(v^{\mathrm{ref}}(x_t,c,t)\), which does not take \(z\) as input,
with a weight \(\kappa>0\) that does not depend on \(z\). Up to a term that
does not depend on \(\theta\),
\(r\|\delta_\theta-\gamma\delta\|^2+(1-r)\|\delta_\theta+\gamma\delta\|^2\)
equals \(\|\delta_\theta-\gamma(2r-1)\delta\|^2\). The per-sample loss of DIAL is
\begin{equation}
\medmuskip=2mu\thickmuskip=2.5mu
\ell=\omega(\gb)\big[
\|\delta_\theta^z-\gamma_{\max}\gb(2\tilde r_{\ba}{-}1)\delta^z\|^2
+\kappa\|v_\theta-v^{\mathrm{ref}}\|^2\big],
\label{eq:loss_option1}
\end{equation}
with the anchor evaluated on the same \(x_t\). The first term regresses
\(v_\theta\) toward the old velocity, moved toward the sampled velocity by a
step \(\gamma_{\max}\gb(2\tilde r_{\ba}-1)\) linear in the reward.
The weight \(\omega(\gb)=1/(\gamma_{\max}\max(\gb,\gb_{\min}))\), with a floor \(\gb_{\min}\),
equalizes the gradient size across strengths. Since it also scales the
anchor, it keeps the optimum (\cref{prop:invariance}).

\begin{proposition}[Anchored optimum and stationary policy]
\label{prop:stationary}
Let \(\tilde\Delta^z\) be the direction induced by \(\tilde r_{\ba}\). Under
unlimited data and capacity, the pointwise minimizer of the expectation of
\cref{eq:loss_option1} over \(z\), \(c\), \(x_0\sim\pi_{\mathrm{old}}^z\), and
\(t\) is
\begin{equation}
v_{\theta^*}(\cdot;z)
=\frac{v^{\mathrm{old}}(\cdot;z)+2\gamma\tilde\Delta^z+\kappa v^{\mathrm{ref}}}{1+\kappa}.
\label{eq:anchored_opt}
\end{equation}
If the online iteration converges, so that
\(v^{\mathrm{old}}(\cdot;z)=v_{\theta^*}(\cdot;z)=:v^\infty(\cdot;z)\), then
\begin{equation}
v^{\infty}(\cdot;z)
=v^{\mathrm{ref}}+\frac{2\gamma}{\kappa}\tilde\Delta^{z,\infty}
=v^{\mathrm{ref}}+\frac{\gamma}{\kappa Z_c(\ba)}\sum_{i=1}^{K}a_i\Delta_i^{z,\infty},
\label{eq:stationary}
\end{equation}
where the directions are evaluated under the stationary policy, and the second
equality holds for large groups and inactive clipping (\cref{prop:normalization}).
\end{proposition}

The stationary policy now depends on \(\gamma/\kappa\). Different strengths
therefore lead to different stationary policies, and the one at \(\gb=0\) is
\(v^{\mathrm{ref}}\) for every \(\ba\) (proof in \cref{app:anchor}).

\subsection{Characterization of the Stationary Policy}
\label{sec:tilt}

We now show that the ideal solution of \cref{eq:klrl} satisfies the stationary condition of training to first order in \(\tau\). We compare the
stationary condition in \cref{eq:stationary} with the velocity field of
\(\pi_{\ba}^{\tau}\). Fix \(c\) and \(z\), and define the inverse temperature
\begin{equation}
\tau(z,c):=\frac{\gamma}{\kappa Z_c(\ba)}=\frac{\gamma_{\max}\gb}{\kappa Z_c(\ba)}.
\label{eq:tau}
\end{equation}

\begin{theorem}[Approximate stationarity of the KL-regularized optimum]
\label{prop:tilt}
Assume that \(v^{\mathrm{ref}}\) is the optimal velocity field of
\(\pi_{\mathrm{ref}}\). For every \(\tau\ge0\), the velocity field of the tilted
distribution satisfies
\begin{equation}
v^{\pi_{\ba}^{\tau}}
=v^{\mathrm{ref}}-\frac{\tau}{t}\operatorname{Cov}_{\pi_{\ba}^{\tau}}
\big(r_{\ba},x_0\mid x_t,c\big)+R_\tau,
\label{eq:tilt_velocity}
\end{equation}
with \(\|R_\tau\|\le\frac{\tau^2}{2t}\sup_{u\in[0,\tau]}\|\mathcal{K}_u\|\).
Here, \(\mathcal{K}_u=\mathbb{E}_{\pi_{\ba}^u}[(r_{\ba}-\rho_u)^2(x_0-m_u)\mid
x_t,c]\) is the third mixed central moment of the tilted posterior, whose means
of \(r_{\ba}\) and \(x_0\) are \(\rho_u\) and \(m_u\). For large groups and
inactive clipping (\cref{prop:normalization}), the stationary condition in
\cref{eq:stationary} reads
\begin{equation}
v^{\infty}=v^{\mathrm{ref}}-\frac{\tau(z,c)}{t}
\operatorname{Cov}_{\pi^{\infty}}\big(r_{\ba},x_0\mid x_t,c\big),
\label{eq:stationary_tau}
\end{equation}
where \(\pi^\infty\) is the distribution generated by \(v^\infty\). Hence, if
the velocity fields are forward consistent, \(\pi_{\ba}^{\tau(z,c)}\)
satisfies the stationary condition up to a residual of order \(\tau^2\). The
residual vanishes when \(r_{\ba}\) and \(x_0\) are jointly Gaussian under the
reference posterior.
\end{theorem}

To first order in \(\tau\), the KL-regularized optimum in \cref{eq:klrl} with coefficient \(1/\tau=\kappa Z_c(\ba)/(\gamma_{\max}\gb)\) thus satisfies the stationary condition (proof in \cref{app:tilt}). The
reward importance \(\ba\) selects the weighted reward, and \(\gb\) sets the
inverse temperature linearly. With the scale in \cref{eq:zc},
\begin{equation}
\tau(z,c)\operatorname{std}_{\pi_{\mathrm{ref}}}(r_{\ba})
=S\gb\quad\text{if } s_c(\ba)\ge s_{\min},
\label{eq:budget}
\end{equation}
where \(S:=\gamma_{\max}/(\kappa\zeta)\). Hence, \(\gb\) prescribes the same
gain in expected reward, about \(S\gb\) reference standard deviations, for every
\(\ba\), on average over prompts with our prompt-independent scale
(\cref{app:aggregation}).  The constant \(S\) is the gain at full strength and, for every \(\gb\), the only
combination of hyperparameters on which the stationary policy depends
(\cref{prop:exact}). We
discuss its choice in \cref{app:kappa}.

\paragraph{Scope and accuracy.} For the idealized iteration from the reference model, the old policy stays within \(O(\tau^2)\) of the tilted family at every iteration (\cref{prop:trajectory}). Since \(R_\tau\) is of order \(S\gb\) relative to the first-order term (\cref{app:tilt_disc}), the characterization is accurate for \(\gb\lesssim1/S\), a gain of up to about
one reference standard deviation. However, the other properties above do not need this approximation. \Cref{prop:exact} shows them without it: the stationary policy at \(\gb=0\) is the reference model, and, at every \(\gb\), \(S\) is the only combination of hyperparameters on which the stationary policy depends. Both also hold for the self-normalized regression of our implementation (\cref{sec:param}), with a reweighted posterior (\cref{app:option2_disc}). We chose \(S\) so that full strength reaches the rewards of the baselines (\(S=50\) and \(500\)). Every nonzero strength in \cref{sec:experiments} thus lies beyond \(1/S\), where the bound of \cref{prop:tilt} is no longer small. For these strengths, we can still show that, under an idealized form of the stationary condition, the expected weighted reward rises monotonically with \(\gb\) and saturates (\cref{thm:allstrength} in \cref{app:allstrength}). A 2D toy problem with a computable tilted family confirms the characterization (\cref{sec:toy}).

\begin{figure*}[t]
\centering
\includegraphics[width=\linewidth]{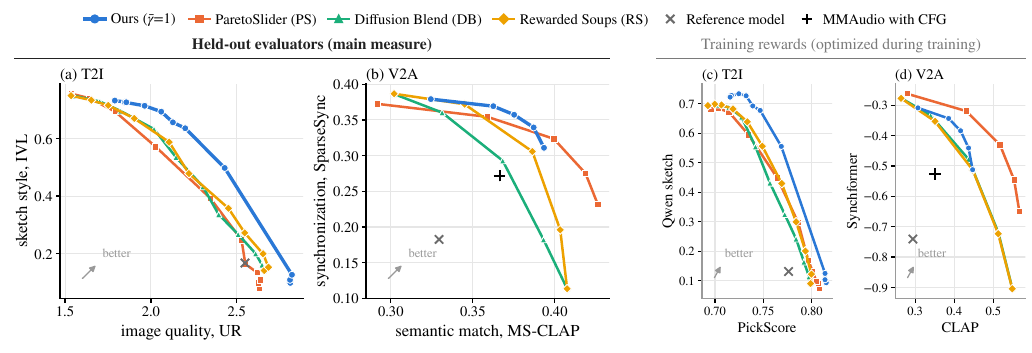}
\caption{\textbf{Reward fronts at full strength.} Each front varies \(a_2\in\{0,0.1,\dots,1\}\) in text-to-image and
\(a_{\mathrm{sync}}\in\{0,0.25,\dots,1\}\) in video-to-audio. (a,~b)~Held-out
evaluators, our main measure. (c,~d)~Training
rewards. In (b,~d), the plus sign marks the pre-trained MMAudio with classifier-free guidance (CFG) of scale 4.5, which needs two network evaluations per step. Fronts for every \(\gb\) are in \cref{fig:pareto_gamma}.}
\label{fig:pareto}
\end{figure*}

\subsection{Implementation and Inference}
\label{sec:param}
\label{sec:weighting}

\paragraph{Conditioning.}
The base models in our experiments are diffusion transformers
\cite{peebles2023dit,esser2024sd3}. We add two kinds of adapters to them. The
first one is an MLP that maps sinusoidal embeddings \(\mathrm{PE}\) of \(\ba\) and \(\gb\)
to an embedding added to the timestep embedding, which enters through adaptive
layer normalization. Its input also includes \(a_i(\mathrm{PE}(\gb)-\mathrm{PE}(0))\)
for each reward \(i\), which vanishes when \(\gb=0\) or \(a_i=0\), like the
coefficient \(\tau a_i\) of \(r_i\) in \cref{eq:target} (\cref{app:cond}). The
second one is LoRA \cite{hu2022lora}, shared across all controls. Both start with
zero output, so that \(v_\theta(\cdot;z)=v^{\mathrm{ref}}\) for every \(z\) at
initialization, and disabling them gives the reference.

\paragraph{Training.}
Each rollout group draws a condition \(c\), which several groups may share, and a control \(z\). We draw \(\ba\) from a
mixture of one-hot vectors and a Dirichlet distribution, and \(\gb\) with a
point mass at zero, otherwise from a density proportional to \(\gb^2\)
(\cref{app:hparams}).
The group generates \(G\) samples with
\(v^{\mathrm{old}}(\cdot;z)\) using any solver, and the model minimizes
\cref{eq:loss_option1} on them.
Compared with DiffusionNFT, the loss adds one
gradient-free evaluation of \(v^{\mathrm{ref}}\), and our training took no longer than that of the baselines (\cref{app:cost}). The old policy is then
updated by the EMA in \cref{sec:prelim} (\cref{alg:training}). Following DiffusionNFT, we use its self-normalized regression with a lower
bound on the normalizer (\cref{app:impl}). With it, \(\omega(\gb)\) equalizes the loss size, not the gradient size (\cref{app:option2_disc}).

\paragraph{Inference.}
The user chooses \(\ba\) and \(\gb\), and samples are generated with any solver
at one network evaluation per step, without classifier-free guidance,
following DiffusionNFT \cite{zheng2026diffusionnft} and ParetoSlider \cite{golan2026paretoslider}. Since
\(\gb\) is an input, it can also vary during sampling at no extra cost, which can increase the composition diversity in text-to-image (\cref{app:ramp}).

\begin{figure*}[t]
\centering
\includegraphics[width=\linewidth]{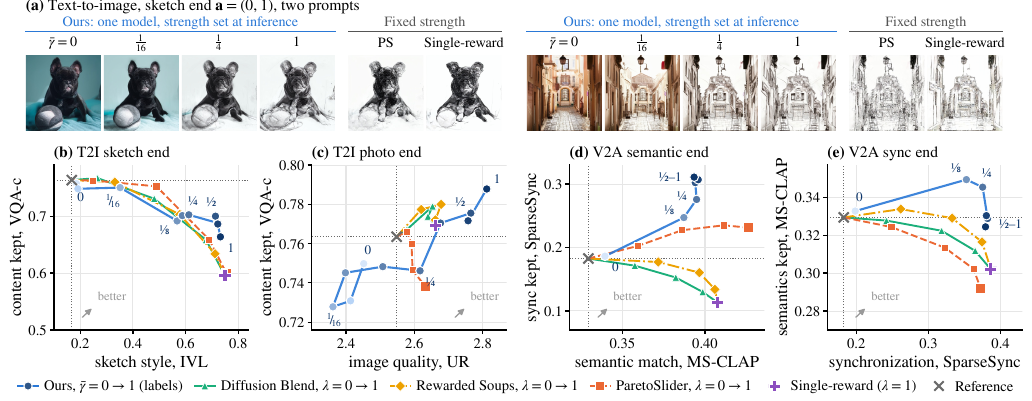}
\caption{\textbf{Effect of the strength.} (a)~Samples of one model at the
sketch end for increasing \(\gb\) (one seed), next to ParetoSlider
and the single-reward model at full strength. (b--e)~Paths as \(\gb\) (ours, labels) or \(\lambda\) (baselines) grows from 0 (reference) to 1. The horizontal axis is a held-out evaluator of the target, and the vertical
axis what it does not measure. Upper right is better,
and dotted lines mark the reference.}
\label{fig:strength}
\end{figure*}

\section{Experiments}
\label{sec:experiments}

We first compare the methods at full strength and then study the strength and ablations.

\subsection{Setup}
\label{sec:exp_setup}

\paragraph{Text-to-image.}
We followed the SD3.5 setting of ParetoSlider \cite{golan2026paretoslider}. We
fine-tuned Stable Diffusion~3.5 Medium \cite{esser2024sd3} at \(512\times512\)
with LoRA of rank 32 on the PickScore prompt set \cite{kirstain2023pickapic}.
The two conflicting rewards were those of ParetoSlider, namely photorealism
(PickScore with a photorealism prompt) and a Qwen2.5-VL sketch reward
\cite{bai2025qwen25vl}. As in ParetoSlider, we started from a DiffusionNFT
checkpoint warm-started on PickScore and CLIPScore \cite{hessel2021clipscore},
which generates high-quality images without guidance, and used it as
\(v^{\mathrm{ref}}\). We generated 24 images per prompt in three groups of \(G=8\), each with its own \(z\). We set \(\gamma_{\max}=10\), \(\zeta=2\), and
\(\kappa=0.1\) (\(S=50\)) and trained for 1440 steps.

\paragraph{Video-to-audio.}
We fine-tuned MMAudio \cite{cheng2025mmaudio} on VGGSound \cite{chen2020vggsound}
with two rewards. The LAION CLAP \cite{wu2023clap} text--audio similarity
measured the semantic match, and a Synchformer \cite{iashin2024synchformer}
reward measured the temporal alignment with the video. The reference
\(v^{\mathrm{ref}}\) was the guidance-free pre-trained model. With the
same \(\gamma_{\max}\) and \(\zeta\), we set \(\kappa=0.01\) (\(S=500\)) and
trained for 1600 steps
(\cref{app:exp_details}).

\paragraph{Baselines.}
(i)~Two baselines combine single-reward models at inference. We trained these
models with the settings of ParetoSlider, each on one reward. Diffusion Blend (DB) \cite{cheng2026diffusionblend} combines
their velocities with the reference as
\(v^{\mathrm{ref}}+\lambda\sum_ia_i(v_i-v^{\mathrm{ref}})\). As in its paper,
we combined the rewards at \(\lambda=1\) and varied \(\lambda\) at a one-hot
\(\ba\) to set the strength. Rewarded Soups (RS) \cite{rame2023rewardedsoups} merges their weights \(W_i\) with weights \(\ba\). To also control its strength, we merged them with the weights \(W^{\mathrm{ref}}\) of the reference as \(W^{\mathrm{ref}}+\lambda\sum_ia_i(W_i-W^{\mathrm{ref}})\). (ii)~ParetoSlider (PS) used its conditioning modules, which ours shares, and the
hyperparameters of its paper or, where unstated, the defaults of its released code.
We varied its strength as in Diffusion Blend, by sampling with
\(v^{\mathrm{ref}}+\lambda(v^{\mathrm{PS}}-v^{\mathrm{ref}})\).

\paragraph{Evaluation.}
Since the training rewards can be hacked \cite{gao2023overoptimization,clark2024draft,zhang2024confronting}, we compared the methods mainly under held-out evaluators, which no method was trained on. As DIAL adds controls rather than a better objective,
we aim to match the baselines under these evaluators at full strength while
keeping more of the pre-trained model's generation quality, which the target
does not measure. In text-to-image,
UnifiedReward \cite{wang2025unifiedreward} (UR) measured image quality, and
InternVL3-8B \cite{zhu2025internvl3} (IVL) applied ParetoSlider's sketchiness
rubric (\cref{app:heldout}). VQAScore \cite{lin2024vqascore} with the style words
removed (VQA-c) measured the prompt content. In
video-to-audio, MS-CLAP \cite{elizalde2023clap} measured the semantic match, and
the SparseSync \cite{iashin2022sparsesync} probability of zero offset (SpS)
measured the synchronization. In text-to-image, we used
the first 200 test prompts not in the training set (\cref{app:setup_details})
with one sample each, 11 values of the sketch weight \(a_2\) at \(\gb=1\),
and ten strengths from \(0\) to \(1\) at the photorealism and sketch ends, i.e., the one-hot reward importances
\(a_2=0\) and \(1\) (\cref{app:t2i_results}). In video-to-audio, we used 2,048 validation clips,
five values of \(a_{\mathrm{sync}}\) from the semantic end (\(a_{\mathrm{sync}}=0\)) to the sync end (\(a_{\mathrm{sync}}=1\)), and
\(\gb\in\{0,\frac18,\frac14,\frac12,\frac34,1\}\).

\subsection{Comparison with the Baselines at Full Strength}
\label{sec:results}
\label{sec:audio_results}

\begin{figure*}[t]
\centering
\includegraphics[width=\linewidth]{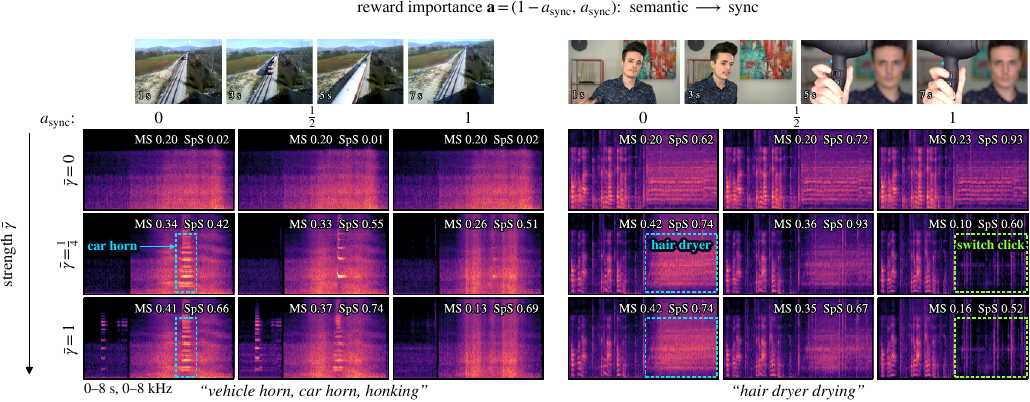}
\caption{\textbf{Samples of one video-to-audio model.} For two validation
clips, the model takes the reward importance
\(a_{\mathrm{sync}}\) (columns) and the strength \(\gb\) (rows) as inputs,
and all samples of a clip share the initial
noise. The corners give the held-out MS-CLAP (MS) and SpS.}
\label{fig:v2a_examples}
\end{figure*}

\paragraph{Text-to-image.}
Under the held-out evaluators (\cref{fig:pareto}a), our front lies outside
those of all baselines wherever they reach the same IVL score. However, toward the sketch end,
ParetoSlider and the single-reward model reach a higher IVL score. ParetoSlider
keeps less content than ours at both ends (\cref{fig:strength}b,~c,
\cref{tab:main}) and less quality (\cref{fig:pareto}a). The single-reward model, trained at the sketch end alone, also loses more content and quality there (\cref{app:limitations}). Under the training rewards
(\cref{fig:pareto}c), our front reaches higher rewards than ParetoSlider and the
single-reward models at both ends (\cref{tab:main}). For intermediate reward
importances, all baselines lie inside our front, and Diffusion Blend superimposes a photograph and a line drawing
(\cref{fig:methods_grid}). This indicates that one DIAL model competes with the dedicated baselines.
With an anime style as a third reward, ours also competes with the baselines and keeps more content (\cref{app:k3}).

\paragraph{Video-to-audio.}
Under the held-out evaluators (\cref{fig:pareto}b), ours keeps a higher
SparseSync score than ParetoSlider at the semantic end, where ParetoSlider
reaches a higher MS-CLAP score. At the sync end, its MS-CLAP score stays near
the reference, whereas ParetoSlider and the single-reward model fall below it
(\cref{tab:audio}).
Under the training
rewards (\cref{fig:pareto}d), ParetoSlider and the single-reward models reach
further along each reward but keep less of the other, which falls below the
reference at the sync end. In contrast, ours stays above the reference on both rewards for
every reward importance and strength (\cref{fig:pareto_gamma}), trading neither reward below the reference.
In \cref{fig:v2a_examples}, the text of both clips names a sound whose source is hard to see (a car horn and a hair dryer). Raising the semantic importance brings out this sound, and raising the sync importance removes it.

\subsection{Controlling the Strength}
\label{sec:strength}

In every plot of \cref{fig:strength}, the held-out score on the horizontal axis rises
with \(\gb\) up to \(\gb=\frac12\) and changes little beyond, apart from a small dip of UR at \(\gb\le\frac18\) at the photorealism end. At the sketch end of text-to-image, the content falls as the
sketch score rises (\cref{fig:strength}a,~b). A user can thus stop at a light
sketch that keeps most of the content. At the photorealism end, the content
stays near the reference, with a similar dip at small strengths, and UR at \(\gb=0\) is slightly below the reference
(\cref{fig:strength}c).
The transition along \(a_2\) sharpens as \(\gb\) grows (\cref{fig:full_grid},
\cref{app:t2i_results}), as expected from \cref{thm:allstrength}, whose solution concentrates on the maximizers of the
weighted reward at large strengths. In video-to-audio, SparseSync also rises with \(\gb\) at the semantic end, and
MS-CLAP stays near or above the reference at the sync end
(\cref{fig:strength}d,~e).

\paragraph{Paths of the baselines.}
In video-to-audio, at an equal held-out score of the target, Diffusion Blend, Rewarded Soups,
and the extended ParetoSlider keep less of the other held-out score than ours
(\cref{fig:strength}d,~e), as under the training rewards (\cref{app:matched}).
Near full strength, all three reach a higher MS-CLAP score than ours at the semantic
end, and Diffusion Blend and Rewarded Soups a slightly higher SparseSync score at the sync end. In text-to-image, Diffusion Blend and Rewarded Soups keep less content than ours at the sketch end
beyond \(\lambda=\frac12\) but more at the photorealism end, and ParetoSlider keeps
more at small strengths (\cref{fig:strength}b,~c).

\subsection{Ablations}
\label{sec:ablation}

We ablated the anchor and the frozen scale, which the analysis relies on,
and two details of the loss (\cref{tab:design}, \cref{app:t2i_results}).
Without the anchor (\(\kappa=0\)), low strengths end near full strength at the sketch end, as \cref{sec:anchor} predicts, and \(\gb=0\) moves away from the reference. Without \(\omega(\gb)\), low strengths also end near full strength there, probably because these rarely drawn strengths then contribute too little to the gradient.
Normalizing within the group, as in DiffusionNFT or ParetoSlider, makes the
response at \(\gb\le\frac14\) too strong. The anchor, the frozen scale, and \(\omega(\gb)\) are thus needed for \(\gb\) to set the strength. Without the lower bound on the normalizer, the step toward the rewards shrinks (\cref{app:impl}), and the photorealism end hardly leaves the reference.

\section{Conclusion}
\label{sec:conclusion}

We presented DIAL, which learns one diffusion model conditioned on the reward
importance and the strength. With an anchor to the pre-trained model and a frozen reward scale, the strength sets the inverse temperature of the KL-regularized optimum, which approximately satisfies the stationary condition of training at small strengths. At full
strength, the model is competitive with dedicated multi-reward methods and
keeps more prompt content than ParetoSlider in text-to-image. At an
equal target reward, it keeps more of the other reward than all baselines in video-to-audio. Lowering the strength moves the model toward
the pre-trained one at no extra cost. \Cref{app:limitations} discusses limitations. Extending DIAL to more rewards and learned anchors is future work.

\section*{LLM Usage Statement}
Apart from the vision--language models that serve as rewards and evaluators
(\cref{sec:exp_setup}), the only LLM tools used in this work were Claude and
Claude Code (Anthropic). We used them to write and revise the text, create the
figures, write the code, run the experiments, compile lists of related work,
and write up the mathematical proofs. The authors checked all of these outputs
and take full responsibility for the paper.

{
    \small
    \bibliographystyle{ieeenat_fullname}
    \bibliography{main}
}

\clearpage
\onecolumn
\begin{center}
{\Large\textbf{\thetitle}}\\[0.5em]
{\Large Appendix}
\end{center}
\vspace{0.5em}
\appendix

The appendix is organized as follows.
\cref{app:related} extends the related work.
\cref{app:method} gives the parts of the method omitted from the main text,
including the training algorithm.
\cref{app:discussion} discusses design choices, the scope of the analysis, the
limitations, and the societal impact.
\cref{app:exp_details} gives the experimental details and additional results,
including the strength paths of the baselines and the comparison at a matched target (\cref{app:matched}), scaling the LoRA of ParetoSlider (\cref{app:lora_scale}), and the strength schedules (\cref{app:ramp}).
\cref{app:toy} describes the toy experiments, and \cref{app:proofs} contains
the proofs.

\section{Additional Related Work}
\label{app:related}

This section extends \cref{sec:related}.

\paragraph{Reward-weighted regression.}
Reward-weighted regression \citep{dayan1997em,peters2007rwr} and its
KL-constrained descendants \citep{peters2010reps,abdolmaleki2018mpo,peng2019awr,nair2020awac}
improve a policy by regressing onto its own samples with weights
\(\exp(r/\beta)\). Each iteration therefore tilts the \emph{previous} policy,
and repeated iteration converges to a reward maximizer \citep{strupl2022rwr}.
For diffusion and flow models, reward-weighted denoising losses have been used
offline \citep{lee2023aligning} and online, where DDPO reports them to be weaker
than policy gradients \citep{black2024ddpo}. ORW-CFM-W2 \citep{fan2025orwcfm}
adds the squared velocity difference to a reference model, the same form as our
anchor, but its distribution after \(N\) iterations still depends on \(N\).
Advantage Weighted Matching \citep{xue2025awm} weights the pretraining
flow-matching loss by group advantages, and reward score matching
\citep{lee2026rsm} casts these methods and DiffusionNFT as regression onto a
value-guided target. Our loss is of this regression type, but it shifts the
target by a bounded, reward-linear coefficient instead of reweighting the loss.
In addition, the anchor makes the iteration stationary at
\(\pi_{\mathrm{ref}}\exp(\tau r_{\mathbf{a}})\) with an inverse temperature
proportional to \(\bar\gamma\). CFGRL \citep{frans2025cfgrl} also selects the improvement
strength at inference time, through the guidance weight of an
optimality-conditioned model trained offline. In contrast, our model takes both
the reward importance and the strength as inputs and is trained online.

\paragraph{Fixed points of KL-regularized updates.}
KL-regularized mirror descent mixes the current policy geometrically with a
reference, as in Nash-MD \citep{munos2024nash}. For a fixed reward, such an
update is stationary at the reward-tilted reference. For example, the update
\(\pi_{k+1}\propto\pi_k^{1/(1+\kappa)}\pi_{\mathrm{ref}}^{\kappa/(1+\kappa)}
\exp(2\gamma\tilde r_{\mathbf{a}}/(1+\kappa))\) is stationary at
\(\pi_{\mathrm{ref}}\exp(2\gamma\tilde r_{\mathbf{a}}/\kappa)\), and the
anchored optimum in Eq.~\eqref{eq:anchored_opt} is, to first order, the
velocity field of \(\pi_{k+1}\). Our analysis carries this fixed point over to the velocity fields that
DiffusionNFT trains. It holds to first order in \(\tau\), requires forward
consistency (Appendix~\ref{app:forward_disc}), and identifies the
policy-independent reward scale that keeps the fixed point unchanged during
training. Centered Reward Distillation \citep{zhu2026diffusion} shows that one
DiffusionNFT update attains the tilt of the old policy and that, without an
anchor, repeated updates compound the tilt. It regularizes toward the
pre-trained model with a strength adapted during training, but it does not
characterize the resulting stationary policy or let the user choose the
strength at inference.

\paragraph{Multi-reward alignment.}
ReCAST \citep{chen2026recast} trains a multi-reward DiffusionNFT model in which
each reward has its own weight at each denoising step, chosen under per-reward
budgets where the reward is most informative. Since the budgets are fixed
before training, neither the reward importance nor the strength can be changed
at inference time. Loss-conditional training \citep{dosovitskiy2020yoto} and
Pareto hypernetworks \citep{navon2021pareto} learn one network for a family of
weighted supervised losses, each of which has a fixed optimum. Conditioned language policies \citep{wang2024clp} condition
a single model on both the reward weights and the KL weight. Their KL weight is
a coefficient of the training objective, whose optimum is known in closed form.

\paragraph{Inference-time control of reward trade-offs.}
Diffusion Blend \citep{cheng2026diffusionblend} fine-tunes one model per basis
reward under a common KL regularization and blends their backward processes at
inference time. This controls both the reward importance and the effective KL
coefficient, but it requires one model per reward and several evaluations per
step. Its variant that samples one adapter per step costs one evaluation but
cannot interpolate toward the pre-trained model, since the weights of that
blend can be negative.
Reinforcement learning guidance \citep{jin2025rlg} and decoding-time
realignment \citep{liu2024dera} combine a base and a fine-tuned model so that
the combination coefficient corresponds to a KL coefficient, at two evaluations
per step. The strength of a single fine-tuned model can also be adjusted after
training, by scaling its LoRA adapter as in Concept Sliders \citep{gandikota2024sliders} or
by interpolating its weights with the pre-trained ones as in WiSE-FT
\citep{wortsman2022wiseft}. Both apply a scale after training, whereas DIAL
trains the strength as an input. Test-time alignment with sequential Monte Carlo \citep{kim2025das}
targets the tilted distribution without fine-tuning but needs multiple particles
and reward evaluations during sampling. MCDPO \citep{jang2025mcdpo} conditions
Diffusion-DPO on per-dimension preference outcomes and is trained offline.

The closest work is ParetoSlider \citep{golan2026paretoslider}, which trains a
single DiffusionNFT model conditioned on the reward importance. It normalizes each
reward by its within-group mean and standard deviation, computes one NFT loss
per reward, and aggregates the losses weighted by the reward importance. It also
regularizes the policy toward a frozen reference model with the squared velocity
difference \(\lambda_{\mathrm{KL}}\|v_\theta-v^{\mathrm{ref}}\|_2^2\), which has
the same form as our anchor with a fixed coefficient.
Among single-reward methods, ORW-CFM-W2 \citep{fan2025orwcfm} is closest in
form. It trains online with reward-weighted flow matching and the same velocity
anchor, but it fixes the temperature and the anchor weight before training and
does not characterize a stationary distribution.
In ParetoSlider, no value of the reward importance is designed to recover the
base model. Section~\ref{sec:related} states how our method differs.

\paragraph{Guidance and conditional control.}
Classifier guidance \citep{dhariwal2021diffusion} and classifier-free guidance
\citep{ho2022cfg} steer sampling along log-likelihood gradients. Guidance
distillation \citep{meng2023distillation} trains a model that takes the guidance
scale as input, and composable diffusion \citep{liu2022composable} combines
models as a product of experts. Our model takes the strength as input in the
same way as a guidance-distilled model. Each reward-induced direction is a
classifier-guidance-type direction (Appendix~\ref{app:guidance_interp}), and the
tilted distribution \(\pi_{\mathrm{ref}}\prod_i\exp(\tau a_i r_i)\) is a product
of reward experts. Unlike in guidance distillation, the directions are learned
from rewards through online reinforcement learning.

\section{Method Details}
\label{app:method}

This section collects the parts of \cref{sec:method} that are omitted from the
main text.

\paragraph{Forward process.}
The derivations in the appendix hold for a general forward
process \(x_t=\alpha_tx_0+\sigma_t\epsilon\), whose target velocity is
\begin{equation}
v=\dot\alpha_tx_0+\dot\sigma_t\epsilon=\phi_tx_t+\psi_tx_0,
\label{eq:v_affine}
\end{equation}
with \(\phi_t=\dot\sigma_t/\sigma_t\) and
\(\psi_t=\dot\alpha_t-\dot\sigma_t\alpha_t/\sigma_t\). The rectified flow of the
main text, with \(\alpha_t=1-t\) and \(\sigma_t=t\), gives \(\phi_t=1/t\) and
\(\psi_t=-1/t\). Substituting these values gives the forms used in the main
text, such as \cref{eq:delta_cov_main} and \cref{prop:tilt}.

\subsection{Per-Iteration Optimum}
\label{app:per_iter}

Let \(\Delta_i^z=\psi_t\operatorname{Cov}_{\pi_{\mathrm{old}}^z}(r_i,x_0\mid
x_t,c)\) denote the guidance direction of reward \(i\) under the distribution
\(\pi_{\mathrm{old}}^z\) generated by the old policy under \(z\), so that the
direction of the weighted reward decomposes as in \cref{eq:linear_decomp}.

\begin{proposition}[Per-iteration optimum]
\label{prop:per_iter}
Under unlimited data and model capacity, the pointwise minimizer of
Eq.~\eqref{eq:controlled_nft} is, for \(p(z)\)-almost every \(z\),
\begin{align}
v_{\theta^*}(x_t,c,t;z)
=v^{\mathrm{old}}(x_t,c,t;z)+2\gamma\sum_{i=1}^{K}a_i\Delta_i^z(x_t,c,t).
\label{eq:unanchored_opt}
\end{align}
\end{proposition}

The proof is in Appendix~\ref{app:gamma_opt}. Within one iteration,
\(\mathbf{a}\) sets the direction of the update and \(\bar\gamma\) its
magnitude. The directions \(\Delta_i^z\) are measured under the controlled old
policy \(\pi_{\mathrm{old}}^z\), not under a fixed distribution. The result
assumes forward consistency, i.e., that \(v^{\mathrm{old}}(\cdot;z)\) is the
optimal velocity field of the distribution it generates. The bias when this
assumption fails is given in Appendix~\ref{app:forward_disc}.

\subsection{Reward Scale}
\label{app:scale_details}

The property that the analysis requires of the scale \(Z_c(\mathbf{a})\) in
\cref{eq:normalization} is that it does \emph{not depend on the policy being
trained}. It may depend on the prompt and on the reward importance
\(\mathbf{a}\), but it is computed from the reference model and frozen before
training. Within
this class, how the scale depends on \(\mathbf{a}\) is a separate design choice,
which determines what a given \(\bar\gamma\) means across reward importances
(\cref{sec:tilt} and Appendix~\ref{app:reward_scale}). In the default scale of
\cref{eq:zc}, \(\Sigma_c=\operatorname{Cov}_{\pi_{\mathrm{ref}}(x_0\mid c)}(\mathbf{r})\)
is the \(K\times K\) covariance of the reward vector
\(\mathbf{r}=(r_1,\ldots,r_K)\). Since all
rewards are evaluated on the same reference rollouts, \(\Sigma_c\) is estimated
once before training, and \(Z_c(\mathbf{a})\) is computed on the fly for each
sampled \(\mathbf{a}\) at negligible cost. Up to \(\zeta\) and the floor,
\(Z_c(\mathbf{a})\) is the within-group standard deviation of
\(r_{\mathbf{a}}\) at the first iteration. Eq.~\eqref{eq:normalization} is
therefore within-group normalization of the weighted reward \emph{frozen at the
reference model}. The alternative that does not depend on \(\mathbf{a}\) is a
scale shared by all values of \(\mathbf{a}\),
\begin{align}
Z_c^{\mathrm{sh}}=\zeta\max\!\left(\frac1K\sum_{i=1}^{K}s_{c,i},\,s_{\min}\right),
\qquad
s_{c,i}=\sqrt{(\Sigma_c)_{ii}}.
\label{eq:zc_shared}
\end{align}
For either choice, a prompt-independent version obtained by pooling over
training prompts is equally valid (Appendix~\ref{app:aggregation}). All results
below hold for any policy-independent scale, and we write \(Z_c(\mathbf{a})\)
throughout.

\begin{proposition}[Effect of normalization]
\label{prop:normalization}
In the population limit, and if the clipping is inactive, the per-iteration
optimum with \(r_{\mathbf{a}}\) replaced by \(\tilde r_{\mathbf{a}}\) is
\begin{align}
v_{\theta^*}(x_t,c,t;z)
=v^{\mathrm{old}}(x_t,c,t;z)+\frac{\gamma}{Z_c(\mathbf{a})}\sum_{i=1}^{K}a_i\Delta_i^z(x_t,c,t).
\end{align}
\end{proposition}

The proof is in Appendix~\ref{app:normalization}. Centering does not affect the
direction, because a covariance is invariant to shifts of the reward. Only the
scale matters, and the effective strength is \(\gamma/Z_c(\mathbf{a})\).
Because the scale is frozen, the map from \((\mathbf{a},\bar\gamma)\) to the
effective strength is the same at every point of training. Dividing instead by
a within-group standard deviation \(s_c^z\) makes the effective strength
proportional to \(1/s_c^z\), a statistic of the policy being trained. Since the
spread of a reward typically shrinks as the policy specializes, this creates a
positive feedback, and the stationary temperature would depend on the
stationary policy itself (Appendix~\ref{app:within_group}). This policy
dependence, not the dependence on \(\mathbf{a}\), is what freezing the scale
removes. The price is a lower signal-to-noise ratio late in training. As the
policy specializes and the within-group spread of \(r_{\mathbf{a}}\) shrinks,
the learning signal \(\tilde r_{\mathbf{a}}-1/2\) shrinks with it, whereas the
noise of the flow-matching regression does not. Convergence therefore slows,
most visibly for binary rewards that saturate. Within-group normalization keeps
the signal at a constant scale precisely by making it depend on the policy. We
prioritize the correctness of the stationary condition and compensate, if
needed, with larger groups or more iterations.

The shared scale of Eq.~\eqref{eq:zc_shared} fixes the exchange rate between
reward and divergence, whereas the default scale of Eq.~\eqref{eq:zc} fixes the
amount of movement for every \(\mathbf{a}\). We use the default because the
first-order characterization of Section~\ref{sec:tilt} is accurate only when
this amount is moderate (Appendix~\ref{app:reward_scale}).

\subsection{Remarks on the Anchor}
\label{app:anchor_details}

Written as a per-control objective, the anchored loss of \cref{sec:anchor} is
\begin{align}
J^z(\theta)
=\mathbb{E}_{c,\,x_0\sim\pi_{\mathrm{old}}^z,\,t}\Big[&
\tilde r_{\mathbf{a}}\big\|\delta_\theta^z-\gamma\delta^z\big\|_2^2
+(1-\tilde r_{\mathbf{a}})\big\|\delta_\theta^z+\gamma\delta^z\big\|_2^2
+\kappa\big\|v_\theta(x_t,c,t;z)-v^{\mathrm{ref}}(x_t,c,t)\big\|_2^2\Big],
\label{eq:anchored_obj}
\end{align}
where \(\kappa>0\) does not depend on \(z\) and the anchor is evaluated on the
same \(x_t\) as the NFT terms. The overall objective is
\begin{align}
\mathcal{L}(\theta)=\mathbb{E}_{z\sim p(z)}\big[\omega(\bar\gamma)J^z(\theta)\big].
\label{eq:full_obj}
\end{align}
Up to terms that do not depend on \(\theta\), \(\mathcal{L}\) is the expectation
of the per-sample loss \cref{eq:loss_option1}. For stochastic samplers that
share the diffusion coefficient, the anchor is a surrogate of path-space KL
regularization toward the reference model (Appendix~\ref{app:anchor_disc}).

The proof of \cref{prop:stationary} is in Appendix~\ref{app:anchor}. The
stationary condition depends on \(\gamma/\kappa=(\gamma_{\max}/\kappa)\bar\gamma\).
Different strengths therefore lead to different stationary policies. At
\(\bar\gamma=0\), the stationary policy is \(v^{\mathrm{ref}}\) for every
\(\mathbf{a}\), and the idealized iteration contracts toward it by a factor
\(1/(1+\kappa)\) per step. The ratio \(\gamma_{\max}/\kappa\) sets the range of
strengths selectable at inference time. We fix \(\gamma_{\max}\) and the
clipping width \(\zeta\) and choose the anchor weight \(\kappa\), which sets the
range \(S=\gamma_{\max}/(\kappa\zeta)\) and also the per-iteration contraction.
We discuss this coupling in Appendix~\ref{app:kappa}.
Eq.~\eqref{eq:stationary} is a self-consistency condition, since the right-hand
side is evaluated under the stationary policy itself. \cref{prop:tilt} makes it
explicit. \cref{prop:exact} (Appendix~\ref{app:exact}) states this condition
without forward consistency and without an expansion in \(\tau\), and derives
the properties above for every \(\bar\gamma\).

\subsection{Interpretation of the Stationary Policy}
\label{app:tilt_details}

Measured in the standardized unit \(r_{\mathbf{a}}/Z_c(\mathbf{a})\), the
inverse temperature of \cref{eq:tau} is \(\gamma_{\max}\bar\gamma/\kappa\) for
all prompts and all values of \(\mathbf{a}\). With the default scale of
\cref{eq:zc}, this unit is the reference standard deviation of
\(r_{\mathbf{a}}\) (times \(\zeta\)), which gives \cref{eq:budget}. When
\(s_c(\mathbf{a})<s_{\min}\), the left-hand side of \cref{eq:budget} is
smaller. At \(\bar\gamma=0\),
\(\pi_{\mathbf{a}}^0=\pi_{\mathrm{ref}}\). To first order, the stationary policy
equals a single unanchored NFT step from the reference with strength
\(\gamma/\kappa\). The anchor makes this response the stationary point of the
online iteration. Training can therefore run to convergence without drifting
past it.

\paragraph{Interpretation and accuracy.}
The velocity fields of the tilted family solve
\(\tfrac{d}{du}v^{\pi_{\mathbf{a}}^u}=\psi_t\operatorname{Cov}_{\pi_{\mathbf{a}}^u}(r_{\mathbf{a}},x_0\mid x_t,c)\)
with \(v^{\pi_{\mathbf{a}}^0}=v^{\mathrm{ref}}\).
Eq.~\eqref{eq:stationary_tau} is exactly one implicit Euler step of size \(\tau\)
of this equation. When the posterior covariance shrinks along the path, as is
typical when the reward saturates, the implicit step undershoots. The stationary
policy is then less specialized than \(\pi_{\mathbf{a}}^{\tau}\), and the
effective inverse temperature grows sublinearly in \(\bar\gamma\). The expansion
parameter is \(\tau\operatorname{std}_{\pi_{\mathrm{ref}}}(r_{\mathbf{a}})\). It
is also the first-order gain in expected weighted reward in units of its
reference standard deviation, and its square is, to second order, twice the
divergence \(\mathrm{KL}(\pi_{\mathbf{a}}^{\tau}\,\|\,\pi_{\mathrm{ref}})\). By
Eq.~\eqref{eq:budget}, the default scale makes this parameter at most
\(S\bar\gamma\) for every \(\mathbf{a}\). With the shared scale, the same bound
holds only approximately, when the rewards have comparable spreads. The
characterization is accurate for improvements up to about one reference
standard deviation, the regime relevant when over-optimization is to be
limited. We do not restrict the method to this regime. The anchor weight
\(\kappa\) may be chosen so that \(S>1\), in which case the strengths split
into two ranges. The range \(\bar\gamma\lesssim1/S=\kappa\zeta/\gamma_{\max}\)
is covered by the first-order analysis. In the range \(\bar\gamma>1/S\), the
tilted family serves only as a heuristic. For this range,
Theorem~\ref{thm:allstrength} gives a closed-form solution of an idealized
form of the stationary condition, whose expected weighted reward is monotone in
\(\bar\gamma\)
(Appendix~\ref{app:allstrength}). Whether the trained model follows this
solution is evaluated empirically (Section~\ref{sec:experiments},
Appendix~\ref{app:tilt_disc}, and Appendix~\ref{app:toy_results}).

\paragraph{Properties of the tilted family.}
The tilted family of \cref{eq:target} has the following properties.

\begin{proposition}[Properties of the tilted family]
\label{prop:tilt_properties}
Fix \(c\) and \(\tau>0\).
(i) \(\tfrac{d}{d\tau}\mathbb{E}_{\pi_{\mathbf{a}}^{\tau}}[r_{\mathbf{a}}]
=\operatorname{Var}_{\pi_{\mathbf{a}}^{\tau}}(r_{\mathbf{a}})\ge0\) and
\(\tfrac{d}{d\tau}\mathrm{KL}(\pi_{\mathbf{a}}^{\tau}\,\|\,\pi_{\mathrm{ref}})
=\tau\operatorname{Var}_{\pi_{\mathbf{a}}^{\tau}}(r_{\mathbf{a}})\ge0\).
(ii) \(\partial\,\mathbb{E}_{\pi_{\mathbf{a}}^{\tau}}[r_j]/\partial a_i
=\tau\operatorname{Cov}_{\pi_{\mathbf{a}}^{\tau}}(r_i,r_j)\).
(iii) If \(a_i>0\) for all \(i\), \(\pi_{\mathbf{a}}^{\tau}\) is Pareto optimal
among all distributions with respect to
\((\mathbb{E}_\pi[r_1],\ldots,\mathbb{E}_\pi[r_K],-\mathrm{KL}(\pi\,\|\,\pi_{\mathrm{ref}}))\).
Otherwise, it is weakly Pareto optimal.
\end{proposition}

The proof is in Appendix~\ref{app:tilt_properties}.
To the extent that the
stationary policy is approximated by \(\pi_{\mathbf{a}}^{\tau}\), increasing
\(\bar\gamma\) increases both the expected weighted reward and the divergence
from the reference model. To the same extent, the trade-off between rewards is
governed by their covariance, and the conditional model amortizes the
reward--KL trade-offs reachable by linear scalarization. These are statements about the exact tilted family, which satisfies the stationary condition to leading order (Theorem~\ref{prop:tilt}). Statement (ii) is at fixed \(\tau\). With the default scale, \(\tau\)
depends on \(\mathbf{a}\). The derivative along the controlled family then
acquires the additional term
\((\partial\tau/\partial a_i)\operatorname{Cov}_{\pi_{\mathbf{a}}^{\tau}}(r_{\mathbf{a}},r_j)\),
where \(\partial\tau/\partial a_i=-\tau(\Sigma_c\mathbf{a})_i/s_c(\mathbf{a})^2\)
above the floor (Appendix~\ref{app:tilt_properties}). Statements (i) and (iii)
are unaffected, since every member of the controlled family is a tilt with
some \(\tau>0\).

A first-order analysis of the idealized iteration shows that the old policy moves along the tilted family toward \(\pi_{\mathbf{a}}^{\tau}\), at the same rate for all control values (Appendix~\ref{app:trajectory}).

\subsection{Loss Weighting and Implementation}
\label{app:impl}

Near the optimum, \(\delta_\theta^z=O(\gamma)\). Without a weight, the loss at
large strengths therefore dominates the gradient. We multiply the per-control
objective by a weight \(\omega(\bar\gamma)>0\) proportional to
\(1/\bar\gamma\), capped at small strengths, which equalizes the magnitude of
the gradient across strengths (Appendix~\ref{app:option2_disc}).

\begin{proposition}[Invariance under control-dependent weighting]
\label{prop:invariance}
For any \(\omega(z)>0\) that depends only on the control variable, under
unlimited data and model capacity, the pointwise minimizer of
\(\mathbb{E}_{z}[\omega(z)J^z]\) coincides with that of \(J^z\) for
\(p(z)\)-almost every \(z\).
\end{proposition}

The weight must multiply the whole per-control objective, including the
anchor. Weighting only the NFT terms changes the stationary policy
(Appendix~\ref{app:weighting}).

\paragraph{Implementation.}
In practice, we use the self-normalized form of DiffusionNFT, which divides the
\(x_0\) regression of each branch by \(\operatorname{sg}(\operatorname{mean}|e|)\).
This form already equalizes the magnitude of the gradient across strengths, and \(\omega(\bar\gamma)\) then equalizes
the loss scale instead (Appendix~\ref{app:option2_disc}). We also impose a lower bound
\(n\ge|\psi_t|^{-1}\gamma_{\max}\bar\gamma_{\min}\operatorname{mean}|\delta^z|\) on
the normalizer. Without the bound, an \(O(1)\) pull-back toward the old policy
at \(\bar\gamma=0\) can dominate the gradient and shrink the step toward the
rewards (Appendix~\ref{app:option2_disc}).

\subsection{Conditioning, Training, and Control Sampling}
\label{app:param_details}

\paragraph{Conditioning and initialization.}
We map \(z\) to an embedding \(h_z\) by an MLP applied to sinusoidal
embeddings of \(\mathbf{a}\) and \(\bar\gamma\). The input of the MLP also
includes interaction terms between each \(a_i\) and \(\bar\gamma\), so that a
reward with \(a_i=0\) does not respond to \(\bar\gamma\)
(Appendix~\ref{app:cond}). We add \(h_z\) to the timestep embedding that
modulates the normalization layers of the backbone (e.g., AdaLN in diffusion
transformers \citep{peebles2023dit}), as in guidance-distilled models
\citep{meng2023distillation}. The backbone is fine-tuned with LoRA
\citep{hu2022lora} shared across all control values. The last layer of the MLP
and the LoRA outputs are initialized to zero, so that
\(v_\theta(\cdot;z)=v^{\mathrm{ref}}\) for every \(z\) at initialization. The
reference \(v^{\mathrm{ref}}\) is obtained by disabling the adapters and the
control embedding. The old policy is the same network with EMA parameters,
conditioned on \(z\) in the same way. Following DiffusionNFT, we use the
pre-trained model without classifier-free guidance as the reference. In
text-to-image, the reference is a checkpoint that already generates
high-quality images without guidance (Section~\ref{sec:exp_setup}).

\paragraph{Training procedure.}
Algorithm~\ref{alg:training} summarizes training. Before training, the reward
covariances \(\Sigma_c\) are estimated from reference rollouts. In each
iteration, every rollout group draws a condition \(c\) and a control variable
\(z\sim p(z)\), generates \(G\) samples with \(v^{\mathrm{old}}(\cdot;z)\) using
any solver, and evaluates all rewards. Each group then computes
\(Z_c(\mathbf{a})\) by Eq.~\eqref{eq:zc}, normalizes the weighted reward with
Eq.~\eqref{eq:normalization}, and minimizes the loss of
Eq.~\eqref{eq:loss_option1}. This loss requires one gradient-free evaluation of
\(v^{\mathrm{ref}}\) in addition to the evaluations of DiffusionNFT. After the
gradient steps, the old policy is updated by the EMA of \cref{sec:prelim}.

\paragraph{Sampling the control variables.}
We draw \(\mathbf{a}\) from a mixture of one-hot vectors, which identify
individual reward directions, and Dirichlet mixtures, which interpolate over
the simplex. We draw \(\bar\gamma\) with a point mass at zero, otherwise
from a density proportional to \(\bar\gamma^2\), which trains
large strengths more often
(Appendix~\ref{app:hparams} and Table~\ref{tab:design}).

\begin{algorithm}[!tbp]
\caption{DIAL}
\label{alg:training}
\begin{algorithmic}[1]
\Require Reference model \(v^{\mathrm{ref}}\); rewards \(r_1,\ldots,r_K\);
prompt set \(\mathcal{C}\); control distributions \(p(\mathbf{a})\),
\(p(\bar\gamma)\); maximal strength \(\gamma_{\max}\); anchor weight \(\kappa\);
group size \(G\); number of groups per iteration \(M\); EMA rate \(\eta\)
\State Initialize \(\theta\) from \(v^{\mathrm{ref}}\) with zero-initialized
control embedding and LoRA; \(\theta_{\mathrm{old}}\leftarrow\theta\)
\State Estimate \(\Sigma_c\) for all \(c\in\mathcal{C}\) from reference
rollouts
\For{each iteration}
  \State \(\mathcal{B}\leftarrow\emptyset\)
  \For{\(m=1,\ldots,M\)}
    \State Sample \(c\in\mathcal{C}\), \(\mathbf{a}\sim p(\mathbf{a})\),
    \(\bar\gamma\sim p(\bar\gamma)\); set \(z=(\mathbf{a},\bar\gamma)\),
    \(\gamma=\gamma_{\max}\bar\gamma\)
    \State Generate \(x_0^{1:G}\) with \(v^{\mathrm{old}}(\cdot;z)\) using any
    solver
    \State Evaluate \(r_i(x_0^g,c)\) for all \(i,g\); compute
    \(Z_c(\mathbf{a})\) by Eq.~\eqref{eq:zc} and \(\tilde r_{\mathbf{a}}\) by
    Eq.~\eqref{eq:normalization}
    \State \(\mathcal{B}\leftarrow\mathcal{B}\cup
    \{(c,z,x_0^g,\tilde r_{\mathbf{a}}(x_0^g,c))\}_{g=1}^{G}\)
  \EndFor
  \For{each mini-batch from \(\mathcal{B}\)}
    \State Sample \(t\), \(\epsilon\); set
    \(x_t=\alpha_t x_0+\sigma_t\epsilon\), \(v=\dot\alpha_t x_0+\dot\sigma_t\epsilon\)
    \State Evaluate \(v_\theta(x_t,c,t;z)\); evaluate
    \(v^{\mathrm{old}}(x_t,c,t;z)\) and \(v^{\mathrm{ref}}(x_t,c,t)\) without
    gradients
    \State Compute the loss by Eq.~\eqref{eq:loss_option1} and update \(\theta\)
  \EndFor
  \State \(\theta_{\mathrm{old}}\leftarrow\eta\theta_{\mathrm{old}}+(1-\eta)\theta\)
\EndFor
\end{algorithmic}
\end{algorithm}

\section{Extended Discussion}
\label{app:discussion}

This section collects discussions that support the main text but are not
needed to follow it. Proofs are given in Appendix~\ref{app:proofs}.

\subsection{Guidance Interpretation of the Reward Directions}
\label{app:guidance_interp}

For \(\alpha_t>0\), the posterior expected reward
\(\rho_i^z(x_t)=\mathbb{E}_{\pi_{\mathrm{old}}^z}[r_i\mid x_t,c]\) satisfies
\(\nabla_{x_t}\rho_i^z=(\alpha_t/\sigma_t^2)
\operatorname{Cov}_{\pi_{\mathrm{old}}^z}(r_i,x_0\mid x_t,c)\)
(Appendix~\ref{app:tweedie}), and hence
\begin{align}
\Delta_i^z=\frac{\psi_t\sigma_t^2}{\alpha_t}\nabla_{x_t}\rho_i^z(x_t).
\end{align}
The coefficient converts the gradient into the velocity parameterization.
Interpreting \(\rho_i^z\) as the probability of optimality given \(x_t\),
classifier guidance would use \(\nabla_{x_t}\log\rho_i^z\). Since
\(\nabla\rho_i^z=\rho_i^z\nabla\log\rho_i^z\), each \(\Delta_i^z\) is a
classifier-guidance direction reweighted by \(\rho_i^z(x_t)\). The decomposition
in Eq.~\eqref{eq:linear_decomp} is the linearity of \(\nabla\rho\) in the reward.
This linearity does not hold for \(\nabla\log\rho\), which distinguishes the
decomposition from summing log-likelihood gradients as in composable diffusion
\citep{liu2022composable}.
The simplex constraint on \(\mathbf{a}\) is not needed for linearity. Without
normalization, it keeps \(r_{\mathbf{a}}\in[0,1]\). With the default scale of
Eq.~\eqref{eq:zc}, \(Z_c(\mathbf{a})\) is homogeneous of degree one in
\(\mathbf{a}\) above the floor. Multiplying \(\mathbf{a}\) by a positive
constant therefore has no effect up to the floor. With the shared scale of
Eq.~\eqref{eq:zc_shared}, such a rescaling is equivalent, up to clipping, to
multiplying \(\gamma\) by the constant. The simplex constraint removes this
redundancy.

\subsection{Forward Consistency}
\label{app:forward_disc}

The optimality results assume
\(v^{\mathrm{old}}(x_t,c,t;z)=\mathbb{E}_{\pi_{\mathrm{old}}^z}[v\mid x_t,c]\),
i.e., that the velocity field used for data collection is the optimal velocity
field of the distribution it generates. This holds only approximately. A
finite-step solver introduces discretization error, and an EMA of parameters is
in general not the optimal velocity field of any distribution. Even with an
exact solver, the per-iteration optimum \(v^{\mathrm{old}}+2\gamma\Delta^z\)
agrees with the velocity field of \(\pi_{\mathrm{old}}^z\) tilted by
\(\exp(2\gamma r)\) only up to \(O(\gamma^2)\) (Appendix~\ref{app:tilt}). The
same holds at stationarity with the residual \(R_\tau=O(\tau^2)\) of
Theorem~\ref{prop:tilt}. Forward consistency is therefore itself a first-order
assumption, compatible with the first-order statements of
Section~\ref{sec:tilt}. With the discrepancy
\(e^z:=\mathbb{E}_{\pi_{\mathrm{old}}^z}[v\mid x_t,c]-v^{\mathrm{old}}(\cdot;z)\),
the per-iteration minimizer for a reward \(r\) becomes
(Appendix~\ref{app:forward})
\begin{align}
v_{\theta^*}=v^{\mathrm{old}}+2\gamma\Delta_r^z+\gamma\big(2\rho_r^z(x_t)-1\big)e^z.
\end{align}
The normalization of Section~\ref{sec:normalization} centers the reward at
\(1/2\), so that \(\mathbb{E}[2\rho_r^z(x_t)-1]=0\) over \(x_t\) in the population
limit. The component of the bias driven by the average discrepancy is therefore
removed. What remains is driven by the covariation between \(e^z\) and the
posterior expected reward. The bias vanishes neither pointwise nor, in general,
on average. With a finite group, the group mean includes the sample itself,
and thus the centering holds only up to \(O(1/G)\). A leave-one-out mean
removes this deviation.
Centering leaves \(2\rho_r^z(x_t)-1<0\) on part of the \(x_t\), where the term
pushes \(v^{\mathrm{old}}\) away from its own velocity field.

\subsection{Normalization: Clipping, Scale of Individual Rewards, and
Dependence of the Scale on the Reward Importance}
\label{app:reward_scale}

\paragraph{Clipping.}
The clipping in Eq.~\eqref{eq:normalization} keeps \(\tilde r_{\mathbf{a}}\in[0,1]\),
so that it remains an optimality probability and neither branch of the loss
receives a negative weight. Clipping is not needed for the optimality results,
because the coefficient of \(\|\delta_\theta^z\|^2\) in the loss is
\(\tilde r_{\mathbf{a}}+(1-\tilde r_{\mathbf{a}})=1\) for any real
\(\tilde r_{\mathbf{a}}\). The pointwise minimizer
\(\gamma\,\mathbb{E}[(2\tilde r_{\mathbf{a}}-1)\delta^z\mid x_t]\) is therefore
unchanged without clipping. When clipping is active, \(\tilde r_{\mathbf{a}}\)
is a nonlinear function of \(r_{\mathbf{a}}\), and
Proposition~\ref{prop:normalization} holds only approximately. Choosing
\(\zeta\) such that
\(|r_{\mathbf{a}}-\bar r_{\mathbf{a}}^z(c)|\le Z_c(\mathbf{a})\) for most
samples makes clipping rare. In our experiments with \(\zeta=2\), 4.6\% of the samples in text-to-image and 2.4\% in video-to-audio were clipped during training. With the default scale, the threshold is \(\zeta\)
reference standard deviations of \(r_{\mathbf{a}}\) itself. The clipping
frequency is therefore comparable across values of \(\mathbf{a}\). With the
shared scale, it varies with \(\mathbf{a}\) through the spreads of and
correlations between the rewards.

\paragraph{Scale of individual rewards.}
The fixed transformations that map raw scores to \(r_i\in[0,1]\) determine what
each \(a_i\) means. A reward that spreads more within a group contributes a
larger direction for the same \(a_i\). The transformations should therefore give
the rewards comparable within-prompt spreads under \(\pi_{\mathrm{ref}}\), e.g.,
by setting the bounds of each affine map from quantiles of the reward under
\(\pi_{\mathrm{ref}}\). Then \(\mathbf{a}\) expresses relative importance in
standardized units. This amounts to per-reward standardization with statistics
frozen at the reference model. Such standardization prevents a reward with a
large raw scale from dominating the update, which is the concern that motivates
per-reward normalization in ParetoSlider \citep{golan2026paretoslider}. It
achieves this without tying the statistics to the policy being trained. With
the shared scale, this standardization is also needed for \(\bar\gamma\) to
have a comparable meaning across reward importances. With the default scale,
it is not needed, since the overall scale of \(r_{\mathbf{a}}\) is removed by
\(Z_c(\mathbf{a})\).

\paragraph{Dependence of the scale on the reward importance.}
Any policy-independent scale leads to the same family of stationary policies,
parameterized differently. Since
\(\pi_{\mathbf{a}}^{\tau}\propto\pi_{\mathrm{ref}}\exp(\mathbf{w}^{\top}\mathbf{r})\)
with \(\mathbf{w}=\tau\mathbf{a}\in\mathbb{R}_{+}^{K}\), the reachable
distributions are \(\{\pi_{\mathrm{ref}}e^{\mathbf{w}^{\top}\mathbf{r}}\}\)
for either choice. Every member is a KL-regularized optimum of some linear
scalarization, and Proposition~\ref{prop:tilt_properties}(iii) applies. What
differs is the map from \((\mathbf{a},\bar\gamma)\) to \(\mathbf{w}\). With the
shared scale,
\(\mathbf{w}=\gamma_{\max}\bar\gamma\,\mathbf{a}/(\kappa Z_c^{\mathrm{sh}})\),
and \(\bar\gamma\) sets the \(\ell_1\) norm of \(\mathbf{w}\), namely \(\tau\).
This fixes the exchange rate \(1/\tau\) between reward and divergence. With the default scale,
\(\mathbf{w}=\gamma_{\max}\bar\gamma\,\mathbf{a}/(\kappa\zeta s_c(\mathbf{a}))\)
above the floor, and \(\bar\gamma\) sets the \(\Sigma_c\)-norm
\(\|\mathbf{w}\|_{\Sigma_c}=\sqrt{\mathbf{w}^{\top}\Sigma_c\mathbf{w}}
=\tau\operatorname{std}_{\pi_{\mathrm{ref}}}(r_{\mathbf{a}})\). This quantity is
simultaneously the expansion parameter of Theorem~\ref{prop:tilt} and the
first-order gain in expected weighted reward in units of its reference
standard deviation. To second order, it also equals
\(\sqrt{2\,\mathrm{KL}(\pi_{\mathbf{a}}^{\tau}\,\|\,\pi_{\mathrm{ref}})}\),
since
\(\mathrm{KL}(\pi_{\mathbf{a}}^{\tau}\,\|\,\pi_{\mathrm{ref}})
\approx\tau^2\operatorname{Var}_{\pi_{\mathrm{ref}}}(r_{\mathbf{a}})/2\).
At fixed \(\bar\gamma\), varying \(\mathbf{a}\) thus traces, to first order,
the front of \(\max_\pi\mathbb{E}_\pi[r_{\mathbf{a}}]\) subject to a fixed
divergence budget, which corresponds to the constrained form of KL-regularized
optimization. With the shared scale, the divergence at fixed \(\bar\gamma\)
depends on \(\mathbf{a}\) through the correlations between rewards. A
combination of conflicting rewards, which is harder to improve, moves less.

The default scale has the following consequences. (i) The accuracy of the
first-order characterization is uniform in \(\mathbf{a}\)
(Eq.~\eqref{eq:budget}), and thus \(\kappa\) can be chosen once to keep all
values of \(\mathbf{a}\) in the regime where it holds. (ii) Up to the floor, it
is exactly invariant to rescaling \(\mathbf{a}\). (iii) It needs no additional
rollouts or reward evaluations, because \(\Sigma_c\) comes from the reference
rollouts used for any frozen scale. It also has costs. (a) The exchange rate
\(1/\tau\) varies with \(\mathbf{a}\), and thus \(\bar\gamma\) no longer denotes
a single price of divergence. (b) Rewards with small reference spread are
pushed hard. For a binary reward with success probability \(p\approx0\) under
\(\pi_{\mathrm{ref}}\), \(\operatorname{std}\approx\sqrt p\) and
\(\tau\approx\gamma_{\max}\bar\gamma/(\kappa\zeta\sqrt p)\), which multiplies the
success odds by roughly \(e^{\tau}\). Although the gain is one standard deviation
in the standardized unit, the third moment of such a reward is large, and the
first-order characterization is inaccurate. The floor \(s_{\min}\) is therefore
essential. It bounds \(\tau\le\gamma_{\max}\bar\gamma/(\kappa\zeta s_{\min})\), as
does the shared scale. (c) When \(\mathbf{a}\) puts weight on conflicting
rewards, \(\mathbf{a}^{\top}\Sigma_c\mathbf{a}\) can be small, and its estimate
from a few rollouts can be noisy. The floor, a covariance pooled over prompts
(Appendix~\ref{app:aggregation}), or shrinkage of \(\Sigma_c\) toward it
mitigates this. (d) Along the controlled family, the sensitivity of
Proposition~\ref{prop:tilt_properties}(ii) acquires the term from the dependence
of \(\tau\) on \(\mathbf{a}\). Which choice is preferable depends on whether
\(\bar\gamma\) should denote a price of divergence or an amount of movement. We
use the default because the analysis of Section~\ref{sec:tilt} controls the
latter.

\subsection{Comparison with Within-Group Normalization}
\label{app:within_group}

Normalizing by the within-group spread \(s_c^z\) of \(r_{\mathbf{a}}\) under
\(\pi_{\mathrm{old}}^z\) has two effects, which should be distinguished. First,
the effective inverse temperature becomes approximately proportional to
\(1/s_c^z\), so that it depends on \(\mathbf{a}\) and the divergence
\(\tau^2\operatorname{Var}(r_{\mathbf{a}})/2\) is approximately constant across
\(\mathbf{a}\). This alone is not a defect. At the first iteration,
\(s_c^z=s_c(\mathbf{a})\), and the normalization coincides, up to \(\zeta\)
and the floor, with our default scale. This scale parameterizes the same tilted
family by an approximate divergence budget
(Appendix~\ref{app:reward_scale}). Second, \(s_c^z\) is a statistic of the
policy being trained. At stationarity, the effective inverse temperature
becomes \(\gamma/(\kappa s^{\infty})\), where \(s^{\infty}\) is the spread under
the stationary policy. Since the spread typically shrinks as the policy
specializes, stronger specialization increases the effective inverse
temperature. This positive feedback can amplify specialization, and the
stationary policy is no longer a tilt with a temperature determined by the
control variables. This second effect is what breaks the characterization, and
freezing the statistics at the reference model is what removes it. Normalizing
each reward by its own within-group spread, as in ParetoSlider
\citep{golan2026paretoslider}, has the same issue. It additionally makes the
effective reward importance \(a_i/s_i^z(c)\) depend on the current policy.
Per-reward standardization frozen at the reference model
(Appendix~\ref{app:reward_scale}) instead keeps the reward importance fixed.
Dividing advantages by a within-group standard deviation is also known to
introduce a difficulty-dependent bias in group-relative policy optimization
\citep{liu2025drgrpo}. Finally, the NFT loss is affine in the optimality
probability. As long as clipping is inactive, the sum of per-reward losses
weighted by the reward importance therefore equals the loss of the weighted
reward \(r_{\ba}\) on the same samples. The difference between the
two aggregation schemes thus lies mainly in the normalization.

\subsection{Aggregation over Prompts}
\label{app:aggregation}

Theorem~\ref{prop:tilt} and Proposition~\ref{prop:tilt_properties} are stated per
prompt. Since \(1/\tau(z,c)=\kappa Z_c(\mathbf{a})/(\gamma_{\max}\bar\gamma)\),
the controlled family maximizes, for each \((\mathbf{a},\bar\gamma)\),
\begin{align}
\mathbb{E}_{c}\left[\mathbb{E}_{\pi}[r_{\mathbf{a}}(x_0,c)]
-\frac{\kappa Z_c(\mathbf{a})}{\gamma_{\max}\bar\gamma}
\mathrm{KL}\big(\pi(\cdot\mid c)\,\|\,\pi_{\mathrm{ref}}(\cdot\mid c)\big)\right],
\end{align}
in which the divergence of each prompt is weighted by \(Z_c(\mathbf{a})\).
Pareto optimality over prompts therefore holds with respect to the expected
rewards and the \(Z_c(\mathbf{a})\)-weighted divergence. A prompt-independent
scale turns this into an ordinary KL-regularized objective with a single
temperature for each \(\mathbf{a}\). For the default scale, it is
\(Z(\mathbf{a})=\zeta\max(\sqrt{\mathbf{a}^{\top}\bar\Sigma\mathbf{a}},s_{\min})\)
with the within-prompt covariance averaged over training prompts,
\(\bar\Sigma=\mathbb{E}_c[\Sigma_c]\) (not the covariance over prompts, which
also contains the variation of the mean reward across prompts). For the shared
scale, it is the average of Eq.~\eqref{eq:zc_shared} over training prompts. A
prompt-independent scale avoids the estimation noise of per-prompt statistics
computed from a few reference rollouts. It also makes the meaning of
\(\bar\gamma\) on unseen prompts easier to state. The cost is a
prompt-dependent spread of the standardized reward, so that
Eq.~\eqref{eq:budget} holds only on average over prompts. An intermediate choice is to shrink each \(\Sigma_c\) toward \(\bar\Sigma\).
The analysis requires the scale to be independent of the policy, not to be
exact. An error in \(\bar\Sigma\) multiplies \(\tau(z,c)\) by a constant for
each \(\mathbf{a}\). The tilted family is kept, and only the \(\bar\gamma\)
axis is rescaled. In text-to-image, a bootstrap over the 128 training prompts
gives a relative standard deviation of \(2\%\) to \(6\%\) for
\(\sqrt{\mathbf{a}^{\top}\bar\Sigma\mathbf{a}}\), largest at the sketch end. It
does not include the noise of the 24 rollouts per prompt.

\subsection{Interpretation of the Anchor}
\label{app:anchor_disc}

For stochastic samplers in which both models share the diffusion coefficient,
the drift of the reverse-time SDE is an affine function of the velocity with
time-dependent coefficients shared by both models. The KL divergence between
the path measures is then a time-weighted integral of
\(\mathbb{E}\|v_\theta-v^{\mathrm{ref}}\|_2^2\). The anchor is therefore a
surrogate of path-space KL regularization with a different time weighting.
Under unlimited capacity, the minimization decouples pointwise in \((x_t,t)\).
Hence, the stationary analysis does not depend on this weighting, which
matters only with finite capacity.

\subsection{Choice of \texorpdfstring{\(\kappa\)}{kappa} and Speed of Convergence}
\label{app:kappa}

At stationarity, only \(\gamma/\kappa=(\gamma_{\max}/\kappa)\bar\gamma\)
matters. Hence, \(\gamma_{\max}/\kappa\) is the maximal inverse temperature in
the standardized unit, and \(\bar\gamma\) selects a point below it. With the
default scale, \(S=\gamma_{\max}/(\kappa\zeta)\) is, by Eq.~\eqref{eq:budget},
the maximal first-order gain in reference standard deviations, which gives a
direct way to set the range. Choosing \(S\approx1\) keeps every
\(\mathbf{a}\) within the regime covered by the analysis. Choosing it larger
extends the range of strengths selectable at inference time, at the price that
strengths above \(1/S\) are supported only empirically. A larger value also
increases the number of iterations needed to approach stationarity, as shown
next. During training, Eq.~\eqref{eq:anchored_opt} can be written as
\begin{align}
v_{\theta^*}-v^{\mathrm{ref}}
=\frac{1}{1+\kappa}\big(v^{\mathrm{old}}-v^{\mathrm{ref}}\big)
+\frac{2\gamma}{1+\kappa}\tilde\Delta^z,
\end{align}
and thus \(\kappa\) also sets the per-iteration contraction toward the
reference. With \(\gamma_{\max}\) and \(\zeta\) fixed, the range is chosen
through \(\kappa=\gamma_{\max}/(S\zeta)\), and the two roles of \(\kappa\) are
coupled. By Proposition~\ref{prop:trajectory}, the old policy approaches its
stationary tilt geometrically with rate \(\bar\eta\), where
\(1-\bar\eta=(1-\eta)\kappa/(1+\kappa)\). The characteristic number of
iterations is therefore
\begin{align}
\frac{1}{1-\bar\eta}=\frac{1+\kappa}{(1-\eta)\kappa}
=\frac{1}{1-\eta}+\frac{S\zeta}{(1-\eta)\gamma_{\max}},
\end{align}
which grows linearly with the range \(S\). For example, with the EMA rate
\(\eta=0.85\) of our text-to-image model, where the old policy is updated
after every 12 steps, \(\kappa=0.1\) gives \(73\) updates, or about \(18\)
epochs of 48 steps. In the toy experiments, the conditional model
approaches stationarity about as fast as models trained at a fixed \(z\). The
number of iterations for \(\tau_{\mathrm{eff}}\) to reach \(90\%\) of its final
value is, on average over seeds, \(1.0\) to \(1.8\) times that of the fixed-\(z\) models, i.e., \(1.5\)
to \(2.7\) characteristic times (Appendix~\ref{app:toy_results}).
In text-to-image, Appendix~\ref{app:t2i_results} compares the main model with
a model trained without the anchor (Table~\ref{tab:design}).

\subsection{Conditioning on the Control Variables}
\label{app:cond}

The embedding of the control variables is
\begin{align}
h_z=\mathrm{MLP}_\theta\big(\big[\mathrm{PE}(\mathbf{a});\mathrm{PE}(\bar\gamma);
\{a_i(\mathrm{PE}(\bar\gamma)-\mathrm{PE}(0))\}_{i=1}^{K}\big]\big),
\label{eq:cond}
\end{align}
where \(\mathrm{PE}\) is a sinusoidal embedding applied to each component,
\(\mathrm{PE}(\mathbf{a})=[\mathrm{PE}(a_1);\ldots;\mathrm{PE}(a_K)]\). The
interaction terms vanish at \(\bar\gamma=0\) and for every reward with
\(a_i=0\). The strength therefore enters through each reward in proportion to
its weight, and a reward that is absent does not respond to \(\bar\gamma\).

\subsection{Accuracy of the First-Order Characterization}
\label{app:tilt_disc}

\paragraph{Scope.}
We do not claim that the stationary policy equals \(\pi_{\mathbf{a}}^{\tau}\)
exactly. Converting the residual bound of Theorem~\ref{prop:tilt} into a bound on
the distance between the stationary policy and \(\pi_{\mathbf{a}}^{\tau}\)
requires stability of the solution of Eq.~\eqref{eq:stationary_tau} under
perturbations, which we do not analyze. For the iteration started from the
reference model, Proposition~\ref{prop:trajectory} gives the converse direction
at first order. It shows that the old policy stays within \(O(\tau^2)\) of the
tilted family uniformly in the iteration count. The properties of the
stationary condition in \cref{prop:exact} do not need this expansion.
Theorem~\ref{thm:allstrength} solves the stationary condition at every strength
when its conditional expectation is taken along the reverse diffusion of the
model, and it bounds the distance between this solution and
\(\pi_{\mathbf{a}}^{\tau}\).

\paragraph{Implicit Euler step.}
By Eq.~\eqref{eq:integral_rep}, the tilted family solves an ordinary
differential equation in the inverse temperature. The stationary condition in
Eq.~\eqref{eq:stationary_tau} is one implicit Euler step of size \(\tau\) whose
right-hand side is evaluated at the end point \(\pi^\infty\). In a scalar
caricature in which the covariance \(C_u\) decreases along the path,
\(\tau C_\tau<\int_0^\tau C_u\,du\), and the implicit condition
\(\int_0^{u^*}C_u\,du=\tau C_{u^*}\) is met at some \(u^*<\tau\). This
prediction can be checked empirically, since
\(\mathbb{E}_{\pi_{\mathbf{a}}^{\tau}}[r_{\mathbf{a}}]
=\mathbb{E}_{\pi_{\mathrm{ref}}}[r_{\mathbf{a}}e^{\tau r_{\mathbf{a}}}]
/\mathbb{E}_{\pi_{\mathrm{ref}}}[e^{\tau r_{\mathbf{a}}}]\) can be estimated from
reference rollouts for moderate \(\tau\). Theorem~\ref{thm:allstrength}
replaces this caricature by an exact expression for the trajectory form of the
stationary condition. Its
solution has the expected weighted reward of the tilted family averaged over
inverse temperatures from \(0\) to \(2\tau\), which is below
\(\mathbb{E}_{\pi_{\mathbf{a}}^{\tau}}[r_{\mathbf{a}}]\) when the variance of
\(r_{\mathbf{a}}\) decreases along the family.

\paragraph{Size of the expansion parameter.}
By the law of total variance, the posterior spreads entering \(\mathcal{K}_u\)
are on average no larger than the spread of \(r_{\mathbf{a}}\) under
\(\pi_{\mathrm{ref}}(\cdot\mid c)\). With the default scale,
\(\tau(z,c)\operatorname{std}_{\pi_{\mathrm{ref}}}(r_{\mathbf{a}})
\le S\bar\gamma\) for every \(\mathbf{a}\), with
equality above the floor (Eq.~\eqref{eq:budget}). With the shared scale,
\(\operatorname{std}_{\pi_{\mathrm{ref}}}(r_{\mathbf{a}})\le\sum_ia_is_{c,i}\).
The same bound therefore holds approximately when the rewards have comparable
spreads. It can be exceeded by a factor
\(\max_is_{c,i}/(\frac1K\sum_is_{c,i})\) for a one-hot \(\mathbf{a}\) on the
reward with the largest spread.
More precisely, let
\(\chi=\sup_{u\in[0,\tau]}\|\mathcal{K}_u\|
/(\operatorname{std}_{\pi_{\mathrm{ref}}}(r_{\mathbf{a}})\,
\|\operatorname{Cov}_{\pi^\infty}(r_{\mathbf{a}},x_0\mid x_t,c)\|)\), a
normalized third mixed moment of the tilted posteriors. By
Theorem~\ref{prop:tilt}, the residual relative to the first-order term is at
most \(\tau\operatorname{std}_{\pi_{\mathrm{ref}}}(r_{\mathbf{a}})\chi/2\),
which equals \(S\bar\gamma\chi/2\) above the floor. The condition
\(\bar\gamma\lesssim1/S\) is thus sufficient when \(\chi=O(1)\). For jointly
Gaussian \((r_{\mathbf{a}},x_0)\), \(\chi=0\). Then
\(\pi_{\mathbf{a}}^{\tau}\) satisfies the stationary condition at every
\(\bar\gamma\) (Appendix~\ref{app:tilt}), and the idealized iteration converges
to it (Appendix~\ref{app:trajectory}). For rewards that switch between two
levels, \(\chi\) is large.

\paragraph{Large strengths.}
For \(\bar\gamma>1/S\), the stationary policy may deviate
from the tilted family. Theorem~\ref{thm:allstrength} describes this range for
the trajectory form of the stationary condition. The expected weighted reward
of its solution is
\(\frac{1}{2\tau}\log\mathbb{E}_{\pi_{\mathrm{ref}}}[e^{2\tau r_{\mathbf{a}}}]\),
which is monotone in \(\bar\gamma\) and approaches the maximum of
\(r_{\mathbf{a}}\). The theorem does not show that training reaches this
solution, and we treat this range as one to be evaluated empirically rather
than excluded. The implicit Euler interpretation predicts
the direction of the deviation, namely undershooting and a sublinear growth of
the effective inverse temperature. The expression above and the tilted-family
prediction
\(\mathbb{E}_{\pi_{\mathrm{ref}}}[r_{\mathbf{a}}e^{\tau r_{\mathbf{a}}}]
/\mathbb{E}_{\pi_{\mathrm{ref}}}[e^{\tau r_{\mathbf{a}}}]\) provide reference
curves against which the trained model can be measured as a function of
\(\bar\gamma\). The constant \(S\), i.e., \(\kappa\), should be chosen such
that the reward--\(\bar\gamma\) curve remains monotone over the whole range,
which is checked empirically. The approximation is particularly weak for
rewards with large third moments, such as binary rule-based rewards whose
success probability under the reference model is close to \(0\) or \(1\). For
these rewards, the expansion parameter understates the deviation, even for
\(\bar\gamma\le1/S\). Here, the floor \(s_{\min}\) limits the inverse
temperature without restoring accuracy (Appendix~\ref{app:reward_scale}).
For example, with \(p=0.01\) and
\(\tau\operatorname{std}_{\pi_{\mathrm{ref}}}(r)=1\), the first-order prediction
of the success probability is about \(0.11\), whereas the tilted distribution
gives about \(0.996\) and the solution of Theorem~\ref{thm:allstrength} gives
about \(0.77\). For such rewards, even the range covered by the first-order
analysis should be validated empirically.

\paragraph{Saturation.}
In both domains, the response saturates by \(\bar\gamma=\frac12\)
(\cref{sec:strength}), far beyond \(1/S\). Two effects contribute. The
rewards are bounded, and along the tilted family the expected reward grows at
the rate of its variance under the tilted distribution
(Proposition~\ref{prop:tilt_properties}(i)), which vanishes as the
distribution concentrates on high rewards. In addition, the implicit Euler
interpretation predicts a sublinear growth of the effective inverse
temperature. Without the anchor (\(S=\infty\)), the response saturates earlier
in text-to-image (Table~\ref{tab:design}). The sketch score at
\(\bar\gamma=\frac18\) is already within \(0.02\) of its maximum, whereas with
\(S=50\) it keeps rising up to \(\bar\gamma=\frac12\).

\paragraph{Relation to composing separately fine-tuned models.}
Linearly combining models fine-tuned separately for each reward approximates
\(v^{\pi_{\mathbf{a}}^{\tau}}-v^{\mathrm{ref}}\) by
\(\sum_ia_i(v^{\pi_{\mathbf{e}_i}^{\tau}}-v^{\mathrm{ref}})\). By
Eq.~\eqref{eq:integral_rep}, both this combination and
Eq.~\eqref{eq:stationary_tau} are exact to first order. At second order, the
exact term is \((\tau^2/2)\psi_t\sum_{i,j}a_ia_j\mathcal{K}^{ij}_0\), with
\(\mathcal{K}^{ij}_0=\mathbb{E}_{\pi_{\mathrm{ref}}}[(r_i-\rho^{(i)})(r_j-\rho^{(j)})(x_0-m_0)\mid x_t]\).
The separate combination retains only the diagonal terms, whereas the residual
of Theorem~\ref{prop:tilt} involves only the weighted reward. Neither error is
uniformly smaller. The practical difference is that DIAL needs neither
separate models nor multiple evaluations per step.

\subsection{Loss Weighting}
\label{app:option2_disc}

\paragraph{Choice of exponent.}
We use
\begin{align}
\omega(\bar\gamma)=\frac{1}{\gamma_{\max}\max(\bar\gamma,\bar\gamma_{\min})},
\label{eq:option1}
\end{align}
where \(\bar\gamma_{\min}\in(0,1]\) caps the weight at small strengths. For the loss of
Eq.~\eqref{eq:loss_option1}, the exponent determines what is equalized across \(\bar\gamma\). The default
exponent \(1\) equalizes the magnitude of the
gradient with respect to the network output, whereas
\((\gamma_{\max}\max(\bar\gamma,\bar\gamma_{\min}))^{-2}\) equalizes the loss scale.
Both leave the optimum unchanged by Proposition~\ref{prop:invariance}, but they
differ in speed. For a fixed learning rate, gradient descent contracts the
residual toward the per-iteration target at a rate proportional to
\(\omega\). The exponent \(2\) therefore makes the approach at large
\(\bar\gamma\) slower by a factor \(\propto\bar\gamma^{-2}\), and the strength
reached after a finite number of iterations falls short at large
\(\bar\gamma\).
The exponent \(0\) equalizes the rates but lets large strengths
dominate the gradient.

\paragraph{Self-normalized variant.}
DiffusionNFT replaces the time-dependent weighting by a self-normalized \(x_0\)
regression on each branch. In the \(\delta\)-form, we define the branch
residuals
\begin{align}
e_\pm=\frac{\delta_\theta^z\mp\gamma\delta^z}{\psi_t},
\qquad
e_{\mathrm{ref}}=\frac{v_\theta(x_t,c,t;z)-v^{\mathrm{ref}}(x_t,c,t)}{\psi_t},
\end{align}
and the normalizers
\(n_\pm=\operatorname{sg}(\operatorname{mean}|e_\pm|)+\xi\) and
\(\bar n=\tilde r_{\mathbf{a}}n_++(1-\tilde r_{\mathbf{a}})n_-\). Here,
\(\operatorname{sg}\) is the stop-gradient, and the mean is over the dimensions
of a single sample. The per-sample loss is
\begin{align}
\ell^{\mathrm{SN}}(\theta)
=\tilde r_{\mathbf{a}}\frac{\|e_+\|_2^2}{n_+}
+(1-\tilde r_{\mathbf{a}})\frac{\|e_-\|_2^2}{n_-}
+\kappa\frac{\|e_{\mathrm{ref}}\|_2^2}{\bar n}.
\label{eq:option2}
\end{align}
For \(\gamma>0\), the NFT part equals \(\gamma\) times the adaptive loss of
DiffusionNFT with \(\xi=0\) (Appendix~\ref{app:option2}). Since the normalizers
depend on \((x_0,\epsilon)\), this is a per-sample reweighting. Within an
iteration, \(n_+\neq n_-\) in general. The coefficient of
\(\|\delta_\theta^z\|^2\) then becomes \(\tilde r_{\mathbf{a}}/n_++(1-\tilde
r_{\mathbf{a}})/n_-\), and the minimizer is no longer proportional to
\(\mathbb{E}[(2\tilde r_{\mathbf{a}}-1)\delta^z]\). Since
\(e_+-e_-=-2\gamma\delta^z/\psi_t\), this deviation grows with \(\gamma\). At a
fixed point, however, \(\delta_\theta^z=0\), and thus \(n_+=n_-=\bar n\). The
stationary condition is then that of \cref{eq:loss_option1} with the posterior
reweighted by \(1/\operatorname{mean}|v-v^\infty|\) (\cref{prop:exact}). The
properties in \cref{prop:exact} therefore hold for this loss, whereas the
first-order match with \(\pi_{\mathbf{a}}^{\tau}\) also requires this weight
to vary little within a posterior. A weight that favors samples near the
posterior mean typically shrinks the step. This agrees with the larger
shortfall of the self-normalized toy model (Table~\ref{tab:toy_gain}), whose
residual has only two dimensions. The
residuals are \(O(\gamma)\), and \(\|e\|^2/\operatorname{mean}|e|\) is
homogeneous of degree one. This loss alone therefore equalizes the magnitude of
the output gradient across \(\bar\gamma\), while the loss scale remains
\(O(\gamma)\).
To also equalize the loss scale, it should be
multiplied by Eq.~\eqref{eq:option1}, not by the weight with exponent \(2\),
which would yield an \(O(1/\gamma)\) scale. Without the weight, small strengths end near full strength
(\cref{tab:design}), probably because they are drawn rarely and contribute too little to the gradient
(Appendix~\ref{app:t2i_results}).

\paragraph{Pull-back at zero strength.}
The output gradient \(2e/(\psi_t n)\) is homogeneous of degree zero in the
residual (Appendix~\ref{app:option2}). At \(\bar\gamma=0\), where
\(e_\pm=\delta_\theta^z/\psi_t\), the NFT part therefore pulls \(v_\theta\)
toward \(v^{\mathrm{old}}\) with a force of magnitude \(O(1)\) however small the
residual is, as long as it exceeds \(\xi\). This gradient points in the
direction in which the shared adapters have moved, which is the same for all
samples of a batch. It therefore adds up coherently in the parameter gradient,
whereas the reward terms at \(\bar\gamma>0\) are dominated by the noise
residual and largely cancel. With an adaptive optimizer such as Adam, the
coherent pull-back can dominate the second-moment normalization and shrink the
effective step along the reward direction. The
remedy is a lower bound on the normalizer,
\(n\ge|\psi_t|^{-1}\gamma_{\max}\bar\gamma_{\min}\operatorname{mean}|\delta^z|\).
It makes the normalizer constant for \(\bar\gamma\lesssim\bar\gamma_{\min}\),
i.e., reverts to the weighting of Eq.~\eqref{eq:option1} there, and does not
change the optimum. The weighting of Eq.~\eqref{eq:option1} has no such term, since its
gradient vanishes with \(\delta_\theta^z\).

\subsection{Computational Cost}
\label{app:cost}

Compared with DiffusionNFT, the only additional network evaluation in the loss
is the gradient-free forward pass of \(v^{\mathrm{ref}}\) for the anchor. With
LoRA, \(v^{\mathrm{old}}\) and \(v^{\mathrm{ref}}\) come from the same backbone
by switching adapters, and the control embedding adds negligible cost. The main
additional cost is statistical. Since each group covers one point of the
control space, more groups per iteration may be needed than in fixed-reward
DiffusionNFT. At inference, an image takes \(0.69\)\,s for ours at any
strength, \(0.75\)--\(0.81\)\,s for Rewarded Soups, which re-merges the weights
for each \(\ba\), and \(1.31\)\,s with two and \(1.92\)\,s with three network
evaluations per step for Diffusion Blend (H100, batch 8, 40 steps). Each
evaluation adds about \(0.6\)\,s. ParetoSlider interpolated with the reference needs two evaluations per step, and ParetoSlider with a scaled LoRA needs one (\cref{app:lora_scale}). Training took \(42\) H100 GPU-hours for our
text-to-image model and \(82\) for our video-to-audio model, about as long as
one ParetoSlider run (\(43\) and \(83\)). The two single-reward models that
Diffusion Blend and Rewarded Soups combine took \(81\) in text-to-image, about
twice as long as ours, and \(93\) in video-to-audio with torch.compile, which
our run did not use. These figures exclude the warm start shared by all
text-to-image models.

\subsection{Limitations}
\label{app:limitations}

The characterization holds to first order in \(\tau\), and we show the
convergence of the online iteration only at first order
(Proposition~\ref{prop:trajectory}). Beyond this regime, the
monotonicity in \(\bar\gamma\) is only empirical, the response saturates by
\(\bar\gamma=\frac12\), and \(\bar\gamma=0\) does not recover the reference
exactly. At the sketch end
of text-to-image and at both ends of video-to-audio, the single-reward models
reach higher held-out target scores than our model at \(\bar\gamma=1\), but
they lose more content or more of the other reward. They are trained with the
settings of ParetoSlider, whose objective differs from ours. We conjecture
that the difference comes from the objective as well as from training one
model for all controls, in which each end at full strength receives a small
share of the rollouts. At the
photorealism end, Diffusion Blend keeps more content at an equal training
reward, although it needs one model per reward and extra network evaluations.
At the sketch end, ParetoSlider keeps more quality than ours at small strengths, both when interpolated with the reference and when its LoRA is scaled. The latter needs one network evaluation per step (\cref{app:lora_scale}).
A base model that needs classifier-free guidance gives a weak guidance-free
reference. We train our models with a single seed.
All experiments except those of Appendix~\ref{app:k3} use \(K=2\) rewards. For larger \(K\), per-prompt
covariances need more rollouts. The prompt-averaged \(\bar\Sigma\), or
shrinkage toward it, reduces this estimation noise
(Appendix~\ref{app:aggregation}). All
evaluators are automatic, and some held-out ones are close to the training
rewards (Appendix~\ref{app:heldout}).
On unseen prompts, the behavior depends on the generalization of the
conditional model, and strengths \(\bar\gamma>1\) or reward importances outside
the support of \(p(\mathbf{a})\) are extrapolations.

\subsection{Societal Impact}
\label{app:impact}

DIAL adapts image and audio generators to given rewards and lets users set the
strength of the adaptation at inference time. Like other advances in generative
models, it could be misused to produce misleading or harmful content, such as
realistic fake images or fake soundtracks for real videos. The reward
importance also decides whether a named sound is audible
(\cref{fig:v2a_examples}). A generated soundtrack can thus add or omit events,
a higher reward does not make it more faithful to what happened, and it should
be disclosed as generated when it accompanies real footage. The trained model
also inherits the biases of the reward models, and a larger strength may
amplify them.

\section{Experimental Details and Additional Results}
\label{app:exp_details}

\subsection{Setup Details}
\label{app:setup_details}

\paragraph{Text-to-image.}
We follow the SD3.5 setting of ParetoSlider to make the comparison direct.
The model is Stable Diffusion~3.5 Medium \citep{esser2024sd3} at
\(512\times512\) with LoRA of rank 32 on the attention projections. We also use
the same sampler and numbers of sampling steps, 24 images per prompt, guidance
scale \(1\), and the PickScore prompt set \citep{kirstain2023pickapic}. As in
ParetoSlider, training starts from a DiffusionNFT checkpoint warm-started on
PickScore and CLIPScore \citep{hessel2021clipscore}, which generates
high-quality images without
classifier-free guidance. We use this checkpoint as \(v^{\mathrm{ref}}\), so that \(\bar\gamma=0\)
recovers a usable model. The rewards are ParetoSlider's two conflicting
objectives, namely photorealism (PickScore with a photorealism prompt) and a
Qwen2.5-VL-based sketch reward \citep{bai2025qwen25vl}.

\paragraph{Video-to-audio.}
We fine-tune MMAudio \citep{cheng2025mmaudio} (medium, 44.1\,kHz), which
generates the 8\,s soundtrack of a video, on the VGGSound
\citep{chen2020vggsound} training split used by MMAudio (179,280 clips). The
text input of MMAudio and of all CLAP models is the VGGSound class label
(e.g., ``waterfall burbling''), without a template. The first reward is the
cosine similarity between the LAION CLAP \citep{wu2023clap}
(clap-htsat-unfused) embeddings of the label and of the generated audio,
resampled to 48\,kHz, for the semantic match. The second reward measures the
temporal alignment with the Synchformer \citep{iashin2024synchformer} of
MMAudio. On two windows of 4.8\,s at the start and at the end of the clip, it
predicts a distribution over 21 audio--video offsets from \(-2\) to \(2\)\,s.
The reward is the negative expected absolute offset in seconds, averaged over
the two windows. Each reward is mapped affinely so that its 1\% and 99\%
quantiles under the reference model become \(0\) and \(1\), and is then
clipped to \([0,1]\). The reference model is the pre-trained model without
classifier-free guidance, and training starts from it. We use LoRA of rank 32
on the attention, MLP, and modulation layers. Each optimizer step uses 16
videos with 24 rollouts each, split into three groups of 8, each with its own
\((\mathbf{a},\bar\gamma)\), and the loss is averaged over 24 of the 25
sampling times of each rollout. Training runs for 1600 optimizer steps (about
25,600 videos), with the old policy updated after every step
(\(\eta=0.9\)). Generation uses the Euler sampler with 25 steps and no
guidance. We evaluate the post-hoc EMA weights (\(\sigma_{\mathrm{rel}}=0.05\))
of the final checkpoint on all 2,048 clips of the VGGSound validation split of
MMAudio, which is disjoint from the training split. The initial noise depends
only on the clip, so all methods share it.

\paragraph{Conditioning and hyperparameters.}
We use ParetoSlider's conditioning modules with their reward-importance input replaced by
the input of Eq.~\eqref{eq:cond}, including the interaction terms. We also
initialize their output layers at zero and add a layer normalization before the
output layer of the block modulation. Otherwise, the two methods differ only in
the training objective. In
text-to-image, the 24 images of each prompt are split into three groups of
\(G=8\), each with its own \((\mathbf{a},\bar\gamma)\) drawn independently, and
rewards are centered within each group. We use the prompt-independent scale of
Appendix~\ref{app:aggregation}, with the pooled covariance \(\bar\Sigma\)
estimated from 24 reference rollouts on each of 128 training prompts (128
training videos in video-to-audio). We fix \(\gamma_{\max}=10\)
and \(\zeta=2\). We set \(\kappa=0.1\) (\(S=50\)) in text-to-image and
\(\kappa=0.01\) (\(S=500\)) in video-to-audio. The range covered by the first-order analysis,
\(\bar\gamma\lesssim1/S\), then contains only the smallest strengths. For the
rest, the expected weighted reward of the solution of
Theorem~\ref{thm:allstrength} is monotone in \(\bar\gamma\) and saturates, and a transition in \(\mathbf{a}\) that narrows
as \(\bar\gamma\) grows is expected (Appendix~\ref{app:allstrength}). We check these
properties empirically. Most of the
response to \(\bar\gamma\) occurs on \([0,0.25]\) at the sketch end of
text-to-image and in video-to-audio and on \([0,0.5]\) at the photorealism
end, and it saturates by \(\bar\gamma=0.5\) in both domains.
We use the self-normalized loss with the lower bound of
Appendix~\ref{app:impl} (\(\bar\gamma_{\min}=0.1\)). The other
hyperparameters are listed in Appendix~\ref{app:hparams}.

\paragraph{Baselines.}
(i) ParetoSlider conditions on \(\mathbf{a}\) only.
In text-to-image, we
retrain it with the settings of its paper, and with those of its released code where the paper does not specify them.
ParetoSlider is trained on the sketch reward of the released code (a
Qwen2.5-VL judgment) instead of the structural sketch reward of the paper, and
evaluated at the checkpoint after 1440 steps, as ours. As for all models here,
including the warm start, each epoch takes 48 optimizer steps of 24 images,
whereas the released code takes one step of 1152 images. ParetoSlider has no
strength control. For the comparisons in \cref{sec:strength} and
Appendix~\ref{app:matched}, we add one by interpolating its velocity
with the reference as
\(v^{\mathrm{ref}}+\lambda(v^{\mathrm{PS}}-v^{\mathrm{ref}})\), as in
reinforcement learning guidance \citep{jin2025rlg}. This interpolation is not
part of ParetoSlider. It needs two network evaluations per step, and
\(\lambda=1\) recovers ParetoSlider. We evaluate
\(\lambda\in\{0.25,0.5,0.75,1\}\) at the one-hot reward importances, together
with a few additional strengths (Appendix~\ref{app:matched}).
In video-to-audio, we keep the settings of ParetoSlider from text-to-image and use ours for the rest
(Table~\ref{tab:hparams_audio}). (ii) Two inference-time baselines combine
single-reward models. Rewarded Soups \citep{rame2023rewardedsoups} (RS)
combines the weight updates of the two single-reward LoRAs as
\(W_0+(1-a_2)\Delta W_1+a_2\Delta W_2\), where \(W_0\) is the weight of the
base model and \(\Delta W_i=B_iA_i\) includes the LoRA scale. The factors
\(B_i\) and \(A_i\) are not interpolated. To also control the strength, we
interpolate the merged weights with the weights \(W^{\mathrm{ref}}\) of the
reference as \(W^{\mathrm{ref}}+\lambda\sum_ia_i(W_i-W^{\mathrm{ref}})\), where
\(W_i=W_0+\Delta W_i\) and \(W^{\mathrm{ref}}\) includes the warm start in
text-to-image. This interpolation is not part of Rewarded Soups, and
\(\lambda=1\) recovers it. At a one-hot \(\mathbf{a}\), it scales the weight
update of the single-reward model relative to the reference, as the scaled LoRA
of ParetoSlider does (Appendix~\ref{app:lora_scale}), at one network evaluation
per step. Diffusion Blend
\citep{cheng2026diffusionblend} (DB) combines their velocities as
\(v^{\mathrm{ref}}+\lambda\sum_i a_i(v_i-v^{\mathrm{ref}})\), which joins its
variants for the reward importance (DB-MPA) and for the strength (DB-KLA), and
needs up to three network evaluations per step. Its paper combines the rewards at
\(\lambda=1\) and interpolates a single fine-tuned model with the reference to
vary the strength, which is our case of a one-hot \(\mathbf{a}\). The single-reward models are trained with the
settings of ParetoSlider in each domain, on one reward and without its
conditioning modules. The paper of Diffusion Blend
fine-tuned Stable Diffusion 1.5 with DPOK \citep{fan2023dpok}. Training with
the settings of ParetoSlider instead gives all methods the same base model,
rewards, and number of training steps. As Diffusion Blend assumes for its
basis models, this training penalizes the KL divergence from the reference.

\paragraph{Metrics.}
We report the training rewards and, to detect reward hacking, held-out
evaluators that are used neither for training nor for the warm start. In
text-to-image, UnifiedReward \citep{wang2025unifiedreward} (the
UnifiedReward-qwen-7b checkpoint, built on Qwen2.5-VL like the training sketch
reward) scores the alignment with the caption and the overall quality, not
photorealism itself. InternVL3-8B \citep{zhu2025internvl3} measures sketch style with
the sketchiness rubric that ParetoSlider uses for its held-out evaluation. From
the probabilities of the answers \(1\) to \(5\), we take the expected score
\(E\) and report \((E-1)/4\in[0,1]\). This evaluator belongs to a different
model family from the training sketch reward but agrees with it per image
(Spearman correlation \(0.81\), see Appendix~\ref{app:heldout}). Content
faithfulness is measured by VQAScore \citep{lin2024vqascore} with
CLIP-FlanT5-XXL. For the 52 of the 200 test prompts that contain style words,
we remove these words before scoring (VQA-c). In video-to-audio, MS-CLAP
\citep{elizalde2023clap} measures the text--audio match, and the probability of
zero offset from SparseSync \citep{iashin2022sparsesync} fine-tuned on VGGSound
\citep{chen2020vggsound} measures synchronization. Among the held-out
synchronization measures we tested, SparseSync was the only one that detected
artificial offsets of real videos (Appendix~\ref{app:heldout}).
We compare the fronts traced by \(\mathbf{a}\) at a fixed strength, and the
paths traced by the strength at a fixed \(\mathbf{a}\).

\paragraph{Test prompts.}
We evaluated the text-to-image models on the first 200 test prompts of the
PickScore prompt set that do not appear among its training prompts.
Specifically, in the version of this set released with ParetoSlider, 145 of
the 2,048 test prompts also appear verbatim among the training prompts, which
all methods and the warm start used.
The strength-schedule experiment used the first 64 of the 200 prompts
(\cref{app:ramp}).
All methods
and controls shared the initial noise of each prompt or clip, so that the
comparisons are paired, and the 95\% intervals come from a paired bootstrap
over prompts or clips.

\subsection{Hyperparameters}
\label{app:hparams}

Tables~\ref{tab:hparams} and~\ref{tab:hparams_audio} list the
hyperparameters of the text-to-image and video-to-audio experiments.
We fix \(\gamma_{\max}\) and \(\zeta\) in both domains. We set \(\gamma_{\max}=10\), the value of the DiffusionNFT
strength \(1/\beta\) in ParetoSlider. ParetoSlider uses this strength in every update, whereas our method uses it at
\(\bar\gamma=1\). We set \(\zeta=2\) so that clipping is rare (Appendix~\ref{app:reward_scale}). As a result, the
anchor weight \(\kappa\) alone sets \(S\). We used a smaller \(\kappa\) in video-to-audio, which starts from the pre-trained model without a
warm start.
The rest are implementation settings whose values do not enter the stationary
policy. The hyperparameters of the toy experiments are listed in
Table~\ref{tab:toy_hparams}.

\begin{table}[t]
\centering
\caption{Hyperparameters of the text-to-image experiments.}
\label{tab:hparams}
\small
\begin{tabular}{lll}
\hline
Symbol & Role & Value \\
\hline
\(S\) & range of strengths, Sec.~\ref{sec:final_loss} & \(50\) (\(\kappa=0.1\)) \\
\(\gamma_{\max}\) & maximal strength & \(10\) \\
\(\zeta\) & clipping width, Eq.~\eqref{eq:zc} & \(2\) \\
\(\kappa\) & anchor weight, \(\gamma_{\max}/(S\zeta)\) & \(0.1\) \\
\(s_{\min}\) & floor of the scale, Eq.~\eqref{eq:zc} & \(0.01\) \\
\(\omega(\bar\gamma)\) & loss weight, Eq.~\eqref{eq:option1} & \(\bar\gamma_{\min}=0.1\) \\
--- & loss form & self-normalized + lower bound \\
& & (\(\bar\gamma_{\min}=0.1\), \(\xi=10^{-3}\)), Eq.~\eqref{eq:option2} \\
\(p(\mathbf{a})\) & control distribution & one-hot (\(0.5\)), Dirichlet\((1,1)\) \\
\(p(\bar\gamma)\) & control distribution & \(\bar\gamma=0\) (\(0.2\)), density \(\propto\bar\gamma^2\) \\
\(\Sigma_c\) & reward covariance & pooled over prompts \\
\(\mathrm{PE}\) & sinusoidal embedding & periods \(0.5\)--\(8\) on \([0,1]\) \\
\(\eta\) & EMA rate of the old policy & \(0.85\) after every 12 steps \\
& & (rising linearly from \(0\) over the first 500 steps) \\
\(G\) & group size (one control value) & \(8\) (\(24\) images per prompt) \\
--- & LoRA rank & \(32\) \\
--- & learning rate & \(3\times10^{-4}\) \\
--- & training length & 121 rounds of 12 steps (checkpoint \\
& & after 1440 steps, 30 epochs of 48 steps) \\
--- & initialization & warm start (Sec.~\ref{sec:exp_setup}) \\
--- & sampler & training: 25 steps; evaluation: \\
& & flow ODE, 40 steps; CFG scale \(1\) \\
\hline
\end{tabular}
\end{table}

\begin{table}[t]
\centering
\caption{Hyperparameters of the video-to-audio experiments.}
\label{tab:hparams_audio}
\small
\begin{tabular}{lll}
\hline
Symbol & Role & Value \\
\hline
\(S\) & range of strengths, Sec.~\ref{sec:final_loss} & \(500\) (\(\kappa=0.01\)) \\
\(\gamma_{\max}\) & maximal strength & \(10\) \\
\(\zeta\) & clipping width, Eq.~\eqref{eq:zc} & \(2\) \\
\(\kappa\) & anchor weight, \(\gamma_{\max}/(S\zeta)\) & \(0.01\) \\
\(s_{\min}\) & floor of the scale, Eq.~\eqref{eq:zc} & \(0.01\) \\
\(\omega(\bar\gamma)\) & loss weight, Eq.~\eqref{eq:option1} & \(\bar\gamma_{\min}=0.1\) \\
--- & loss form & self-normalized + lower bound \\
& & (\(\bar\gamma_{\min}=0.1\), \(\xi=10^{-3}\)), Eq.~\eqref{eq:option2} \\
\(p(\mathbf{a})\) & control distribution & one-hot (\(0.5\)), Dirichlet\((1,1)\) \\
\(p(\bar\gamma)\) & control distribution & \(\bar\gamma=0\) (\(0.2\)), density \(\propto\bar\gamma^2\) \\
--- & reward map & 1\% and 99\% quantiles under \(v^{\mathrm{ref}}\) \\
\(\Sigma_c\) & reward covariance & pooled over 128 videos \\
\(\eta\) & EMA rate of the old policy & \(0.9\) (after every step) \\
\(G\) & group size (one control value) & \(8\) (\(24\) rollouts per video) \\
--- & videos per step & \(16\) \\
--- & LoRA rank & \(32\) \\
--- & optimizer & AdamW, learning rate \(3\times10^{-4}\) \\
--- & training length & 1600 steps \\
--- & initialization & pre-trained model \\
--- & sampler & Euler, 25 steps, no guidance \\
--- & loss times & 24 of the 25 per rollout \\
\hline
\end{tabular}
\end{table}

\subsection{Additional Text-to-Image Results}
\label{app:t2i_results}

\begin{figure}[t]
\centering
\includegraphics[width=0.8\linewidth]{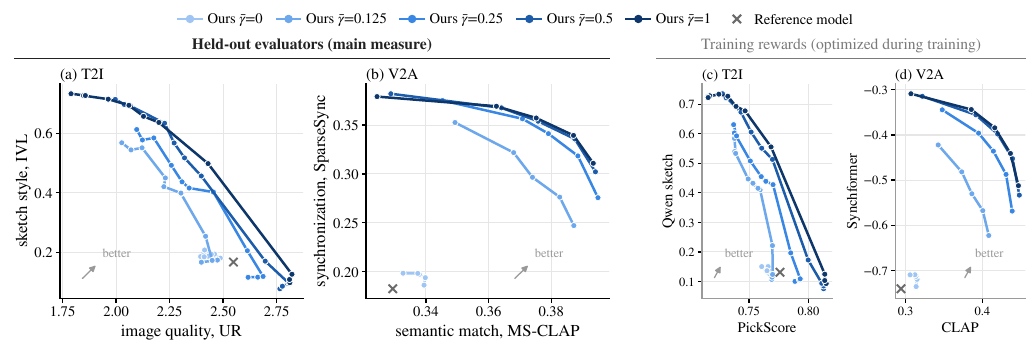}
\caption{Fronts of our model traced by varying the reward importance for each
strength \(\bar\gamma\), in the same plots as Fig.~\ref{fig:pareto}. The gray
cross marks the reference.}
\label{fig:pareto_gamma}
\end{figure}

We use the 200 test
prompts of \cref{app:setup_details} with one sample each and a 40-step
deterministic ODE sampler without guidance. For the main model, we evaluate
11 values of the sketch weight \(a_2\) at \(\bar\gamma=1\) and
\(\bar\gamma\in\{0,\frac1{32},\frac1{16},\frac18,\frac3{16},\frac14,\frac38,\frac12,\frac34,1\}\)
at the one-hot reward importances. ParetoSlider and the inference-time
baselines are evaluated in the same way. For the fronts of each strength
(\cref{fig:pareto_gamma}), we also evaluate our model at the nine interior values of \(a_2\) at
\(\bar\gamma\in\{0,\frac18,\frac14,\frac12,\frac34\}\).
\Cref{tab:t2i_ps} lists the endpoints. The prompts of \cref{fig:strength}a are
``black french bulldog with a tenis ball'' and ``a narrow alley in an old
european city''.

\begin{table}[t]
\centering
\caption{Endpoints on 200 test prompts (checkpoint after 1440 steps, one sample
per prompt). The training rewards are PickScore and the Qwen sketch score, and
the held-out evaluators are UnifiedReward (UR) and the InternVL3 sketch score
(IVL). At each end, the target columns are the training reward and the held-out evaluator that the end aims to raise,
and the non-target columns are those of the other end. ParetoSlider uses the settings of its paper. At
a one-hot \(\mathbf{a}\) with \(\lambda=1\), Diffusion Blend and Rewarded Soups
reduce to the corresponding single-reward model. The reference is the
warm-start model \(v^{\mathrm{ref}}\), which does not depend on
\(\mathbf{a}\).}
\label{tab:t2i_ps}
\footnotesize
\setlength{\tabcolsep}{3pt}
\begin{tabular}{lcccc|cccc}
\hline
& \multicolumn{4}{c|}{\(\mathbf{a}=(1,0)\) (photorealism)} & \multicolumn{4}{c}{\(\mathbf{a}=(0,1)\) (sketch)}\\
& \multicolumn{2}{c}{Target} & \multicolumn{2}{c|}{Non-target} & \multicolumn{2}{c}{Target} & \multicolumn{2}{c}{Non-target}\\
Model & PickScore & UR & Sketch & IVL & Sketch & IVL & PickScore & UR\\
\hline
Reference & \(0.776\) & \(2.55\) & \(0.131\) & \(0.168\) & \(0.131\) & \(0.168\) & \(0.776\) & \(2.55\)\\
ParetoSlider & \(0.808\) & \(2.63\) & \(0.073\) & \(0.078\) & \(0.682\) & \(0.756\) & \(0.696\) & \(1.54\)\\
DB / RS (\(\lambda=1\)) & \(0.799\) & \(2.66\) & \(0.090\) & \(0.141\) & \(0.694\) & \(0.749\) & \(0.693\) & \(1.55\)\\
Ours, \(\bar\gamma=0.25\) & \(0.789\) & \(2.62\) & \(0.100\) & \(0.116\) & \(0.631\) & \(0.612\) & \(0.737\) & \(2.10\)\\
Ours, \(\bar\gamma=0.5\) & \(0.813\) & \(2.77\) & \(0.075\) & \(0.078\) & \(0.735\) & \(0.713\) & \(0.728\) & \(2.00\)\\
Ours, \(\bar\gamma=1\) & \(0.815\) & \(2.81\) & \(0.093\) & \(0.098\) & \(0.722\) & \(0.732\) & \(0.716\) & \(1.79\)\\
\hline
\end{tabular}
\end{table}

\paragraph{Anchor and normalization.}
In \cref{tab:design}, the three rows below the main model remove the
anchor or replace its frozen scale, with everything else
unchanged. Without the anchor (\(\kappa=0\)), the sketch end reaches nearly its
full-strength sketch score already at \(\bar\gamma=\frac18\), as
\cref{sec:anchor} predicts, and \(\bar\gamma=0\) moves away from the reference,
with a lower UR. Both normalizations within the group make the response of the sketch
end at \(\bar\gamma\le\frac14\) too strong and raise the PickScore at
\(\bar\gamma=\frac14\). With per-reward normalization,
\(\mathbf{a}=(\frac12,\frac12)\) barely raises the sketch score. At full strength, all three models reach a higher sketch
score and keep more content and quality at the sketch end than the main model,
and within-group normalization reaches a lower InternVL3 sketch score there.

\paragraph{Loss weight and lower bound.}
The next two rows of \cref{tab:design} set the weight \(\omega(\bar\gamma)\) of \cref{eq:loss_option1} to \(1\)
or remove the lower bound on the normalizer of the self-normalized loss (Appendix~\ref{app:impl}), with everything else
unchanged. Without \(\omega(\bar\gamma)\), the sketch end at \(\bar\gamma=\frac18\) comes much closer to its
full-strength sketch score than the main model does, and \(\bar\gamma=0\) still stays near the reference. We conjecture that
without the weight, the small strengths, which the density proportional to \(\bar\gamma^2\) draws rarely, contribute too
little to the gradient for the model to distinguish them from full strength. At full strength, the model without the weight
reaches a higher sketch score and keeps more content and quality at the sketch end than the main model, but reaches a lower
InternVL3 sketch score there. Without the lower bound, the step toward the rewards shrinks at large strengths, as
Appendix~\ref{app:impl} predicts, whereas the sketch score at \(\bar\gamma=\frac18\) is slightly higher than that of the
main model. The photorealism end then hardly leaves the reference even at full strength, and the sketch score at the sketch
end levels off from \(\bar\gamma=\frac12\) below that of the main model. At full strength, the content at both ends is
close to that of the main model.

\paragraph{Distribution of the strength.}
The last row of \cref{tab:design} draws \(\bar\gamma>0\) uniformly, with everything else as in the main model. Compared
with this uniform distribution, the density proportional to \(\bar\gamma^2\), which trains large strengths more often,
strengthens the response of the sketch end below full strength and raises the sketch score at full strength. With both
distributions, \(\mathbf{a}=(\frac12,\frac12)\) lies close to the sketch end at full strength.

\begin{table}[t]
\centering
\caption{\textbf{Design ablations} in text-to-image on 200 test prompts (\(\gamma_{\max}=10\),
\(\zeta=2\), checkpoint after 1440 steps). All models update the old policy four
times per epoch (\(\eta\le0.85\)). The first row is the main model, and each row below it changes one of its designs.
Per-reward normalization
standardizes each reward within its group, as in ParetoSlider, and then weights the rewards by \(\mathbf{a}\).
Within-group normalization divides the weighted reward by its standard deviation within the group instead of the
frozen scale. No loss weight sets \(\omega(\bar\gamma)=1\), and no lower bound removes the lower bound on the
normalizer of the self-normalized loss (Appendix~\ref{app:impl}). Uniform \(\bar\gamma\) draws \(\bar\gamma>0\)
uniformly instead of from the density proportional to \(\bar\gamma^2\). The reference has a PickScore of \(0.776\), a UR of \(2.55\), and a sketch score of \(0.131\).}
\label{tab:design}
\footnotesize
\setlength{\tabcolsep}{3.5pt}
\begin{tabular}{lcc|c|cccccc|cc|c}
\toprule
& & & \(\bar\gamma=0\) & \multicolumn{6}{c|}{\(\mathbf{a}=(0,1)\)} & \multicolumn{2}{c|}{\(\mathbf{a}=(1,0)\)} & \((\frac12,\frac12)\)\\
& & & \((1,0)\) & \multicolumn{4}{c}{Sketch score at \(\bar\gamma\)} & \multicolumn{2}{c|}{\(\bar\gamma=1\)} & \multicolumn{2}{c|}{PickS.\ at \(\bar\gamma\)} & \(\bar\gamma=1\)\\
& \(\kappa\) & \(S\) & UR & \(\frac18\) & \(\frac14\) & \(\frac12\) & \(1\) & VQA-c & UR & \(\frac14\) & \(1\) & Sketch\\
\midrule
Main model & \(0.1\) & \(50\) & 2.45 & .584 & .631 & .735 & .722 & .664 & 1.79 & .789 & .815 & .692\\
\midrule
No anchor & \(0\) & \(\infty\) & 2.16 & .755 & .753 & .751 & .768 & .711 & 2.02 & .775 & .821 & .744\\
Per-reward norm. & \(0.1\) & \(50\) & 2.35 & .665 & .710 & .748 & .744 & .687 & 1.91 & .795 & .816 & .177\\
Within-group norm. & \(0.1\) & \(50\) & 2.39 & .649 & .710 & .718 & .746 & .724 & 2.10 & .795 & .812 & .702\\
No loss weight & \(0.1\) & \(50\) & 2.49 & .717 & .735 & .756 & .767 & .734 & 2.15 & .802 & .815 & .764\\
No lower bound & \(0.1\) & \(50\) & 2.38 & .623 & .640 & .671 & .671 & .670 & 1.78 & .768 & .774 & .652\\
Uniform \(\bar\gamma\) & \(0.1\) & \(50\) & 2.43 & .301 & .616 & .655 & .684 & .668 & 1.78 & .793 & .812 & .664\\
\bottomrule
\end{tabular}
\end{table}

\paragraph{Fronts for each strength.}
Fig.~\ref{fig:pareto_gamma} shows the fronts of our model for each
\(\bar\gamma\in\{0,1/8,1/4,1/2,1\}\). In text-to-image, the front for \(\bar\gamma=0.5\) lies close to that for
\(\bar\gamma=1\), slightly inside it at intermediate reward importances, and
those for \(\bar\gamma=0.25\) and \(0.125\) lie progressively further inside.
In video-to-audio, the fronts for
\(\bar\gamma\ge0.5\) nearly coincide, the front for \(\bar\gamma=0.25\)
lies slightly inside them, and the front for \(\bar\gamma=0.125\) lies further inside. In both domains, \(\bar\gamma=0\) stays near the reference
model.

\paragraph{Reward importance on the 200 prompts.}
Table~\ref{tab:t2i_pera} lists the rewards and UnifiedReward against \(a_2\).
At full strength, our model switches between \(a_2=0.2\) and \(0.3\), more
sharply and at a smaller \(a_2\) than the baselines, and
\(\mathbf{a}=(\frac12,\frac12)\) lies close to the sketch end. The InternVL3
sketch score shows the same switch. At \(\bar\gamma=0.5\), the switch is more
gradual and lies between \(a_2=0.3\) and \(0.4\). As expected in
Appendix~\ref{app:allstrength}, the transition along \(a_2\) sharpens as \(\bar\gamma\) grows.
The range of \(a_2\) in which the sketch score moves from 10\% to 90\% of the
way between its values at \(a_2=0\) and \(1\) narrows monotonically from
\(0.57\) at \(\bar\gamma=\frac18\) to \(0.18\) at \(\bar\gamma=1\), and that of
the InternVL3 sketch score from \(0.54\) to \(0.32\). PickScore, however, keeps
falling slowly up to \(a_2=0.8\) even at \(\bar\gamma=1\).

\begin{table}[t]
\centering
\caption{Sketch score / PickScore / UnifiedReward against
\(a_2\) on 200 test prompts. ParetoSlider uses the paper settings, and Diffusion Blend and Rewarded Soups use \(\lambda=1\).}
\label{tab:t2i_pera}
\footnotesize
\setlength{\tabcolsep}{3pt}
\begin{tabular}{cccccc}
\hline
\(a_2\) & ParetoSlider (paper) & Diffusion Blend & Rewarded Soups & Ours, \(\bar\gamma=0.5\) & Ours, \(\bar\gamma=1\)\\
\hline
\(0\) & .073 / .808 / 2.63 & .090 / .799 / 2.66 & .090 / .799 / 2.66 & .075 / .813 / 2.77 & .093 / .815 / 2.81\\
\(0.2\) & .098 / .805 / 2.64 & .164 / .792 / 2.61 & .201 / .793 / 2.65 & .094 / .811 / 2.81 & .125 / .814 / 2.82\\
\(0.3\) & .130 / .801 / 2.62 & .241 / .784 / 2.51 & .299 / .784 / 2.55 & .173 / .800 / 2.70 & .555 / .768 / 2.43\\
\(0.4\) & .168 / .796 / 2.55 & .325 / .772 / 2.39 & .429 / .769 / 2.45 & .513 / .770 / 2.40 & .677 / .747 / 2.20\\
\(0.5\) & .296 / .786 / 2.53 & .431 / .757 / 2.30 & .556 / .749 / 2.22 & .551 / .761 / 2.32 & .692 / .739 / 2.13\\
\(0.6\) & .448 / .764 / 2.35 & .554 / .742 / 2.15 & .639 / .733 / 2.11 & .606 / .752 / 2.27 & .727 / .732 / 2.06\\
\(0.8\) & .672 / .715 / 1.79 & .689 / .714 / 1.82 & .696 / .707 / 1.75 & .725 / .730 / 2.07 & .725 / .715 / 1.85\\
\(1\) & .682 / .696 / 1.54 & .694 / .693 / 1.55 & .694 / .693 / 1.55 & .735 / .728 / 2.00 & .722 / .716 / 1.79\\
\hline
\end{tabular}
\end{table}

\begin{figure}[t]
\centering
\includegraphics[width=\linewidth]{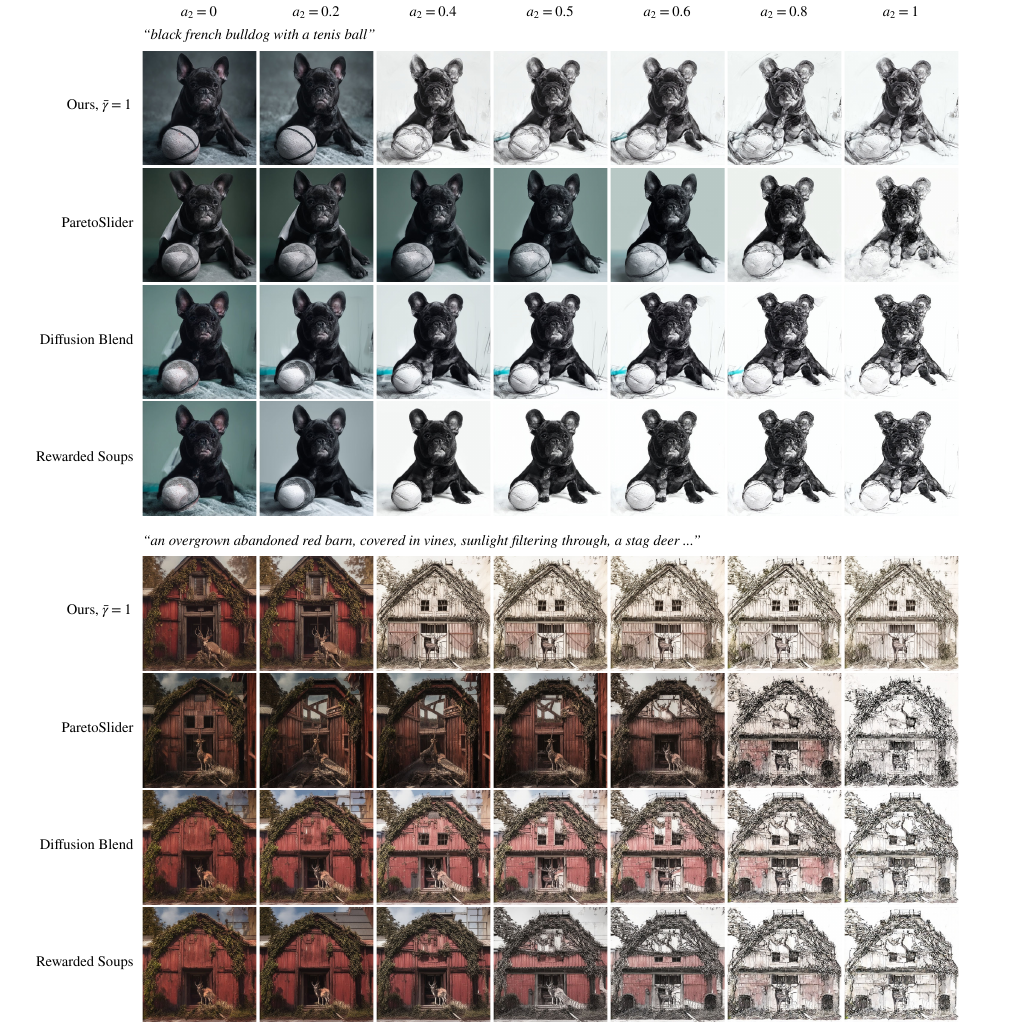}
\caption{Samples over the reward importance at full strength for two test
prompts (same seed in each column). The compared methods are ours at
\(\gb=1\), ParetoSlider (settings of its paper), and Diffusion
Blend and Rewarded Soups at \(\lambda=1\). At \(a_2=0\) and \(1\), the two
inference-time baselines reduce to the single-reward models.}
\label{fig:methods_grid}
\end{figure}

\begin{figure}[t]
\centering
\includegraphics[width=\linewidth]{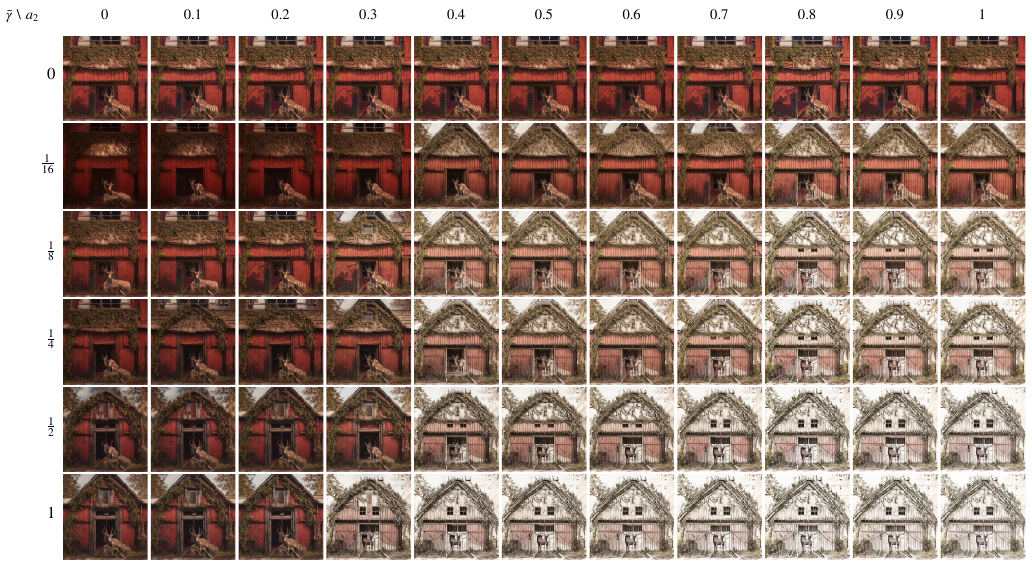}
\caption{One model over the whole control grid, with reward importances
\(a_2\) (columns) and strengths \(\gb\) (rows), for the test prompt ``an
overgrown abandoned red barn, covered in vines, \dots'' (left in
\cref{fig:teaser}) and one seed.}
\label{fig:full_grid}
\end{figure}

\paragraph{Samples over the controls.}
\Cref{fig:methods_grid} compares the methods along the reward importance. Our
model switches from a photograph to a sketch between \(a_2=0.2\) and \(0.4\)
and keeps the subject and the composition across the switch. ParetoSlider switches
later, between \(a_2=0.6\) and \(0.8\), and Diffusion Blend superimposes a photograph and a line
drawing at intermediate values of \(a_2\). Rewarded Soups first turns the
bulldog into a black-and-white photograph (from \(a_2=0.4\)) and draws dark
lines over the barn (from \(0.5\)), and both images become sketches at \(0.8\).

\Cref{fig:full_grid} shows one model over the whole grid. At \(\gb=0\), the
image hardly changes with \(a_2\). From \(\gb=\frac1{16}\), the images switch
to a sketch between \(a_2=0.3\) and \(0.4\), and the sketch style grows
stronger with \(\gb\). At \(\gb=1\), the switch moves to between \(0.2\) and
\(0.3\).

\subsection{Strength Paths and Comparison at a Matched Target}
\label{app:lampath}
\label{app:matched}

\begin{table}[t]
\centering
\caption{\textbf{Content kept in text-to-image.} At the photo end
\(\ba=(1,0)\) and the sketch end \(\ba=(0,1)\), the first column is the training
reward that the end targets, and VQA-c measures the content of the prompt,
which neither reward measures. The lower block shows the models at full
strength. Single-reward is the model trained on the reward of the end alone,
to which Diffusion Blend at \(\lambda=1\) and Rewarded Soups reduce.
\(\uparrow\) and \(\downarrow\) mark values significantly higher and lower
than ours at \(\gb=1\) (paired bootstrap over 200 prompts, 95\%).}
\label{tab:main}
\footnotesize
\setlength{\tabcolsep}{4pt}
\begin{tabular}{l|cc|cc}
\toprule
& \multicolumn{2}{c|}{Photo end} & \multicolumn{2}{c}{Sketch end}\\
Model & PickScore & VQA-c & Sketch & VQA-c\\
\midrule
Reference & .776\(^{\phantom{\uparrow}}\) & .764\(^{\phantom{\uparrow}}\) & .131\(^{\phantom{\uparrow}}\) & .764\(^{\phantom{\uparrow}}\)\\
\midrule
ParetoSlider & .808\(^{\downarrow}\) & .738\(^{\downarrow}\) & .682\(^{\downarrow}\) & .599\(^{\downarrow}\)\\
Single-reward & .799\(^{\downarrow}\) & .769\(^{\phantom{\uparrow}}\) & .694\(^{\downarrow}\) & .596\(^{\downarrow}\)\\
Ours, \(\gb=1\) & .815\(^{\phantom{\uparrow}}\) & .788\(^{\phantom{\uparrow}}\) & .722\(^{\phantom{\uparrow}}\) & .664\(^{\phantom{\uparrow}}\)\\
\bottomrule
\end{tabular}
\end{table}

\begin{figure*}[t]
\centering
\includegraphics[width=\linewidth]{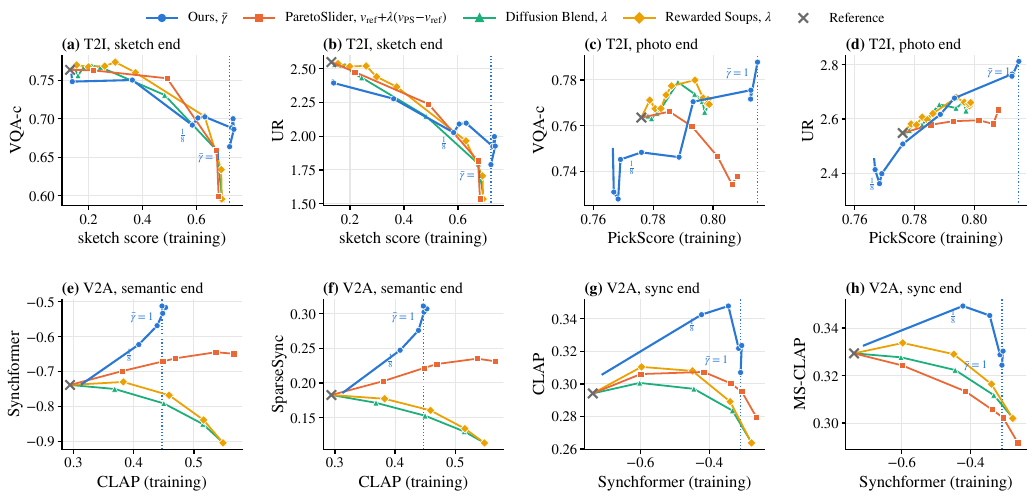}
\caption{Strength paths in the plane of the target reward of each end
(horizontal) and a metric that it does not target (vertical). Ours varies
\(\gb\), ParetoSlider is interpolated with the reference, and Diffusion Blend
and Rewarded Soups vary \(\lambda\). At \(\lambda=0\), all baselines are the reference model
(cross). The dotted vertical line marks the target reward of ours at
\(\gb=1\). (a--d)~Text-to-image, 200 test prompts. (e--h)~Video-to-audio, 2,048 clips.}
\label{fig:e3_paths}
\end{figure*}

Of the baselines, only Diffusion Blend has a strength in its paper. It is the
weight \(\lambda\) of the single-reward models relative to the reference model.
At a one-hot \(\mathbf{a}\), it interpolates between the reference
(\(\lambda=0\)) and the single-reward model (\(\lambda=1\)). We give
ParetoSlider a strength by interpolating its velocity with the reference, and
Rewarded Soups one by interpolating its weights with the reference in the same
way (Appendix~\ref{app:setup_details}). Neither is part of the original methods.
In text-to-image, we evaluate
\(\lambda\in\{0.05,0.1,0.15,0.2,0.25,0.5,0.75,1\}\) for Diffusion Blend and Rewarded Soups and
\(\lambda\in\{0.25,0.5,0.75,1\}\) for ParetoSlider at both one-hot values of
\(\mathbf{a}\), and also \(\lambda=0.88\) and \(0.91\) for Diffusion Blend and Rewarded Soups and \(0.91\) for
ParetoSlider at the photorealism end. In video-to-audio, we evaluate
\(\lambda\in\{0.25,0.5,0.75,1\}\) for all three, and also \(0.44\) and \(0.66\) for
ParetoSlider at the semantic and sync ends, respectively. \Cref{fig:e3_paths} compares the paths with the \(\gb\) path of our
model.

A stronger model reaches a higher target reward and keeps less of the rest.
The comparison at full strength (\cref{tab:main}, lower block) therefore mixes
the trade-off with the strength. We compare each baseline with our model at
\(\gb=1\), and in text-to-image also at smaller \(\gb\), at the strength where
the baseline reaches the same target reward (\cref{fig:e3_paths}). Along a
baseline path, we take the smallest strength at which the target reward
reaches ours, by linear interpolation between adjacent measured strengths, and
interpolate the other metrics at the same strength. When a baseline does not
reach the target reward of ours, we instead evaluate our model at the \(\gb\)
where it reaches the highest target reward of the baseline. The 95\%
confidence intervals come from a paired bootstrap with 10,000 resamples over
prompts (text-to-image) or clips (video-to-audio). The matching strength is
recomputed in each resample, so that the intervals include its uncertainty.
\Cref{tab:matched_t2i,tab:matched_v2a} list the differences.

\begin{table*}[t]
\centering
\caption{Matched-target comparison in text-to-image (200 test prompts).
Differences are baseline minus ours, with 95\% bootstrap intervals in brackets.
The baseline is evaluated at the strength \(\lambda\) where its matched metric
equals that of ours. Where a baseline does not reach the target of ours at
\(\gb=1\) (rows with \(\lambda=1\)), ours is instead evaluated at the \(\gb\)
where it reaches the highest value of the baseline. Diffusion Blend and Rewarded Soups do not
reach the sketch score of ours at \(\gb=1\) (\(0.694\) at \(\lambda=1\)), and
their sketch rows are matched on InternVL3, the horizontal axis of
\cref{fig:strength}b. At the photorealism end, InternVL3 is not a kept metric
and is omitted.}
\label{tab:matched_t2i}
\footnotesize
\setlength{\tabcolsep}{4pt}
\begin{tabular}{llcccc}
\toprule
End & Matched metric (ours) & Baseline, \(\lambda\) & \(\Delta\) VQA-c & \(\Delta\) UR & \(\Delta\) IVL\\
\midrule
Sketch & Qwen sketch \(0.682\) (\(\gb=0.31\)) & ParetoSlider, \(1\) & \(-0.096\) \([-0.123,-0.070]\) & \(-0.47\) \([-0.57,-0.38]\) & \(+0.087\) \([0.063,0.117]\)\\
Sketch & InternVL3 \(0.732\) (\(\gb=1\)) & ParetoSlider, \(0.91\) & \(-0.043\) \([-0.069,-0.018]\) & \(-0.15\) \([-0.24,-0.07]\) & --\\
Sketch & Qwen sketch \(0.631\) (\(\gb=\frac14\)) & ParetoSlider, \(0.69\) & \(-0.021\) \([-0.051,0.006]\) & \(-0.18\) \([-0.29,-0.08]\) & \(+0.030\) \([0.005,0.055]\)\\
Sketch & Qwen sketch \(0.584\) (\(\gb=\frac18\)) & ParetoSlider, \(0.63\) & \(+0.013\) \([-0.014,0.040]\) & \(-0.00\) \([-0.10,0.09]\) & \(+0.023\) \([-0.005,0.050]\)\\
Sketch & Qwen sketch \(0.362\) (\(\gb=\frac1{16}\)) & ParetoSlider, \(0.38\) & \(+0.007\) \([-0.011,0.026]\) & \(+0.07\) \([0.01,0.14]\) & \(+0.024\) \([0.003,0.045]\)\\
Sketch & InternVL3 \(0.732\) (\(\gb=1\)) & Diffusion Blend, \(0.94\) & \(-0.053\) \([-0.079,-0.028]\) & \(-0.18\) \([-0.26,-0.10]\) & --\\
Sketch & InternVL3 \(0.612\) (\(\gb=\frac14\)) & Diffusion Blend, \(0.67\) & \(-0.020\) \([-0.040,-0.001]\) & \(-0.18\) \([-0.26,-0.11]\) & --\\
Sketch & InternVL3 \(0.568\) (\(\gb=\frac18\)) & Diffusion Blend, \(0.61\) & \(+0.007\) \([-0.012,0.026]\) & \(-0.03\) \([-0.11,0.04]\) & --\\
Sketch & InternVL3 \(0.351\) (\(\gb=\frac1{16}\)) & Diffusion Blend, \(0.35\) & \(+0.002\) \([-0.015,0.021]\) & \(+0.04\) \([-0.03,0.11]\) & --\\
Sketch & InternVL3 \(0.732\) (\(\gb=1\)) & Rewarded Soups, \(0.89\) & \(-0.051\) \([-0.077,-0.024]\) & \(-0.18\) \([-0.26,-0.09]\) & --\\
Sketch & InternVL3 \(0.612\) (\(\gb=\frac14\)) & Rewarded Soups, \(0.56\) & \(-0.017\) \([-0.041,0.008]\) & \(-0.20\) \([-0.28,-0.12]\) & --\\
Sketch & InternVL3 \(0.568\) (\(\gb=\frac18\)) & Rewarded Soups, \(0.49\) & \(+0.014\) \([-0.013,0.039]\) & \(-0.04\) \([-0.13,0.04]\) & --\\
Sketch & InternVL3 \(0.351\) (\(\gb=\frac1{16}\)) & Rewarded Soups, \(0.27\) & \(+0.005\) \([-0.015,0.027]\) & \(+0.06\) \([-0.02,0.14]\) & --\\
\midrule
Photo & PickScore \(0.808\) (\(\gb=0.47\)) & ParetoSlider, \(1\) & \(-0.036\) \([-0.057,-0.015]\) & \(-0.11\) \([-0.18,-0.05]\) & --\\
Photo & PickScore \(0.789\) (\(\gb=\frac14\)) & ParetoSlider, \(0.36\) & \(+0.017\) \([-0.004,0.039]\) & \(-0.03\) \([-0.10,0.03]\) & --\\
Photo & PickScore \(0.799\) (\(\gb=0.41\)) & Diffusion Blend, \(1\) & \(-0.003\) \([-0.022,0.016]\) & \(-0.04\) \([-0.11,0.03]\) & --\\
Photo & PickScore \(0.789\) (\(\gb=\frac14\)) & Diffusion Blend, \(0.52\) & \(+0.033\) \([0.011,0.052]\) & \(+0.04\) \([-0.04,0.10]\) & --\\
Photo & PickScore \(0.799\) (\(\gb=0.41\)) & Rewarded Soups, \(1\) & \(-0.003\) \([-0.022,0.016]\) & \(-0.04\) \([-0.11,0.03]\) & --\\
Photo & PickScore \(0.789\) (\(\gb=\frac14\)) & Rewarded Soups, \(0.33\) & \(+0.032\) \([0.015,0.049]\) & \(+0.02\) \([-0.04,0.08]\) & --\\
\bottomrule
\end{tabular}
\end{table*}

\begin{table*}[t]
\centering
\caption{Matched-target comparison in video-to-audio (2,048 clips). The target
reward is matched to ours at \(\gb=1\) (CLAP \(0.447\) at the semantic end and
Synchformer \(-0.309\) at the sync end). Differences are baseline minus ours,
with 95\% bootstrap intervals in brackets.}
\label{tab:matched_v2a}
\footnotesize
\begin{tabular}{llccc}
\toprule
End & Baseline, \(\lambda\) & \(\Delta\) opposite reward & \(\Delta\) MS-CLAP & \(\Delta\) SparseSync\\
\midrule
Semantic & ParetoSlider, \(0.44\) & \(-0.159\) \([-0.171,-0.148]\) & \(-0.015\) \([-0.017,-0.012]\) & \(-0.090\) \([-0.098,-0.082]\)\\
Semantic & Diffusion Blend, \(0.49\) & \(-0.278\) \([-0.292,-0.264]\) & \(-0.012\) \([-0.015,-0.009]\) & \(-0.157\) \([-0.168,-0.147]\)\\
Semantic & Rewarded Soups, \(0.46\) & \(-0.250\) \([-0.262,-0.237]\) & \(-0.001\) \([-0.003,0.002]\) & \(-0.148\) \([-0.158,-0.138]\)\\

\midrule
Sync & ParetoSlider, \(0.74\) & \(-0.011\) \([-0.016,-0.006]\) & \(-0.022\) \([-0.025,-0.018]\) & \(-0.018\) \([-0.025,-0.011]\)\\
Sync & Diffusion Blend, \(0.86\) & \(-0.032\) \([-0.037,-0.026]\) & \(-0.017\) \([-0.020,-0.013]\) & \(-0.005\) \([-0.012,0.001]\)\\
Sync & Rewarded Soups, \(0.87\) & \(-0.030\) \([-0.036,-0.025]\) & \(-0.015\) \([-0.019,-0.012]\) & \(+0.001\) \([-0.005,0.007]\)\\

\bottomrule
\end{tabular}
\end{table*}

\paragraph{Video-to-audio.}
The \(\lambda\) paths move toward the target reward at the expense of the other
one (\cref{fig:e3_paths}e--h). Under the training rewards, the other reward
falls below the reference at the semantic end along the path of Diffusion Blend and, from \(\lambda=\frac12\), along that of Rewarded Soups,
and near full strength along all three paths at the sync end. At the semantic end, ParetoSlider
stays above the reference but below our path. Our path stays above the
reference on both rewards at every strength. The held-out evaluators show the
same pattern. At the semantic end, SparseSync rises above the reference along
our path, less along that of ParetoSlider, and falls below it along those of
Diffusion Blend and Rewarded Soups. At the sync end, our MS-CLAP lies above the reference at small strengths and
near it at large strengths, whereas all three \(\lambda\) paths end below it. At both ends, our model keeps more of the
opposite reward than every
baseline at the matched target (\cref{tab:matched_v2a}). It also scores higher in MS-CLAP, except at the semantic end, where it is level with Rewarded Soups, and in
SparseSync, except at the sync end, where it is level with Diffusion Blend and Rewarded Soups. At
the semantic end, the same holds for ParetoSlider and Diffusion Blend at the measured strengths \(0.44\) and \(0.5\).

\paragraph{Text-to-image.}
At the sketch end (\cref{fig:e3_paths}a,~b), the path of Diffusion Blend lies
above ours at small sketch scores, because our path starts below the reference
at \(\gb=0\). It lies close to ours at the sketch scores of our
\(\gb=\frac1{16}\) and \(\frac18\) and below ours beyond. Its end, the
single-reward model, reaches a lower sketch score at a lower UR than our
\(\gb=1\). The path of ParetoSlider lies above ours up
to \(\lambda=0.5\) and falls below it from \(\lambda=0.75\). ParetoSlider with
interpolation does not reach the sketch score of our model at \(\gb=1\). At
its highest sketch score, our model keeps more content and quality, and
ParetoSlider reaches a higher InternVL3 sketch score (\cref{tab:matched_t2i}).
Matched on the InternVL3 sketch score of ours at \(\gb=1\) instead, our model
still keeps more content and quality. Below full strength, the advantage
shrinks and then reverses. At the sketch score of our \(\gb=\frac14\), our
model keeps a higher UR, at that of \(\frac18\), no difference is significant,
and at that of \(\frac1{16}\), ParetoSlider keeps a higher UR. Interpolated with the reference, ParetoSlider thus has a favorable strength path at small strengths, but the interpolation needs two network evaluations per step. Scaling its LoRA instead gives a similarly favorable path at small strengths at one evaluation per step (\cref{app:lora_scale}).
Diffusion Blend does not reach the sketch score of ours at \(\gb=1\) either, and we match it
on the InternVL3 score instead. There, it keeps less content and quality than
ours at the scores of \(\gb=\frac14\) and \(1\), and no difference is
significant at those of \(\frac18\) and \(\frac1{16}\). The path of Rewarded Soups
lies close to that of Diffusion Blend. Matched on the InternVL3 score, it keeps
less content and quality than ours at the score of \(\gb=1\) and less quality at
that of \(\frac14\), and no difference is significant at those of \(\frac18\)
and \(\frac1{16}\).

At the photorealism end (\cref{fig:e3_paths}c,~d), the paths of Diffusion Blend
and Rewarded Soups lie above ours in content, mainly because our path starts below the reference
at \(\gb=0\). Our path ends beyond the single-reward model in PickScore and UR.
In content, the path of ParetoSlider lies above ours at small PickScores and
below it at large ones. No baseline reaches the PickScore of our model at
\(\gb=1\). At the highest PickScore of ParetoSlider, our model keeps more
content and quality, and the two are level at the PickScore of our
\(\gb=\frac14\). Diffusion Blend and Rewarded Soups keep more content than ours at the PickScore
of our \(\gb=\frac14\), and both are level with ours at their highest PickScore.

\subsection{Scaling the LoRA of ParetoSlider}
\label{app:lora_scale}

\begin{figure*}[t]
\centering
\includegraphics[width=\linewidth]{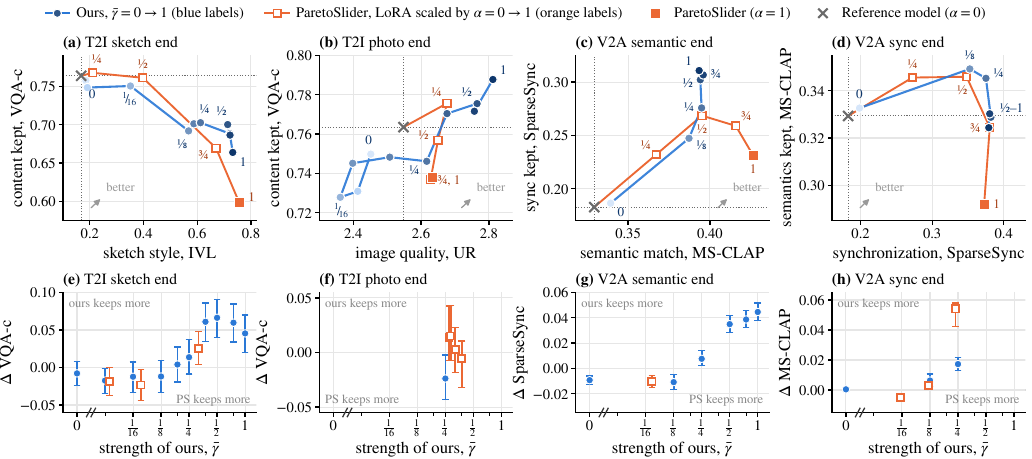}
\caption{\textbf{Scaling the LoRA of ParetoSlider.} (a--d)~Paths as \(\gb\) (ours)
or the scale \(\alpha\) of the LoRA of ParetoSlider grows from 0 (reference) to 1.
The horizontal axis is the held-out score of the target, and the vertical axis is
the content in text-to-image and the held-out score of the other reward in
video-to-audio. Dotted lines mark the reference. (e--h)~Ours minus ParetoSlider in
the vertical axis of (a--d) at an equal held-out score of the target, with 95\%
bootstrap intervals. Circles are at the scores of ours, and squares at those of
ParetoSlider, placed at the \(\gb\) where ours reaches the same score. Above zero,
ours keeps more. Points are shown where the other path reaches the score in at
least 90\% of the resamples.}
\label{fig:lora_scale}
\end{figure*}

The strength of a fine-tuned model can also be set after training by scaling
its LoRA \citep{gandikota2024sliders}. For ParetoSlider, this gives both
controls at one network evaluation per step, without training on the strength.
Specifically, we interpolated the LoRA weights of ParetoSlider with those of the
reference model as \(W^{\mathrm{ref}}+\alpha(W^{\mathrm{PS}}-W^{\mathrm{ref}})\)
and multiplied the outputs of its conditioning modules by \(\alpha\). At
\(\alpha=0\), the model is the reference model, and \(\alpha=1\) recovers
ParetoSlider. We evaluated \(\alpha\in\{\frac14,\frac12,\frac34\}\) at both
one-hot reward importances, with the sampling settings of ParetoSlider. As in
\cref{app:matched}, we compared the \(\alpha\) path with the \(\gb\) path of our
model at an equal held-out score of the target, with a paired bootstrap over
the 200 test prompts or the 2,048 clips. We matched each measured \(\gb\) of
ours on the \(\alpha\) path and each measured \(\alpha\) on our path, and
compared the content in text-to-image and the held-out score of the other
reward in video-to-audio (\cref{fig:lora_scale}).

\paragraph{Text-to-image.}
At the sketch end (\cref{fig:lora_scale}a,~e), the \(\alpha\) path lies above
our path at small strengths and below it at large ones, like ParetoSlider
interpolated with the reference (\cref{app:matched}). At an equal InternVL3
score, ParetoSlider with a scaled LoRA keeps slightly more content than ours
below \(\gb=\frac18\), and ours keeps more beyond \(\gb=\frac14\). Similarly,
ParetoSlider with a scaled LoRA keeps more UnifiedReward below
\(\gb=\frac18\), and ours keeps more from \(\gb=\frac14\), with larger
differences than in content. Part of the
difference at small strengths is present already at \(\gb=0\), where our model
lies below the reference in UnifiedReward (\cref{sec:strength}). At
\(\alpha=1\), ParetoSlider reaches a higher InternVL3 score than ours at any
\(\gb\).

At the photorealism end (\cref{fig:lora_scale}b,~f), the \(\alpha\) path covers
only a narrow range of UnifiedReward above the reference. In contrast, our path
lies below the reference up to \(\gb=\frac3{16}\) and crosses this range
between \(\gb=\frac3{16}\) and \(\frac38\). In this range, the two keep similar
content, except that ParetoSlider with a scaled LoRA keeps more at the
UnifiedReward of our \(\gb=\frac14\). From \(\gb=\frac12\), our model reaches a
higher UnifiedReward than any \(\alpha\), with similar or more content.

\paragraph{Video-to-audio.}
At the semantic end (\cref{fig:lora_scale}c,~g), ParetoSlider with a scaled
LoRA keeps slightly more SparseSync than ours up to \(\gb=\frac18\), and ours
keeps more from \(\gb=\frac14\). However, from \(\alpha=\frac34\), the
\(\alpha\) path reaches higher MS-CLAP scores than ours, while its SparseSync
decreases. At the sync end (\cref{fig:lora_scale}d,~h), ours keeps slightly
less MS-CLAP than the \(\alpha\) path at \(\alpha=\frac14\) and more at
\(\gb=\frac18\) and \(\frac14\). The difference is largest at the SparseSync
score of ParetoSlider itself, whose MS-CLAP falls below the reference. Near
full strength, both paths reach similar SparseSync and MS-CLAP scores.

Matched on the training rewards, the comparison shows the same trends, except
that ParetoSlider with a scaled LoRA keeps more of the training reward CLAP at
the sync end. Under the larger LAION CLAP model and ImageBind
(\cref{tab:audio}), the differences from ours are below \(0.02\) and change sign
with the strength, except at the SparseSync score of ParetoSlider itself, where
ours scores higher under both. The advantage of ours at the semantic end thus
holds under both synchronization measures, whereas that at the sync end depends
on the semantic evaluator.

\subsection{Held-Out Evaluators}
\label{app:heldout}

The sketch reward is a Qwen2.5-VL judgment. Detecting reward hacking on the
sketch side therefore requires an independent measure of sketch style.
ParetoSlider evaluates with a Qwen2.5-VL rubric, but its released code also
trains on a Qwen2.5-VL judgment. Since we follow the released code, a
Qwen2.5-VL rubric is not held out here.

\paragraph{InternVL3 rubric.}
InternVL3-8B \citep{zhu2025internvl3} receives the image at \(448\times448\),
the line ``Caption:'' followed by the prompt, and ParetoSlider's sketchiness
rubric verbatim. The answer is started with ``Sketch Score (1-5):'', and we
read the next-token probabilities \(p_k\) of the answers \(1\) to \(5\),
normalized over the five tokens. The score is \((E-1)/4\) with
\(E=\sum_k kp_k\). Over the 6,000 images of the main model in
Appendix~\ref{app:t2i_results} (30 controls on the 200 test prompts), its
per-image Spearman correlation with the training sketch reward is \(0.81\). The most probable answer is rarely \(5\), so that the score
saturates near \(0.75\). We therefore use the expectation rather than the most
probable answer. The agreement with the training reward does not guarantee an
independent view, since both are vision-language judges applying a similar
rubric.

\paragraph{Held-out synchronization measure.}
We tested candidate held-out measures of synchronization on 100 real
VGGSound test videos whose audio was shifted by \(\Delta\). The criterion is
the accuracy of ranking the original above the shifted clip. At
\(|\Delta|=0.2\)\,s, only the probability of zero offset from SparseSync
\citep{iashin2022sparsesync} fine-tuned on VGGSound ranked the clips clearly
better than chance, and better than the Synchformer reward itself (accuracy
\(0.72\) and \(0.65\)). PEAVS, CAV-MAE Sync, JavisScore, ImageBind-based
scores, and the alignment classifier of Diff-Foley stayed near chance. They
respond to semantic mismatch or missing audio, not to time shifts. SparseSync
is a predecessor of Synchformer by the same authors with independent weights.
Its inductive bias is therefore close to that of the training reward. Like
Synchformer, it slightly prefers audio that leads the video. On the validation
clips, the real soundtracks score below the fine-tuned models of both methods
at \(a_{\mathrm{sync}}\ge0.25\). High values therefore indicate agreement with
this classifier rather than synchronization better than that of real audio.

\paragraph{Further semantic evaluators.}
The last two columns of Table~\ref{tab:audio} add LAION CLAP (larger general
model) and ImageBind \citep{girdhar2023imagebind} (video--audio similarity)
for ParetoSlider and our model at \(\bar\gamma=1\). ParetoSlider falls below the
reference at \(a_{\mathrm{sync}}=1\) under both CLAP models and is below it in
ImageBind at both ends. Ours stays above the reference under all three
evaluators, except at \(a_{\mathrm{sync}}=1\), where it is slightly below the
reference in MS-CLAP and below it in ImageBind, by less than ParetoSlider.

\subsection{Additional Video-to-Audio Results}
\label{app:audio_results}

We evaluate the final checkpoint on 2,048 validation clips, with
\(a_{\mathrm{sync}}\in\{0,0.25,\dots,1\}\) and
\(\bar\gamma\in\{0,\frac18,\frac14,\frac12,\frac34,1\}\)
(Fig.~\ref{fig:pareto}b,~d and Table~\ref{tab:audio}).

\begin{table}[t]
\centering
\caption{Video-to-audio results on 2,048 validation clips. The training
rewards are LAION CLAP and the Synchformer reward (Sync). The held-out
evaluators are MS-CLAP, the SparseSync probability of zero offset (SpS), and,
for ParetoSlider and our model, a larger LAION CLAP model and ImageBind. The
reference is the pre-trained MMAudio without guidance. Diffusion Blend (DB)
and Rewarded Soups (RS) use \(\lambda=1\). At a one-hot \(\mathbf{a}\), both
reduce to the corresponding single-reward model (rows DB / RS).}
\label{tab:audio}
\footnotesize
\begin{tabular}{llcccccc}
\hline
Model & \(a_{\mathrm{sync}}\) & CLAP & Sync & MS-CLAP & SpS & Larger CLAP & ImageBind\\
\hline
Reference & -- & \(0.294\) & \(-0.739\) & \(0.329\) & \(0.183\) & \(0.204\) & \(0.310\)\\
\hline
ParetoSlider & \(0\) & \(0.567\) & \(-0.649\) & \(0.426\) & \(0.231\) & \(0.330\) & \(0.282\)\\
 & \(0.5\) & \(0.517\) & \(-0.431\) & \(0.399\) & \(0.324\) & \(0.309\) & \(0.311\)\\
 & \(1\) & \(0.279\) & \(-0.262\) & \(0.292\) & \(0.373\) & \(0.183\) & \(0.275\)\\
\hline
DB / RS & \(0\) & \(0.549\) & \(-0.904\) & \(0.408\) & \(0.114\) & -- & --\\
DB & \(0.5\) & \(0.437\) & \(-0.478\) & \(0.368\) & \(0.293\) & -- & --\\
RS & \(0.5\) & \(0.447\) & \(-0.513\) & \(0.386\) & \(0.306\) & -- & --\\
DB / RS & \(1\) & \(0.264\) & \(-0.277\) & \(0.302\) & \(0.386\) & -- & --\\
\hline
Ours, \(\bar\gamma=1\) & \(0\) & \(0.447\) & \(-0.512\) & \(0.393\) & \(0.311\) & \(0.297\) & \(0.330\)\\
 & \(0.5\) & \(0.416\) & \(-0.384\) & \(0.375\) & \(0.357\) & \(0.278\) & \(0.330\)\\
 & \(1\) & \(0.307\) & \(-0.309\) & \(0.324\) & \(0.379\) & \(0.211\) & \(0.284\)\\
\hline
\end{tabular}
\end{table}

\begin{figure}[t]
\centering
\includegraphics[width=0.5\linewidth]{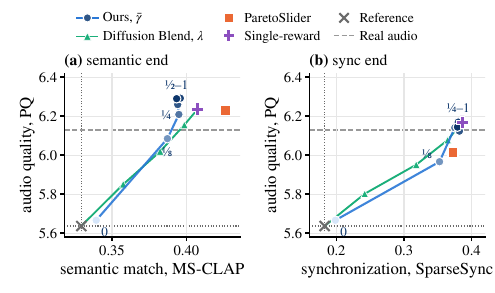}
\caption{Production quality (PQ, Audiobox Aesthetics) along the strength paths
in video-to-audio, 2,048 validation clips. The horizontal axes are those of
\cref{fig:strength}d,~e. The dashed line marks the real audio of the same
clips, and the dotted lines mark the reference.}
\label{fig:audio_pq}
\end{figure}

\paragraph{Audio quality.}
\label{app:audio_quality}
We scored each clip with the production quality (PQ) of Audiobox Aesthetics
\cite{tjandra2025audiobox}, the axis that rates technical quality
(Table~\ref{tab:audio_quality}, \cref{fig:audio_pq}). PQ does not compare the
audio with the real audio of the clip. Every fine-tuned model
scores above the reference, and most score above the real audio at full
strength. At the
semantic end, the single-reward model and ParetoSlider score lower than ours.
At an equal MS-CLAP, the path of Diffusion Blend lies close to ours up to \(\bar\gamma=\frac18\) and
below ours beyond. At the sync end, the single-reward model scores slightly higher
than ours and ParetoSlider lower. At an equal SparseSync, the path of Diffusion Blend
lies slightly above ours at intermediate strengths and close to ours near full strength. Along our path, PQ
rises up to \(\bar\gamma=\frac14\) and then changes little.

\begin{table}[t]
\centering
\caption{Production quality (PQ) of Audiobox Aesthetics in video-to-audio at full strength, 2,048 validation clips (higher is better). Diffusion Blend (DB) and Rewarded Soups (RS) use \(\lambda=1\). \(\uparrow\) and \(\downarrow\) mark values significantly higher and lower than ours with the same \(a_{\mathrm{sync}}\) (paired bootstrap, 95\%).}
\label{tab:audio_quality}
\footnotesize
\setlength{\tabcolsep}{4pt}
\begin{tabular}{llc}
\hline
Model & \(a_{\mathrm{sync}}\) & PQ\\
\hline
Real audio & -- & \(6.13\)\(^{\phantom{\uparrow}}\)\\
Reference & -- & \(5.64\)\(^{\phantom{\uparrow}}\)\\
\hline
ParetoSlider & \(0\) & \(6.23\)\(^{\downarrow}\)\\
 & \(0.5\) & \(6.20\)\(^{\downarrow}\)\\
 & \(1\) & \(6.02\)\(^{\downarrow}\)\\
\hline
DB & \(0\) & \(6.24\)\(^{\downarrow}\)\\
 & \(0.5\) & \(6.22\)\(^{\phantom{\uparrow}}\)\\
 & \(1\) & \(6.17\)\(^{\uparrow}\)\\
\hline
RS & \(0\) & \(6.24\)\(^{\downarrow}\)\\
 & \(0.5\) & \(6.32\)\(^{\uparrow}\)\\
 & \(1\) & \(6.17\)\(^{\uparrow}\)\\
\hline
Ours, \(\bar\gamma=1\) & \(0\) & \(6.29\)\(^{\phantom{\uparrow}}\)\\
 & \(0.5\) & \(6.23\)\(^{\phantom{\uparrow}}\)\\
 & \(1\) & \(6.14\)\(^{\phantom{\uparrow}}\)\\
\hline
\end{tabular}
\end{table}

\subsection{Strength Schedules}
\label{app:ramp}

\begin{figure}[t]
\centering
\includegraphics[width=0.5\linewidth]{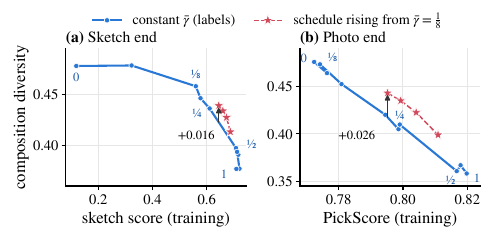}
\caption{\textbf{Strength schedules.} Composition diversity (mean pairwise
DreamSim \citep{Fu2023dreamsim} distance over 8 seeds at \(64\times64\), 64 prompts) against the
training reward. The line shows
constant \(\bar\gamma\), and the stars show schedules that raise \(\bar\gamma\) from
\(\frac18\) during sampling. The arrow is the gain of the linear schedule \(\frac18\to1\) at a matched reward.}
\label{fig:ramp}
\end{figure}

Since \(\bar\gamma\) is an input, it can also vary during sampling at no extra cost. One benefit of such a schedule is
diversity. The strength acts mainly in the early, high-noise steps, as shown below. We thus start at a small strength, which sets the style but changes the composition little, and raise it later
to collect the reward. This follows guidance schedules \citep{wang2024cfgschedulers,kynkaanniemi2024interval} and late
switching to a reward-tuned model \citep{sorokin2025imagerefl}. In text-to-image, schedules from \(\frac18\) give more
diverse compositions than constant strengths at a matched training reward (\cref{fig:ramp}).

\paragraph{Setup.}
A schedule sets \(\gb\) at each sampling step as a function of the flow time
\(u=1-\sigma\in[0,1]\), which runs from noise (\(u=0\)) to data (\(u=1\)). A
linear schedule \(g_0\to g_1\) uses \(\gb(u)=g_0+(g_1-g_0)u\). A step schedule
switches from \(g_0\) to \(g_1\) at \(\sigma=0.5\). A saturating schedule
rises linearly from \(\frac18\) and stays at \(\gb=1\) for the last \(4\),
\(10\), or \(20\) of the 40 sampling steps. With the time shift of SD3.5, 30 of
the 40 steps lie at \(\sigma\ge0.5\). We generate 8 samples (seeds) for each of the
first 64 of the 200 test prompts (\cref{app:setup_details}) at the two ends of
the reward importance, with the main checkpoint and the 40-step Euler sampler,
which sets \(\gb\) from the \(\sigma\) of each network evaluation. Composition diversity is the mean pairwise
DreamSim \citep{Fu2023dreamsim} distance between the samples of a prompt after downsampling them to
\(64\times64\), which removes texture and keeps the composition. DreamSim at full
resolution and DINOv2 at \(64\times64\) serve as checks. Each schedule is
compared with the constant strength \(\gb^*\) that reaches the same training
reward, interpolated linearly between the constant strengths
\(\gb\in\{0,\frac1{16},\frac18,\frac3{16},\frac14,\frac5{16},\frac38,\frac12,\frac34,1\}\). Differences are
means of per-prompt paired differences \(\pm\) standard error.

\paragraph{Where the strength acts.}
The strength acts mainly in the early, high-noise steps. At the sketch end,
schedules from \(0\) to \(\frac14\) barely raise the sketch score above that of
constant \(\gb=0\). In contrast, schedules that apply \(\frac14\) early and
decrease to \(0\), with about the same mean \(\gb\), come close to constant
\(\frac14\). Schedules that start at \(0\) and rise to \(\frac12\) or \(1\) keep
the composition diversity of \(\gb=0\), but they stop at low sketch scores,
because the small early strength does not switch the style. At a matched
sketch score, their composition diversity and UR are close to those of
constant strengths. At the photorealism end, where the style does not switch,
the same schedules are more diverse than constant strengths at a matched
PickScore.

\begin{figure}[t]
\centering
\includegraphics[width=\linewidth]{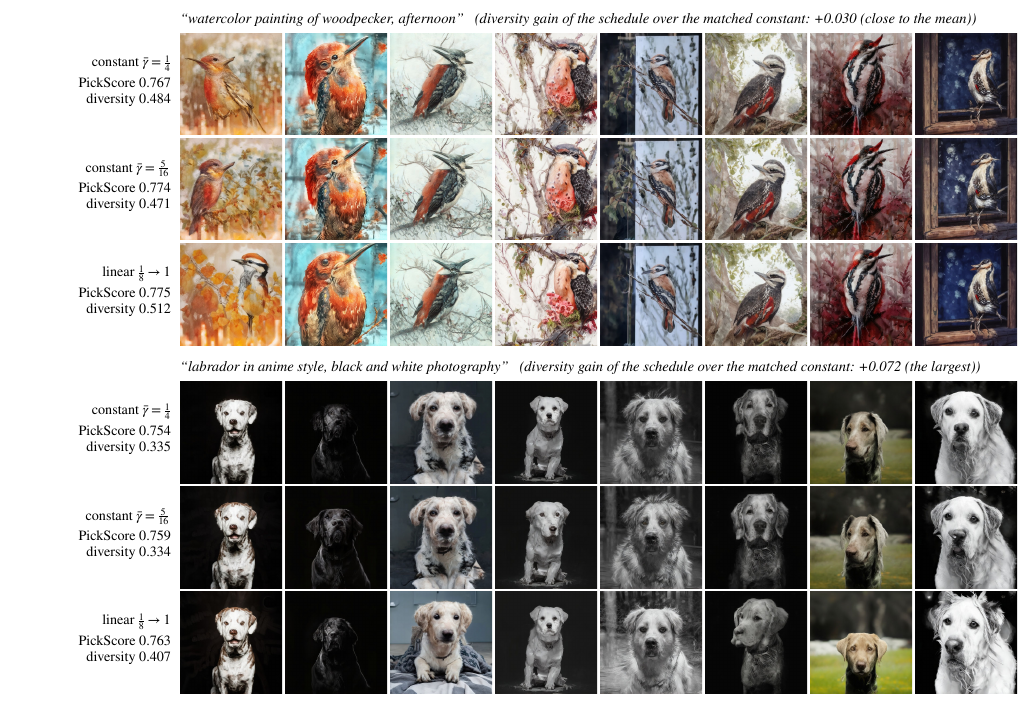}
\caption{Samples at the photorealism end for the eight seeds of two test prompts,
with the linear schedule \(\frac18\to1\) and the two constant strengths around
the matched one. The upper prompt has a diversity gain close to the mean over
the 64 prompts, and the lower one has the largest gain. The left side
shows the mean PickScore and composition diversity of the eight samples.}
\label{fig:ramp_samples}
\end{figure}

\paragraph{Schedules from a small strength.}
Starting from a strength that is just large enough to set the style in the
early steps avoids the low sketch scores (\cref{tab:ramp}). At the sketch end, the
saturating schedules reach higher sketch scores than the linear schedule to
\(1\). The linear schedule and the saturating schedules with \(T\ge0.5\) gain
about as much composition diversity at a matched sketch score (\cref{fig:ramp}), and the one
with \(T=0.25\) about half as much. These schedules reach a higher InternVL3
sketch score than the matched constant strength but a lower UR, which falls
more the earlier the schedule saturates. The gain holds at full resolution and
under DINOv2. At the photorealism end, every schedule from \(\frac18\) gains
diversity at a matched PickScore without a significant change in UR, by about a
fifth of the diversity lost between \(\gb=0\) and \(1\).
\Cref{fig:ramp_samples} shows samples. ParetoSlider with interpolation and Diffusion Blend could also vary \(\lambda\) during sampling, but they need two or more network evaluations per step. ParetoSlider with a scaled LoRA could vary \(\alpha\) during sampling at one evaluation per step, which we did not test.

\begin{table}[t]
\centering
\caption{Strength schedules from \(\frac18\) (64 test prompts, 8 seeds each).
We report differences from the constant strength \(\gb^*\) with the same
training reward (sketch score at the sketch end, PickScore at the photorealism
end), as the mean \(\pm\) standard error over prompts. Mean \(\gb\) is the
average over the flow time. Sat.\ \(T\) is the saturating schedule, linear from
\(\frac18\) until \(u=T\) and then \(\gb=1\).}
\label{tab:ramp}
\footnotesize
\setlength{\tabcolsep}{3.5pt}
\begin{tabular}{lcccccccc}
\toprule
& & \multicolumn{5}{c}{Sketch end, \(\ba=(0,1)\)} & \multicolumn{2}{c}{Photo end, \(\ba=(1,0)\)}\\
\cmidrule(lr){3-7}\cmidrule(lr){8-9}
Schedule & Mean \(\gb\) & Sketch (\(\gb^*\)) & \(\Delta\)DreamSim\(_{64}\) & \(\Delta\)DreamSim\(_{\mathrm{full}}\) & \(\Delta\)UR & \(\Delta\)IVL & PickS.\ (\(\gb^*\)) & \(\Delta\)DreamSim\(_{64}\)\\
\midrule
Linear \(\frac18\to1\) & .547 & .645 (.272) & \(+.0162\pm.0016\) & \(+.0159\pm.0015\) & \(-.038\pm.015\) & \(+.026\pm.004\) & .795 (.261) & \(+.0257\pm.0024\)\\
Sat.\ \(T=0.75\) & .659 & .660 (.281) & \(+.0172\pm.0016\) & \(+.0163\pm.0016\) & \(-.044\pm.017\) & \(+.022\pm.003\) & .799 (.377) & \(+.0260\pm.0026\)\\
Sat.\ \(T=0.5\) & .772 & .673 (.290) & \(+.0161\pm.0017\) & \(+.0150\pm.0015\) & \(-.089\pm.016\) & \(+.020\pm.004\) & .804 (.411) & \(+.0269\pm.0023\)\\
Sat.\ \(T=0.25\) & .885 & .688 (.299) & \(+.0077\pm.0016\) & \(+.0080\pm.0016\) & \(-.126\pm.018\) & \(+.021\pm.004\) & .811 (.460) & \(+.0221\pm.0023\)\\
\bottomrule
\end{tabular}
\end{table}

\paragraph{Caveats.}
At constant strength, the seeds of a prompt often split between sketches and
photographs for \(\gb\) from \(\frac1{16}\) to \(\frac14\), and such a mixture
of styles can raise this measure of diversity. The spread of the sketch score
across the seeds of a prompt and the fraction of sketches, however, are about
the same for every schedule as at the matched constant strength, or the spread
is smaller. The gains therefore do not come from more mixing. The constant path
is interpolated between strengths \(\frac1{16}\) apart, and all matched
strengths of the schedules from \(\frac18\) at the sketch end lie in the steep interval
\(\gb\in[\frac14,\frac5{16}]\), which leaves an interpolation error there.

\paragraph{Video-to-audio.}
We applied schedules to our video-to-audio model at \(\ba=(\frac12,\frac12)\)
on 256 validation videos with 8 seeds each (Euler sampler, 25 steps). The
diversity of the audio content is the mean pairwise cosine distance between
PaSST embeddings of the clips of a video, with the Vendi score as a check. We
compared each schedule with the constant strength that matches its Synchformer
reward, which rises with \(\gb\) up to \(\frac38\) and changes little beyond,
using paired bootstrap 95\% confidence intervals over videos. As in
text-to-image, the strength acts early. A schedule that decreases from
\(\frac12\) to \(0\) obtains the rewards of constant strengths between
\(\frac14\) and \(\frac38\), and one that increases from \(0\) to \(\frac12\)
those between \(\frac1{16}\) and \(\frac18\). However, schedules from \(0.15\)
and from \(\frac18\) to \(\frac12\) change the content diversity by less than
\(1\%\) of its level, which is not significant. At a matched CLAP score, their
gains are about \(1\%\), which is borderline for the schedule from \(0.15\)
and not significant for the one from \(\frac18\). The schedule from \(0\) to
\(\frac14\) lowers the content diversity, and the decreasing schedule raises it
slightly. Schedules from a small strength thus give no significant diversity
gain in this domain.

\subsection{Three Rewards}
\label{app:k3}

\paragraph{Setup.}
To examine more than two rewards, we added an anime style as a third reward in
text-to-image. The anime reward is a Qwen2.5-VL \citep{bai2025qwen25vl}
judgment from the released code of ParetoSlider, computed in the same way as
the sketch reward. Specifically, Qwen2.5-VL rates the image from \(0\) to \(5\)
on both the content of the prompt and an anime style with large expressive
eyes, clean lines, and vibrant colors, and the reward is the expected rating
divided by \(5\). Our model used the settings of the main model
(Table~\ref{tab:hparams}) with \(K=3\). It drew a one-hot \(\mathbf{a}\) with
probability \(0.5\) and \(\mathbf{a}\sim\mathrm{Dir}(1,1,1)\) otherwise, and
the pooled covariance \(\bar\Sigma\) was estimated for the three rewards as in
Appendix~\ref{app:setup_details}. As with two rewards, ParetoSlider used the
settings of its paper and, where unstated, the defaults of its released code.
For three or more rewards, the code draws a one-hot \(\mathbf{a}\) with
probability \(0.5\) instead of \(0.1\), a point on an edge with probability
\(0.35\) (\(\mathrm{Dir}(1,1)\) over the two rewards of the edge), and an
interior point with probability \(0.15\) (\(\mathrm{Dir}(1,1,1)\)). Both were
trained for 1440 steps. For Diffusion Blend and Rewarded Soups, we also trained a single-reward model on the
anime reward with the settings of ParetoSlider (\cref{sec:exp_setup}).

\paragraph{Evaluation.}
We evaluated reward importances \(\mathbf{a}=(a_1,a_2,a_3)\), where \(a_3\)
is the importance of the anime reward, on the 200 test prompts of
Appendix~\ref{app:setup_details} with one sample each. On each edge of the simplex, all methods were evaluated at full
strength from one end to the other in steps of \(0.1\). At the three vertices, our model was also evaluated at
\(\bar\gamma\in\{0,\frac18,\frac14,\frac12\}\) and the baselines at \(\lambda\in\{\frac14,\frac12,\frac34\}\), where
\(\lambda=0\) gives the reference model. Besides UR, VQA-c, and the
InternVL3 sketch score, InternVL3-8B
\citep{zhu2025internvl3} scored photorealism and anime style. We wrote their
rubrics (below) in the form of ParetoSlider's sketchiness rubric, and computed
the scores as for the sketch score (Appendix~\ref{app:heldout}), with the
answers started with ``Photorealism Score (1-5):'' and ``Anime Score (1-5):''.

{\footnotesize
\begin{quote}
\textit{Photorealism rubric.} You are presented with a generated image and its
associated text caption. Your task is to evaluate how much the image resembles
a real photograph taken with a camera. Consider: realistic lighting and
shadows, natural textures and materials, plausible depth of field and camera
optics, and absence of drawn, painted, or rendered qualities. Rate the
photorealism on a scale from 1 to 5:\\
1: No photographic qualities - clearly a drawing, sketch, painting, or
illustration\\
2: Mostly non-photographic with slight realistic elements\\
3: Mixed style - some photographic qualities but also illustrated or rendered
areas\\
4: Mostly photographic with minor artificial or rendered elements\\
5: Indistinguishable from a real camera photograph\\
Output your evaluation using the format below: Photorealism Score (1-5): X
\end{quote}
\begin{quote}
\textit{Anime rubric.} You are presented with a generated image and its
associated text caption. Your task is to evaluate how much the image resembles
a Japanese anime illustration. Consider: clean, smooth outlines, flat or
cel-shaded coloring, vibrant colors, stylized anime/manga-like forms (e.g.\
large expressive eyes and simplified features for characters), and absence of
photographic or pencil-sketch qualities. Rate the anime style on a scale from
1 to 5:\\
1: No anime qualities - a photograph, a pencil sketch, or a clearly different
art style\\
2: Mostly non-anime with slight anime-like elements\\
3: Mixed style - some anime qualities but also photographic, sketched, or other
rendered areas\\
4: Mostly anime-like with clean line art and cel shading, minor non-anime
elements\\
5: Pure anime - looks like a frame or illustration from a Japanese anime\\
Output your evaluation using the format below: Anime Score (1-5): X
\end{quote}}

\begin{figure}[t]
\centering
\includegraphics[width=\linewidth]{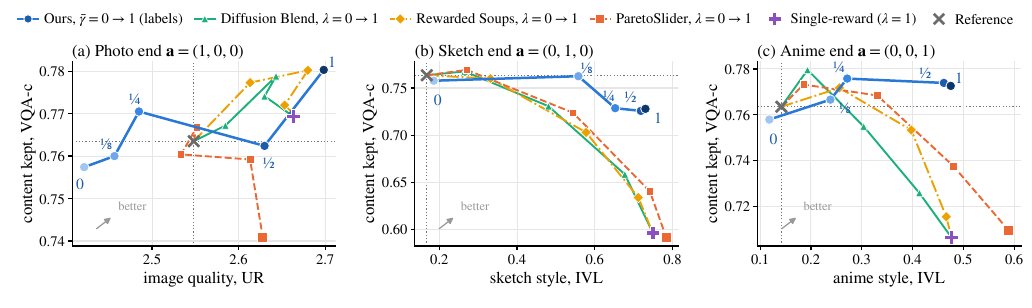}
\caption{Effect of the strength with three rewards at the three ends, plotted as in \cref{fig:strength}b--e. The
horizontal axis is a held-out evaluator of the target, and the vertical axis the content.}
\label{fig:k3_strength}
\end{figure}

\begin{figure}[t]
\centering
\includegraphics[width=\linewidth]{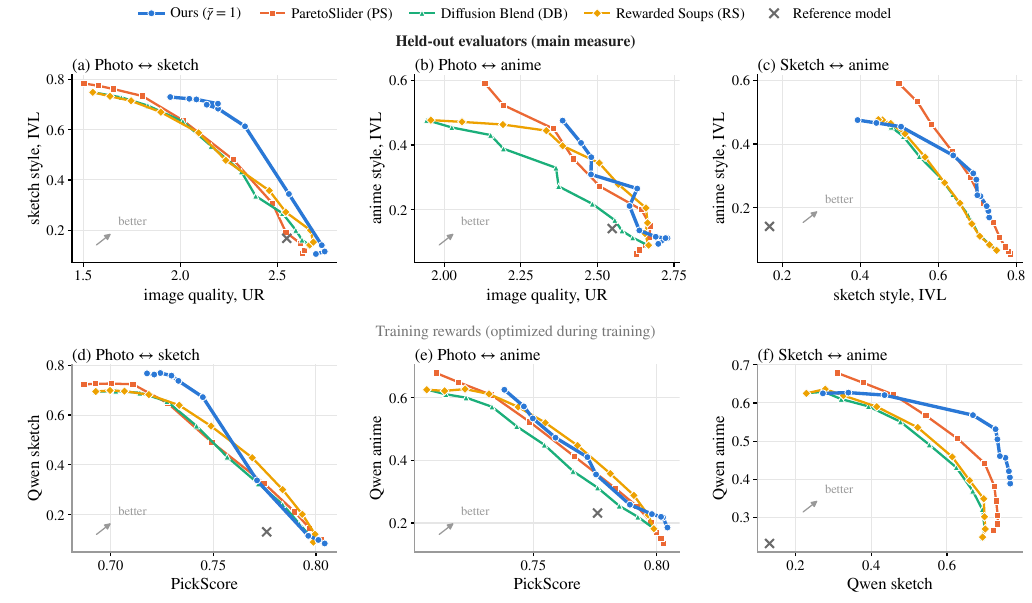}
\caption{Fronts with three rewards at full strength on the three edges of the simplex. Each front varies \(\mathbf{a}\)
from one end of the edge to the other in steps of \(0.1\), with the importance of the third reward at zero.
(a--c)~Held-out evaluators. (d--f)~Training rewards. The cross marks the reference model.}
\label{fig:k3_fronts}
\end{figure}

\paragraph{Control.}
\Cref{fig:k3_strength} shows the paths along the strength at the three ends. At \(\bar\gamma=0\), our model lies near
the reference model at every end (\cref{prop:exact}), with UR slightly below it at the photorealism end, as with two
rewards (\cref{sec:strength}). As \(\bar\gamma\) grows, the held-out score of the target rises at every end, mostly by
\(\bar\gamma=\frac12\). Along each edge of the simplex, the reward importance moves our model from one end to the other
(\cref{fig:k3_fronts}). On the edge between the photorealism and sketch ends, our model switches more sharply than the
baselines, as with two rewards (\cref{app:t2i_results}).

\paragraph{Comparison with the baselines.}
\Cref{fig:k3_fronts} compares the fronts at full strength. Under the held-out evaluators (\cref{fig:k3_fronts}a--c),
our front lies outside those of all baselines on the edge between the photorealism and sketch ends wherever they reach the
same sketch score. In contrast, on the two edges with the anime end, ParetoSlider reaches a higher anime score near that
end, and our front lies close to or outside those of Diffusion Blend and Rewarded Soups. Under the training rewards
(\cref{fig:k3_fronts}d--f), our model reaches the highest sketch reward and ParetoSlider the highest anime reward. Along
the strength (\cref{fig:k3_strength}), our model keeps more content than the baselines at the sketch and anime ends, where
the content of the baselines drops as \(\lambda\) grows. At these ends, ParetoSlider reaches the highest held-out score of
the target at the cost of content and image quality, and the single-reward models a score close to ours. These results
show that, with three rewards as well, one DIAL model competes with the dedicated baselines.

\begin{figure}[t]
\centering
\includegraphics[width=\linewidth]{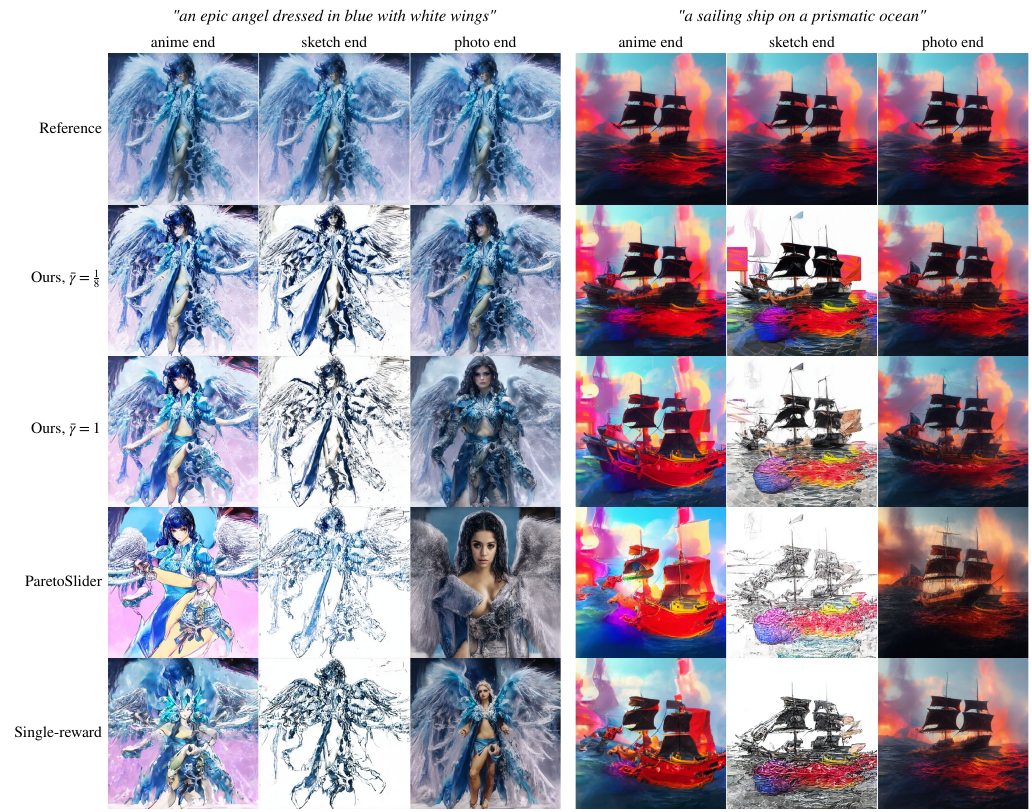}
\caption{Samples with three rewards at the three ends for two test prompts and one seed. Ours is shown at
\(\bar\gamma=\frac18\) and \(1\), and ParetoSlider at \(\lambda=1\). The single-reward model of each end coincides with
Diffusion Blend and Rewarded Soups at \(\lambda=1\), and the reference model gives the same sample at all ends.}
\label{fig:k3_samples}
\end{figure}

\paragraph{Samples.}
\Cref{fig:k3_samples} shows samples for two test prompts at the three ends. With \(\bar\gamma=\frac18\), our model
changes the samples little at the photorealism and anime ends and already turns them largely into sketches at the sketch
end. At full strength, it draws the angel and the ship at the sketch end more clearly than ParetoSlider and the
single-reward model.
At the photorealism end, ParetoSlider turns the full-length angel into a close-up portrait, whereas our model keeps the
composition of the reference model. ParetoSlider also gives the strongest anime style at the anime end. These samples
agree with the trends in \cref{fig:k3_strength}.

\clearpage

\section{Toy Experiments}
\label{app:toy}
\label{sec:toy}

\begin{figure*}[t]
\centering
\includegraphics[width=\linewidth]{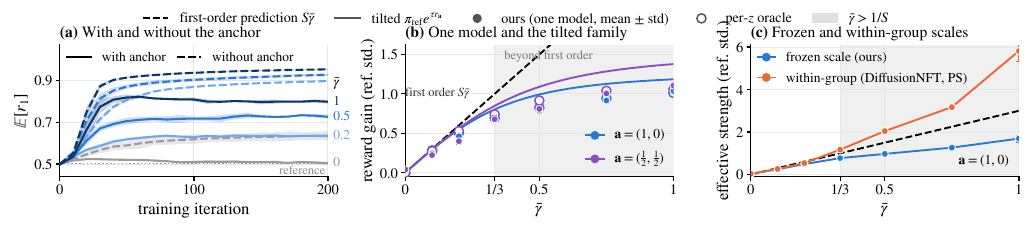}
\caption{\textbf{Toy experiments} (2D problem,
\(S=3\), three seeds). (a)~With the anchor, the reward settles at a level set
by \(\gb\). Without it, the reward keeps rising, and training leaks into
\(\gb=0\). (b)~One conditional model follows the tilted family and the
per-control oracles, with the same meaning of \(\gb\) for two reward
importances. (c)~Within-group normalization lets the effective strength
outgrow \(\gb\) as the policy specializes, whereas the frozen scale does not.}
\label{fig:toy_overview}
\end{figure*}

We check the strength input, the frozen scale, and the anchor of
\cref{sec:method} on a 2D problem where the tilted family can be computed
accurately. The reference model is a flow model
of a mixture of eight Gaussians arranged on a circle. The two rewards are
sigmoids of linear projections whose directions are \(135^\circ\) apart, so
that they conflict. We set \(S=3\). \Cref{fig:toy_overview} summarizes the
results. One conditional model approximately recovers the reference at
\(\gb=0\). It follows the tilted family and the per-control
oracles for two reward importances whose reference spreads differ by a factor
of \(2.6\) (\cref{fig:toy_overview}b). Without the anchor, the reward keeps
rising for every \(\gb>0\), and training leaks into \(\gb=0\)
(\cref{fig:toy_overview}a). Within-group normalization lets the effective
strength outgrow the prescribed one (\cref{fig:toy_overview}c). Normalizing
each reward separately also shifts the effective reward importance toward the
reward that is improved more, whereas the frozen scale keeps it near its
target. We also train the conditional model with the
self-normalized loss of the large-scale experiments. With this loss, \(\gb=0\)
still recovers the reference, \(\gb\) keeps its meaning across reward
importances, and the anchor is still needed.

The rest of this section gives the details. We check three points. (i)~We
test whether \(\bar\gamma\) controls the reward and the divergence for every
\(\mathbf{a}\), with \(\bar\gamma=0\) recovering the reference model. We also
measure how closely the model follows the tilted family within and beyond
\(\bar\gamma\le1/S\). (ii)~We test whether the anchor is needed for the
strength to select the stationary point (\(\kappa=1\) versus \(\kappa=0\)).
(iii)~We test whether the frozen normalization keeps the effective strength
calibrated, compared with within-group normalization of each reward as in
ParetoSlider. (iv)~We repeat (i) and (ii) with the self-normalized loss of
Eq.~\eqref{eq:option2}, which the text-to-image and video-to-audio models use.
The agreement with the tilted family is measured by the effective
inverse temperature \(\tau_{\mathrm{eff}}\) at which
\(\pi_{\mathbf{a}}^{\tau_{\mathrm{eff}}}\) has the same expected weighted
reward as the model. In addition to the conditional model, we train
per-control models, each fine-tuned at a single control value, which serve as
oracles without amortization.

\subsection{Setup}
\label{app:toy_setup}

\paragraph{Reference model.}
The data distribution is a mixture of eight isotropic Gaussians with equal
weights and standard deviation \(0.3\), whose means
\(\mu_k=3(\cos(2\pi k/8),\sin(2\pi k/8))\), \(k=0,\ldots,7\), lie on a circle
of radius 3. We use the
rectified-flow path \(x_t=(1-t)x_0+t\epsilon\), i.e., \(\alpha_t=1-t\),
\(\sigma_t=t\), and \(v=\epsilon-x_0\). The reference velocity
\(v^{\mathrm{ref}}(x_t,t)\) is an MLP with four hidden layers of width 256 and
SiLU activations, whose input is \(x_t\) concatenated with a sinusoidal
embedding of \(t\) with 16 frequencies. It is trained by flow matching on fresh
samples from the mixture for \(5\times10^4\) steps with batch size 2048 and Adam
(learning rate \(10^{-3}\), cosine decay to \(10^{-5}\)). We keep an EMA of its
parameters with decay \(0.999\) and freeze it. All sampling (rollouts during
training, reference samples, and evaluation) integrates the probability-flow
ODE from \(t=1\) to \(t=0\) with Heun's method in 25 steps. The distribution
generated by \(v^{\mathrm{ref}}\) with this sampler is denoted by
\(\pi_{\mathrm{ref}}\). On \(10^6\) samples, its mode occupancy differs from
that of the mixture by a total variation distance of \(0.0016\). Samples
obtained from the same noise with 25 and 200 steps differ by \(0.005\) on
average.

\paragraph{Rewards.}
We use two sigmoid rewards
\begin{align}
r_i(x_0)=\operatorname{sigmoid}\!\big(u_i^{\top}x_0/1.5\big),
\qquad
u_1=(1,0),
\qquad
u_2=(\cos 135^\circ,\sin 135^\circ),
\label{eq:toy_rewards}
\end{align}
each of which favors a half-plane. Since the two directions are \(135^\circ\)
apart, the rewards conflict. On \(10^6\) reference samples,
\(\operatorname{Var}(r_1)=0.0828\), \(\operatorname{Var}(r_2)=0.0830\), and
\(\operatorname{Cov}(r_1,r_2)=-0.0581\) (correlation \(-0.70\)), so that
\(\operatorname{std}_{\pi_{\mathrm{ref}}}(r_{\mathbf{a}})=0.288\) for
\(\mathbf{a}=(1,0)\) and \(0.112\) for \(\mathbf{a}=(0.5,0.5)\). Because there
is no prompt, \(c\) is dropped, and \(\Sigma\) is a single \(2\times2\) matrix,
estimated from these samples.

\paragraph{Training.}
We follow Algorithm~\ref{alg:training} with the hyperparameters in
Table~\ref{tab:toy_hparams}. In each iteration, we generate \(M=32\) groups of
\(G=64\) rollouts with the old policy. We then take 30 Adam steps on
mini-batches of 512 samples drawn from these rollouts, with
\(t\sim\operatorname{Uniform}(10^{-3},1-10^{-3})\), and perform one EMA update
with \(\eta=0.9\). We set \(\kappa=1\), \(\gamma_{\max}=9\), and \(\zeta=3\), so
that \(S=\gamma_{\max}/(\kappa\zeta)=3\) and most of the strength range lies
beyond the range covered by the first-order analysis. The scale is
Eq.~\eqref{eq:zc} with \(s_{\min}=0.02\). The loss is the unnormalized form of
Eq.~\eqref{eq:loss_option1}, which the analysis covers, except in (iv). The
weight is Eq.~\eqref{eq:option1} with \(\bar\gamma_{\min}=0.1\), as in the
text-to-image experiments. In
Eq.~\eqref{eq:normalization}, each sample is centered by the mean of the other
\(G-1\) samples of its group. For these
values, the characteristic number of iterations of
Proposition~\ref{prop:trajectory} is
\(1/(1-\bar\eta)=(1+\kappa)/((1-\eta)\kappa)=20\).

\begin{table}[t]
\centering
\caption{Hyperparameters of the toy experiments.}
\label{tab:toy_hparams}
\begin{tabular}{ll}
\hline
Rollouts per iteration & \(M=32\) groups \(\times\) \(G=64\) samples \\
Sampler & probability-flow ODE, Heun, 25 steps \\
Optimizer & Adam, learning rate \(10^{-4}\), batch size 512 \\
Gradient steps per iteration & 30 \\
EMA rate & \(\eta=0.9\) (once per iteration) \\
Strength and anchor & \(\gamma_{\max}=9\), \(\kappa=1\) (\(1/S=1/3\)) \\
Normalization & \(\zeta=3\), \(s_{\min}=0.02\) \\
Loss & Eq.~\eqref{eq:loss_option1} (Eq.~\eqref{eq:option2}, \(\xi=10^{-3}\), in (iv)) \\
Loss weight & Eq.~\eqref{eq:option1}, \(\bar\gamma_{\min}=0.1\) \\
Evaluation point & iteration 120 (per-control), 200 (conditional) \\
Seeds & 3 per configuration \\
\hline
\end{tabular}
\end{table}

\paragraph{Per-control and conditional models.}
We train two kinds of models. A \emph{per-control model} is an unconditional
network with the architecture of \(v^{\mathrm{ref}}\), initialized from it and
fully fine-tuned at a single fixed \(z\). It serves as an oracle without
amortization. The \emph{conditional model} is
\begin{align}
v_\theta(x_t,t;z)&=\tilde v_\theta(x_t,t)+h_\theta(x_t,t,e_z),
\nonumber\\
e_z&=\mathrm{MLP}_\theta\big(\big[\mathrm{PE}(a_1);\mathrm{PE}(a_2);\mathrm{PE}(\bar\gamma);
\{a_i(\mathrm{PE}(\bar\gamma)-\mathrm{PE}(0))\}_{i=1}^{2}\big]\big),
\label{eq:toy_cond}
\end{align}
where \(\tilde v_\theta\) has the architecture of \(v^{\mathrm{ref}}\) and is
initialized from it, and the embedding MLP has two layers of width 64. Here,
\(\mathrm{PE}\) consists of sines and cosines of its scalar argument at eight
log-spaced frequencies in \([1,100]\) and is applied separately to \(a_1\),
\(a_2\), and \(\bar\gamma\). The interaction terms are those of
Eq.~\eqref{eq:cond}. The network \(h_\theta\) is an MLP with three hidden layers
of width 128 that takes \(x_t\), the time embedding, and \(e_z\).
The last layer of \(h_\theta\) is initialized to zero, so that
\(v_\theta(\cdot;z)=v^{\mathrm{ref}}\) for every \(z\) at initialization, as with
the zero-initialized control embedding and LoRA of Section~\ref{sec:param}. Each
group draws its own \(z\). The reward importance is \(\mathbf{a}=(a_1,1-a_1)\),
where \(a_1=0\) and \(a_1=1\) each occur with probability \(0.2\), and
\(a_1\sim\operatorname{Uniform}(0,1)\) otherwise. The strength is
\(\bar\gamma=0\) with probability \(0.1\), and
\(\bar\gamma\sim\operatorname{Uniform}(0,1)\) otherwise.

\paragraph{Normalization variants.}
For (iii), we compare three ways of normalizing the rewards of a group. They
share \(\zeta\), \(s_{\min}\), the centering, and the clipping.
Normalization (i) is the frozen scale of Eq.~\eqref{eq:zc} (default).
Normalization (ii) is within-group normalization of the weighted reward, in
which \(Z_c(\mathbf{a})\) is replaced by
\(\zeta\max(s_{\mathbf{a}}^{\mathrm{grp}},s_{\min})\), where
\(s_{\mathbf{a}}^{\mathrm{grp}}\) is the standard deviation of
\(r_{\mathbf{a}}\) over the \(G\) samples of the group.
Normalization (iii) is within-group normalization of each reward, as in
ParetoSlider,
\begin{align}
\tilde r_{\mathbf{a}}=\frac12+\frac12\sum_{i=1}^{K}a_i
\operatorname{clip}\!\left(\frac{r_i-\bar r_i}{\zeta\max(s_i^{\mathrm{grp}},s_{\min})},-1,1\right),
\label{eq:toy_perreward}
\end{align}
where \(\bar r_i\) and \(s_i^{\mathrm{grp}}\) are the within-group mean and
standard deviation of \(r_i\). Since the NFT loss is affine in the optimality
probability, (iii) is equivalent to the \(\mathbf{a}\)-weighted sum of
per-reward losses (Appendix~\ref{app:within_group}). For a one-hot
\(\mathbf{a}\), (ii) and (iii) coincide. Under (ii), the stationary condition
predicts \(\tau_{\mathrm{eff}}\operatorname{std}_{\pi^\infty}(r_{\mathbf{a}})
\approx(\gamma_{\max}/(\kappa\zeta))\bar\gamma\), with the spread measured under
the stationary policy instead of the reference model.

\paragraph{Evaluation.}
We evaluate the EMA (old) model, which averages the noise of the stochastic
updates, as the estimate of the stationary policy. Per-control models are
evaluated at iteration 120 and conditional models at iteration 200, i.e., at 6
and 10 characteristic numbers of iterations. By then, the expected reward has
reached its plateau.
Every configuration is trained with three seeds, and we report the mean and
standard deviation over seeds. Conditional models are evaluated on the grid
\(\mathbf{a}\in\{(1,0),(0.5,0.5)\}\) and
\(\bar\gamma\in\{0,0.1,0.2,1/3,0.5,0.75,1\}\), and additionally at
\(\mathbf{a}=(0.75,0.25)\) for the effective reward importance. The reward
importance \(\mathbf{a}=(0,1)\) is the mirror image of \((1,0)\) under the
reflection that exchanges \(r_1\) and \(r_2\). For each model and control
value, we draw \(2\times10^4\) samples.

The tilted family is computed by self-normalized importance weighting of the
\(10^6\) reference samples with weights proportional to
\(\exp(\tau r_{\mathbf{a}}(x_0))\), with \(\tau\) given by Eq.~\eqref{eq:tau}.
The expected weighted reward of the solution of Theorem~\ref{thm:allstrength}
is computed by Eq.~\eqref{eq:allstrength_reward} from \(4\times10^6\) samples
of the Gaussian mixture, for which the gains of the tilted family agree with
those above within \(0.01\).
We use the following metrics.
(i) The normalized gain
\(g=(\mathbb{E}_{\pi}[r_{\mathbf{a}}]-\mathbb{E}_{\pi_{\mathrm{ref}}}[r_{\mathbf{a}}])
/\operatorname{std}_{\pi_{\mathrm{ref}}}(r_{\mathbf{a}})\), compared with its
first-order prediction \((\gamma_{\max}/(\kappa\zeta))\bar\gamma=3\bar\gamma\)
(Eq.~\eqref{eq:budget}) and with its value under \(\pi_{\mathbf{a}}^{\tau}\).
(ii) The effective inverse temperature \(\tau_{\mathrm{eff}}\), defined by
\(\mathbb{E}_{\pi_{\mathbf{a}}^{\tau_{\mathrm{eff}}}}[r_{\mathbf{a}}]
=\mathbb{E}_{\pi}[r_{\mathbf{a}}]\) and found by bisection, which is unique by
Proposition~\ref{prop:tilt_properties}(i). We report the ratio
\(\tau_{\mathrm{eff}}/\tau\), which is \(1\) when the model agrees with the tilted
family and below \(1\) when it undershoots. We also report the effective
strength
\(\tau_{\mathrm{eff}}\operatorname{std}_{\pi_{\mathrm{ref}}}(r_{\mathbf{a}})\),
compared with \(3\bar\gamma\).
(iii) The divergence \(\mathrm{KL}(\pi\,\|\,\pi_{\mathrm{ref}})\), compared with
\(\mathrm{KL}(\pi_{\mathbf{a}}^{\tau}\,\|\,\pi_{\mathrm{ref}})\). It is estimated
from ODE log-likelihoods with the exact divergence of the velocity field and the
same sampler, on 5000 samples for per-control models and 2500 for conditional
models.
(iv) The agreement in shape with \(\pi_{\mathbf{a}}^{\tau}\), measured by the
total variation distance between mode occupancies, with samples assigned to the
nearest mean, and by the energy distance.
(v) The effective reward importance, namely the vector \(w\in\mathbb{R}^2\) for
which \(\pi^{w}\propto\pi_{\mathrm{ref}}\exp(w^{\top}\mathbf{r})\) matches the
model's \(\mathbb{E}[r_1]\) and \(\mathbb{E}[r_2]\), found by Newton's method.
We report \(w_1/(|w_1|+|w_2|)\), which equals \(a_1\) for a member of the tilted
family.

\subsection{Configurations}
\label{app:toy_list}

\paragraph{(i) Control and calibration.}
We train per-control models for every combination of
\(\mathbf{a}\in\{(1,0),(0.5,0.5)\}\) and
\(\bar\gamma\in\{0.1,0.2,1/3,0.5,0.75,1\}\), together with one model at
\(\bar\gamma=0\), and a conditional model with the default normalization. For
each, we compare \(g\) with the first-order prediction and with the tilted
family, report \(\tau_{\mathrm{eff}}/\tau\) and the divergence, and compare the
sample densities with those of \(\pi_{\mathbf{a}}^{\tau}\). For the conditional
model, we also check that \(\bar\gamma=0\) recovers \(\pi_{\mathrm{ref}}\) for
every \(\mathbf{a}\).

\paragraph{(ii) Anchor.}
(a) Per-control models at \(\mathbf{a}=(1,0)\) and
\(\bar\gamma\in\{0.2,0.5,1\}\), with \(\kappa=0\) and \(\kappa=1\) at
\(\gamma_{\max}=9\). Without the anchor, the reward should keep increasing
instead of reaching a plateau that depends on \(\bar\gamma\)
(Section~\ref{sec:anchor}).
(b) Per-control models with \(\gamma_{\max}/\kappa=9\) fixed,
\((\kappa,\gamma_{\max})\in\{(0.5,4.5),(1,9),(2,18)\}\), at
\(\mathbf{a}=(1,0)\) and \(\bar\gamma\in\{0.2,0.5\}\). The stationary point
should not depend on \(\kappa\), whereas the characteristic numbers of
iterations are \(30\), \(20\), and \(15\) (Appendix~\ref{app:kappa}).
(c) Conditional models with \(\kappa=0\) and \(\kappa=1\), trained for 200
iterations with snapshots every 10 iterations. We track \(\mathbb{E}[r_1]\) at
\(\mathbf{a}=(1,0)\) for \(\bar\gamma\in\{0,0.2,0.5,1\}\). By
\(\mathbb{E}[r_1]\) and the divergence at \(\bar\gamma=0\), we also measure how
much training at \(\bar\gamma>0\) leaks into \(\bar\gamma=0\) through the shared
parameters.

\paragraph{(iii) Normalization.}
We train conditional models with normalizations (ii) and (iii), otherwise
identical to the conditional model of configuration (i), which uses
normalization (i). Since the setting is symmetric under the reflection that
exchanges \(r_1\) and \(r_2\), the effective reward importance cannot drift at
\(\mathbf{a}=(0.5,0.5)\). We therefore also evaluate the conditional models at
the asymmetric \(\mathbf{a}=(0.75,0.25)\). We compare the effective strength with
\(3\bar\gamma\) and record the effective reward importance.

\paragraph{(iv) Self-normalized loss.}
We retrain the conditional models of (i) and (ii)(c) with the self-normalized
loss of Eq.~\eqref{eq:option2} and keep everything else fixed.

\subsection{Results}
\label{app:toy_results}

All numbers are means over three seeds at the evaluation points above.

\begin{figure}[t]
\centering
\includegraphics[width=0.85\linewidth]{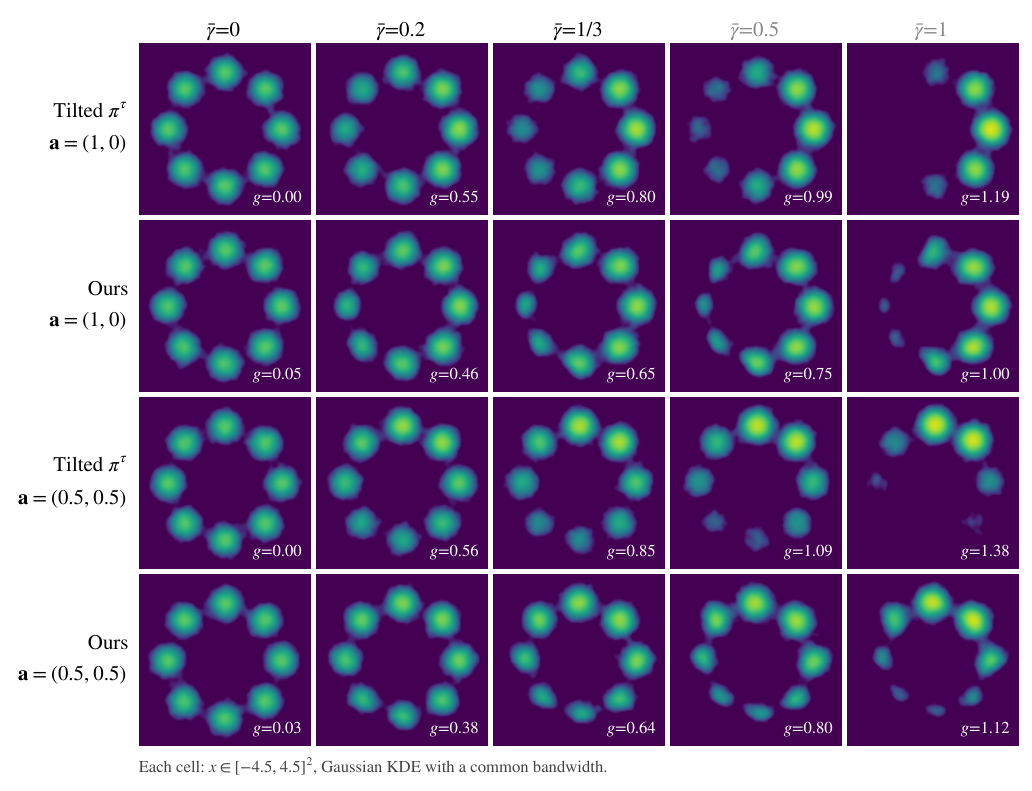}
\caption{Sample densities of the tilted family \(\pi_{\mathbf{a}}^{\tau}\)
and of the single conditional model, seed 0, logarithmic color scale. Gray
column labels mark \(\bar\gamma>1/S\).}
\label{fig:toy_S1}
\end{figure}

\paragraph{(i) Control and calibration.}
Table~\ref{tab:toy_gain} lists the reward gain of the conditional model, the
per-control oracles, the tilted family, and the solution of
Theorem~\ref{thm:allstrength}, and Figure~\ref{fig:toy_S1} shows
the densities of the conditional model. At \(\bar\gamma=0\), the conditional
model stays close to the reference for every \(\mathbf{a}\), with a gain that
is small compared with that at \(\bar\gamma=0.1\). For \(\bar\gamma\le1/S\),
the gain at a given \(\bar\gamma\) differs between the two reward importances
nearly as little as for the tilted family. Thus, \(\bar\gamma\) has nearly the
same meaning for both, although the reference spread of \(r_{\mathbf{a}}\)
differs by a factor of \(2.6\). In this range, the conditional model is close
to the per-control oracles, and both fall slightly short of the tilted family.
Beyond this range, both fall further short, while the reward still increases
monotonically with \(\bar\gamma\). There, both stay closer to the solution of
Theorem~\ref{thm:allstrength} than to the tilted family, and the per-control
oracles follow this solution most closely for the one-hot reward importance.
The largest deviation from it occurs for the mixed reward importance at the two
largest strengths. This suggests that a large part of the shortfall from the
tilted family beyond \(1/S\) is a property of the stationary condition rather
than of incomplete training. The
conditional model also approaches
stationarity about as fast as the per-control models. On average over seeds,
it needs \(1.0\) to \(1.8\) times as many iterations for
\(\tau_{\mathrm{eff}}\) to reach \(90\%\) of its value at the evaluation point
(Appendix~\ref{app:kappa}).

\begin{table}[t]
\centering
\caption{Reward gain \(g\) and \(\tau_{\mathrm{eff}}/\tau\) in the toy
experiments. ``Single'' is the conditional model (iteration 200),
``single, SN'' is the same model trained with the self-normalized loss of
Eq.~\eqref{eq:option2} (iteration 200), and ``per-control'' denotes the
per-control oracles (iteration 120). ``Theorem~\ref{thm:allstrength}'' is
the gain of Eq.~\eqref{eq:allstrength_reward}. The first-order prediction is
\(3\bar\gamma\).}
\label{tab:toy_gain}
\small
\begin{tabular}{llccccccc}
\hline
& & \multicolumn{7}{c}{\(\bar\gamma\)} \\
\(\mathbf{a}\) & & \(0\) & \(0.1\) & \(0.2\) & \(1/3\) & \(0.5\) & \(0.75\) & \(1\) \\
\hline
\((1,0)\) & \(g\), tilted & \(0\) & \(0.29\) & \(0.55\) & \(0.80\) & \(0.99\) & \(1.13\) & \(1.19\) \\
& \(g\), Theorem~\ref{thm:allstrength} & \(0\) & \(0.29\) & \(0.51\) & \(0.71\) & \(0.86\) & \(0.98\) & \(1.05\) \\
& \(g\), per-control & \(-0.01\) & \(0.28\) & \(0.50\) & \(0.69\) & \(0.82\) & \(0.94\) & \(1.01\) \\
& \(g\), single & \(0.03\) & \(0.24\) & \(0.46\) & \(0.67\) & \(0.79\) & \(0.92\) & \(1.04\) \\
& \(\tau_{\mathrm{eff}}/\tau\), single & -- & \(0.83\) & \(0.82\) & \(0.77\) & \(0.65\) & \(0.56\) & \(0.56\) \\
& \(g\), single, SN & \(0.01\) & \(0.20\) & \(0.37\) & \(0.53\) & \(0.64\) & \(0.75\) & \(0.85\) \\
& \(\tau_{\mathrm{eff}}/\tau\), single, SN & -- & \(0.68\) & \(0.64\) & \(0.58\) & \(0.48\) & \(0.40\) & \(0.37\) \\
\hline
\((0.5,0.5)\) & \(g\), tilted & \(0\) & \(0.29\) & \(0.56\) & \(0.85\) & \(1.09\) & \(1.28\) & \(1.38\) \\
& \(g\), Theorem~\ref{thm:allstrength} & \(0\) & \(0.29\) & \(0.53\) & \(0.77\) & \(0.95\) & \(1.11\) & \(1.20\) \\
& \(g\), per-control & \(0.00\) & \(0.27\) & \(0.53\) & \(0.74\) & \(0.92\)\(^{*}\) & \(1.04\) & \(1.06\) \\
& \(g\), single & \(0.04\) & \(0.22\) & \(0.40\) & \(0.68\) & \(0.81\) & \(1.00\) & \(1.11\) \\
& \(\tau_{\mathrm{eff}}/\tau\), single & -- & \(0.75\) & \(0.69\) & \(0.75\) & \(0.63\) & \(0.58\) & \(0.52\) \\
& \(g\), single, SN & \(0.03\) & \(0.21\) & \(0.36\) & \(0.56\) & \(0.68\) & \(0.81\) & \(0.88\) \\
& \(\tau_{\mathrm{eff}}/\tau\), single, SN & -- & \(0.69\) & \(0.62\) & \(0.59\) & \(0.50\) & \(0.42\) & \(0.35\) \\
\hline
\multicolumn{9}{l}{\footnotesize \(^{*}\)Mean over two seeds. The third seed did not reach the evaluation point.}
\end{tabular}
\end{table}

\begin{figure}[t]
\centering
\includegraphics[width=0.85\linewidth]{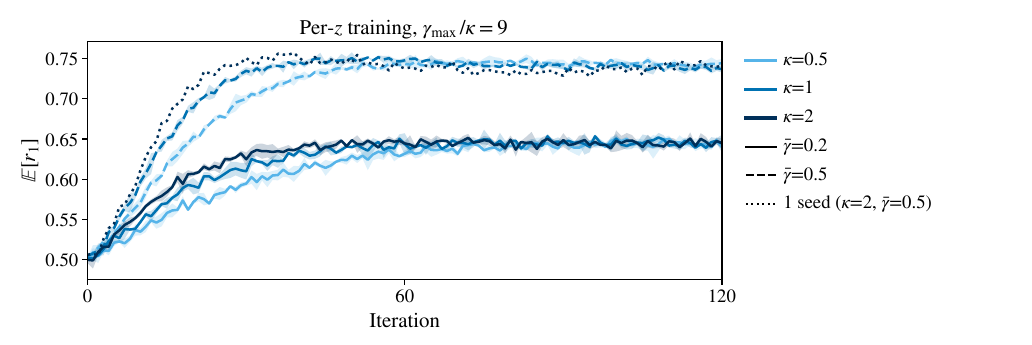}
\caption{\(\mathbb{E}[r_1]\) of per-control models at \(\mathbf{a}=(1,0)\) with
\(\gamma_{\max}/\kappa=9\) fixed. The plateau is independent of \(\kappa\),
and only the speed changes. The dotted line is a single seed.}
\label{fig:toy_S3}
\end{figure}

\paragraph{(ii) Anchor.}
With \(\kappa=1\), the reward of the conditional model at
\(\mathbf{a}=(1,0)\) settles by iteration \(100\) at a level that grows with
\(\bar\gamma\) and stays below that of the tilted family, and \(\bar\gamma=0\)
stays at the reference. With \(\kappa=0\), the reward keeps increasing for
every \(\bar\gamma\), also at \(\bar\gamma=0\), and the divergence from the
reference is many times larger. This leak into \(\bar\gamma=0\) occurs through
the parameters shared with the other control values, although the groups with
\(\bar\gamma=0\) receive no reward signal. Figure~\ref{fig:toy_S3} shows the
per-control models with \(\gamma_{\max}/\kappa=9\) fixed. The plateau does not
depend on \(\kappa\), whereas the number of iterations to reach it scales
roughly like the characteristic number of iterations
(Appendix~\ref{app:kappa}).

\begin{figure}[t]
\centering
\includegraphics[width=0.85\linewidth]{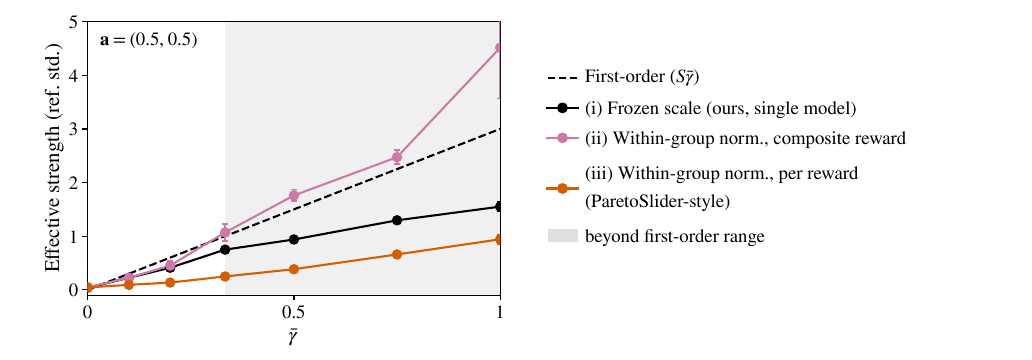}
\caption{Effective strength at \(\mathbf{a}=(0.5,0.5)\) for the three
normalizations (conditional models, iteration 200).}
\label{fig:toy_S2}
\end{figure}

\paragraph{(iii) Normalization.}
Table~\ref{tab:toy_norm} and Figure~\ref{fig:toy_S2} compare the three
normalizations in conditional models. With the frozen scale (i), the effective
strength is below \(3\bar\gamma\) at every \(\bar\gamma\), grows sublinearly,
and is nearly the same for the two reward importances. With within-group
normalization of the weighted reward (ii), it is close to \(3\bar\gamma\) up to
\(1/S\) and grows faster than linearly beyond, because the within-group spread
of \(r_{\mathbf{a}}\) shrinks as the policy specializes. For
\(\mathbf{a}=(1,0)\), (ii) and (iii) coincide, and their difference in
Table~\ref{tab:toy_norm} reflects separate training runs. For
\(\mathbf{a}=(0.5,0.5)\), (iii) divides each reward by its own spread, which
is much larger than the spread of the negatively correlated weighted reward.
The strength is accordingly reduced. Under (iii), the meaning of
\(\bar\gamma\) therefore depends on the correlation between the rewards. The
asymmetric \(\mathbf{a}=(0.75,0.25)\) shows the shift of the effective reward
importance. It stays near its target under (i), but moves toward the reward
that is improved more under (iii).

\paragraph{(iv) Self-normalized loss.}
The text-to-image and video-to-audio models use the self-normalized loss of
Eq.~\eqref{eq:option2} with the lower bound, which the pointwise analysis
covers only at a fixed point (\cref{prop:exact}, Appendix~\ref{app:option2_disc}). We train the conditional model
with this loss (\(\xi=10^{-3}\), \(\bar\gamma_{\min}=0.1\)) and keep everything
else fixed. At \(\bar\gamma=0\), the model stays at the reference. For
\(\bar\gamma\le1/S\), \(\bar\gamma\) has nearly the same meaning for both
reward importances, and \(g\) increases monotonically with \(\bar\gamma\)
(Table~\ref{tab:toy_gain}). With \(\kappa=0\), training again leaks into
\(\bar\gamma=0\). The model falls further short of the tilted family than with
the unnormalized loss, and the shortfall grows with \(\bar\gamma\). It also
stays below the solution of Theorem~\ref{thm:allstrength}, which assumes the
unnormalized loss. Two effects of Appendix~\ref{app:option2_disc} can contribute, the
reweighting at the fixed point and a deviation of the path that grows with
\(\gamma\). With a two-dimensional residual, the weight varies strongly within
a posterior. In the large-scale experiments, the
empirical choice of \(S\) absorbs this shortfall.

\begin{table}[t]
\centering
\caption{Effective strength
\(\tau_{\mathrm{eff}}\operatorname{std}_{\pi_{\mathrm{ref}}}(r_{\mathbf{a}})\)
(first-order prediction \(3\bar\gamma\)) and effective reward importance
\(w_1/(|w_1|+|w_2|)\) at \(\mathbf{a}=(0.75,0.25)\) (target \(0.75\)) of
conditional models with the three normalizations, at iteration 200.}
\label{tab:toy_norm}
\footnotesize
\setlength{\tabcolsep}{3.5pt}
\begin{tabular}{lccccccccc}
\hline
& \multicolumn{3}{c}{strength, \(\mathbf{a}=(1,0)\)}
& \multicolumn{3}{c}{strength, \(\mathbf{a}=(0.5,0.5)\)}
& \multicolumn{3}{c}{reward importance} \\
\(\bar\gamma\) & \(1/3\) & \(0.5\) & \(1\) & \(1/3\) & \(0.5\) & \(1\) & \(1/3\) & \(0.5\) & \(1\) \\
\hline
First-order & \(1\) & \(1.5\) & \(3\) & \(1\) & \(1.5\) & \(3\) & \(0.75\) & \(0.75\) & \(0.75\) \\
(i) Frozen & \(0.77\) & \(0.97\) & \(1.69\) & \(0.75\) & \(0.94\) & \(1.55\) & \(0.758\) & \(0.774\) & \(0.778\) \\
(ii) Group, weighted & \(1.24\) & \(2.15\) & \(5.63\) & \(1.07\) & \(1.76\) & \(4.51\) & \(0.778\) & \(0.743\) & \(0.758\) \\
(iii) Group, per rew. & \(1.17\) & \(2.04\) & \(5.82\) & \(0.25\) & \(0.38\) & \(0.94\) & \(0.815\) & \(0.867\) & \(0.851\) \\
\hline
\end{tabular}
\end{table}

\clearpage
\section{Proofs and Derivations}
\label{app:proofs}

\subsection{Posterior Form of the Reward-Induced Guidance Direction}
\label{app:posterior}

Fix a control variable \(z=(\mathbf{a},\bar\gamma)\), and let
\(\gamma=\gamma_{\max}\bar\gamma\) throughout the appendix. Let
\(\pi_{\mathrm{old}}^z(x_0\mid c)\) be the clean-image distribution induced by
the old policy \(v^{\mathrm{old}}(\cdot;z)\). For a reward
\(r(x_0,c)\in[0,1]\), define
\begin{align}
\mu^z
=
\mathbb{E}_{\pi_{\mathrm{old}}^z}
[
r(x_0,c)
].
\end{align}
The positive distribution under \(z\) is
\begin{align}
\pi^{+,z}(x_0\mid c)
=
\frac{r(x_0,c)}{\mu^z}
\pi_{\mathrm{old}}^z(x_0\mid c).
\end{align}

The DiffusionNFT coefficient is
\begin{align}
\rho_r^z(x_t)
=
\frac{
\pi_t^{+,z}(x_t\mid c)
}{
\pi_t^{\mathrm{old},z}(x_t\mid c)
}
\mu^z.
\end{align}
Using Bayes' rule,
\begin{align}
\pi_t^{+,z}(x_t\mid c)
&=
\int
\pi_{t|0}(x_t\mid x_0)
\pi^{+,z}(x_0\mid c)
dx_0 \\
&=
\frac{1}{\mu^z}
\int
r(x_0,c)
\pi_{t|0}(x_t\mid x_0)
\pi_{\mathrm{old}}^z(x_0\mid c)
dx_0.
\end{align}
Therefore,
\begin{align}
\rho_r^z(x_t)
&=
\mathbb{E}_{\pi_{\mathrm{old}}^z}
[
r(x_0,c)
\mid x_t,c,z
].
\end{align}

Since the optimal velocity field for a clean-data distribution \(q\) is
\begin{align}
v^q(x_t,c,t)
=
\phi_t x_t
+
\psi_t
\mathbb{E}_{q}
[
x_0\mid x_t,c
],
\end{align}
the reward-induced guidance direction under \(z\) is
\begin{align}
\Delta_r^z
&=
\rho_r^z(x_t)
[
v^{+,z}-v^{\mathrm{old},z}
] \\
&=
\psi_t
\rho_r^z(x_t)
\left(
\mathbb{E}_{\pi^{+,z}}[x_0\mid x_t,c,z]
-
\mathbb{E}_{\pi_{\mathrm{old}}^z}[x_0\mid x_t,c,z]
\right).
\end{align}
Moreover,
\begin{align}
\rho_r^z(x_t)
\mathbb{E}_{\pi^{+,z}}
[
x_0\mid x_t,c,z
]
=
\mathbb{E}_{\pi_{\mathrm{old}}^z}
[
r(x_0,c)x_0
\mid x_t,c,z
].
\end{align}
Thus,
\begin{align}
\Delta_r^z(x_t,c,t)
&=
\psi_t
\left(
\mathbb{E}_{\pi_{\mathrm{old}}^z}
[
r x_0
\mid x_t,c,z
]
-
\mathbb{E}_{\pi_{\mathrm{old}}^z}
[
r
\mid x_t,c,z
]
\mathbb{E}_{\pi_{\mathrm{old}}^z}
[
x_0
\mid x_t,c,z
]
\right) \\
&=
\psi_t
\mathbb{E}_{\pi_{\mathrm{old}}^z}
\left[
\left(
r(x_0,c)-\rho_r^z(x_t)
\right)
x_0
\mid x_t,c,z
\right].
\end{align}

Therefore,
\begin{align}
\boxed{
\Delta_r^z(x_t,c,t)
=
\psi_t
\mathbb{E}_{\pi_{\mathrm{old}}^z}
\left[
\left(
r(x_0,c)-\rho_r^z(x_t)
\right)
x_0
\mid x_t,c,z
\right]
}.
\label{eq:delta_cov}
\end{align}
Equivalently,
\(\Delta_r^z=\psi_t\operatorname{Cov}_{\pi_{\mathrm{old}}^z}(r,x_0\mid x_t,c,z)\),
the posterior covariance between the reward and the clean image, scaled by
\(\psi_t\).

\subsection{Gradient Form of the Guidance Direction}
\label{app:tweedie}

Fix \(z\), \(c\), and \(t\) with \(\alpha_t>0\), and write
\(\pi=\pi_{\mathrm{old}}^z(\cdot\mid c)\). The posterior is
\(p(x_0\mid x_t)
=\pi(x_0)\,\mathcal{N}(x_t;\alpha_t x_0,\sigma_t^2 I)/\pi_t(x_t)\), and
\begin{align}
\nabla_{x_t}\log\mathcal{N}(x_t;\alpha_t x_0,\sigma_t^2 I)
=
-\frac{x_t-\alpha_t x_0}{\sigma_t^2}.
\end{align}
Differentiating \(\rho_r^z(x_t)=\int r(x_0,c)\,p(x_0\mid x_t)\,dx_0\) gives
\begin{align}
\nabla_{x_t}\rho_r^z(x_t)
&=
\mathbb{E}
\left[
r\,\nabla_{x_t}\log p(x_0\mid x_t)
\mid x_t
\right]
\nonumber\\
&=
\operatorname{Cov}
\left(
r,\,
-\frac{x_t-\alpha_t x_0}{\sigma_t^2}
\,\middle|\,
x_t
\right)
\nonumber\\
&=
\frac{\alpha_t}{\sigma_t^2}
\operatorname{Cov}
\left(
r,\,x_0
\mid x_t
\right),
\end{align}
where the second equality uses two facts. First, the score of the posterior has
zero mean, \(\mathbb{E}[\nabla_{x_t}\log p(x_0\mid x_t)\mid x_t]=0\). Second,
this score differs from the Gaussian score above only by the term
\(\nabla_{x_t}\log\pi_t(x_t)\), which is constant given \(x_t\). Combining this
result with Eq.~\eqref{eq:delta_cov} yields
\(\Delta_r^z=(\psi_t\sigma_t^2/\alpha_t)\nabla_{x_t}\rho_r^z(x_t)\).

\subsection{Optimal Solution of the \texorpdfstring{\(\gamma\)}{gamma}-Reparameterized Loss}
\label{app:gamma_opt}

Fix \(z=(\mathbf{a},\bar\gamma)\). Define
\begin{align}
\delta_\theta^z
&=
v_\theta(x_t,c,t;z)
-
v^{\mathrm{old}}(x_t,c,t;z), \\
\delta^z
&=
v
-
v^{\mathrm{old}}(x_t,c,t;z).
\end{align}
For a reward \(r\), the controlled reparameterized objective is
\begin{align}
\mathcal{L}_\gamma^z
=
\mathbb{E}_{x_0\sim\pi_{\mathrm{old}}^z}
\left[
r
\|\delta_\theta^z-\gamma\delta^z\|_2^2
+
(1-r)
\|\delta_\theta^z+\gamma\delta^z\|_2^2
\right].
\end{align}

Fixing \(x_t,c,t,z\), the inner objective expands to
\begin{align}
\|\delta_\theta^z\|_2^2
-
2\gamma
\left\langle
\delta_\theta^z,
\mathbb{E}_{\pi_{\mathrm{old}}^z}
[
(2r-1)\delta^z
\mid x_t,c,z
]
\right\rangle
+
\gamma^2
\mathbb{E}_{\pi_{\mathrm{old}}^z}
[
\|\delta^z\|_2^2
\mid x_t,c,z
].
\label{eq:expansion}
\end{align}
The pointwise minimizer is
\begin{align}
\delta_{\theta}^{z,*}
=
\gamma
\mathbb{E}_{\pi_{\mathrm{old}}^z}
[
(2r-1)\delta^z
\mid x_t,c,z
].
\label{eq:general_min}
\end{align}
Because
\begin{align}
v^{\mathrm{old}}(x_t,c,t;z)
=
\mathbb{E}_{\pi_{\mathrm{old}}^z}
[
v
\mid x_t,c,z
],
\label{eq:forward_consistency}
\end{align}
we have
\begin{align}
\mathbb{E}_{\pi_{\mathrm{old}}^z}
[
\delta^z
\mid x_t,c,z
]
=
0.
\end{align}
Therefore,
\begin{align}
\mathbb{E}_{\pi_{\mathrm{old}}^z}
[
(2r-1)\delta^z
\mid x_t,c,z
]
=
2
\mathbb{E}_{\pi_{\mathrm{old}}^z}
[
r\delta^z
\mid x_t,c,z
]
=
2\Delta_r^z.
\end{align}
Hence,
\begin{align}
\delta_{\theta}^{z,*}
=
2\gamma\Delta_r^z,
\end{align}
or equivalently,
\begin{align}
\boxed{
v_{\theta^*}(x_t,c,t;z)
=
v^{\mathrm{old}}(x_t,c,t;z)
+
2\gamma\Delta_r^z(x_t,c,t)
}.
\end{align}

When \(\gamma=0\), the minimizer is
\begin{align}
v_{\theta^*}(x_t,c,t;z)
=
v^{\mathrm{old}}(x_t,c,t;z),
\end{align}
which corresponds to no reward specialization within the iteration.

For later use, note that Eq.~\eqref{eq:expansion} can be written as
\begin{align}
\left\|
\delta_\theta^z
-
2\gamma\Delta_r^z
\right\|_2^2
+
\mathrm{const.},
\label{eq:nft_square}
\end{align}
where the constant does not depend on \(\theta\).

\subsection{Bias under Imperfect Forward Consistency}
\label{app:forward}

Suppose that Eq.~\eqref{eq:forward_consistency} does not hold exactly, and let
\(v^{\pi}(x_t,c,t;z):=\mathbb{E}_{\pi_{\mathrm{old}}^z}[v\mid x_t,c,z]\) and
\(e^z:=v^{\pi}-v^{\mathrm{old}}\). Eq.~\eqref{eq:general_min} does not rely on
Eq.~\eqref{eq:forward_consistency}. Decomposing
\(\delta^z=(v-v^{\pi})+e^z\),
\begin{align}
\mathbb{E}
[
(2r-1)\delta^z
\mid x_t
]
&=
\mathbb{E}
[
(2r-1)(v-v^{\pi})
\mid x_t
]
+
\left(
2\rho_r^z(x_t)-1
\right)
e^z.
\end{align}
Since \(\mathbb{E}[v-v^{\pi}\mid x_t]=0\) and
\(v-v^{\pi}=\psi_t(x_0-\mathbb{E}[x_0\mid x_t])\) by Eq.~\eqref{eq:v_affine},
the first term equals
\(2\psi_t\operatorname{Cov}(r,x_0\mid x_t)=2\Delta_r^z\). Therefore,
\begin{align}
\delta_\theta^{z,*}
=
2\gamma\Delta_r^z
+
\gamma
\left(
2\rho_r^z(x_t)-1
\right)
e^z.
\end{align}

\subsection{Proof of \texorpdfstring{Proposition~\ref{prop:normalization}}{the Proposition on Normalization}}
\label{app:normalization}

Fix \(z\) and \(c\). Under the assumptions of the proposition,
\begin{align}
\tilde r_{\mathbf{a}}
=
\frac{1}{2}
+
\frac{r_{\mathbf{a}}-\mu_{\mathbf{a}}^z(c)}{2Z_c(\mathbf{a})}.
\end{align}
Since \(\mu_{\mathbf{a}}^z(c)\) and \(Z_c(\mathbf{a})\) depend only on \(c\) and
\(z\), and in particular not on the policy being trained,
they are constants inside the conditional expectation given \(x_t\). Hence
\begin{align}
\rho_{\tilde r_{\mathbf{a}}}^z(x_t)
=
\mathbb{E}_{\pi_{\mathrm{old}}^z}
[
\tilde r_{\mathbf{a}}
\mid x_t,c,z
]
=
\frac{1}{2}
+
\frac{\rho_{\mathbf{a}}^z(x_t)-\mu_{\mathbf{a}}^z(c)}{2Z_c(\mathbf{a})},
\end{align}
and
\begin{align}
\tilde r_{\mathbf{a}}
-
\rho_{\tilde r_{\mathbf{a}}}^z(x_t)
=
\frac{r_{\mathbf{a}}-\rho_{\mathbf{a}}^z(x_t)}{2Z_c(\mathbf{a})}.
\end{align}
Substituting into Eq.~\eqref{eq:delta_cov} and using the linear decomposition
of \(\Delta_{\mathbf{a}}^z\),
\begin{align}
\Delta_{\tilde r_{\mathbf{a}}}^z
=
\frac{1}{2Z_c(\mathbf{a})}
\Delta_{\mathbf{a}}^z
=
\frac{1}{2Z_c(\mathbf{a})}
\sum_{i=1}^{K}
a_i\Delta_i^z.
\end{align}
Since \(\tilde r_{\mathbf{a}}\in[0,1]\), the derivation in
Appendix~\ref{app:gamma_opt} applies with \(r=\tilde r_{\mathbf{a}}\), which
gives
\begin{align}
v_{\theta^*}
=
v^{\mathrm{old}}
+
2\gamma\Delta_{\tilde r_{\mathbf{a}}}^z
=
v^{\mathrm{old}}
+
\frac{\gamma}{Z_c(\mathbf{a})}
\sum_{i=1}^{K}
a_i\Delta_i^z.
\end{align}
Finally, taking the expectation of \(\rho_{\tilde r_{\mathbf{a}}}^z(x_t)\) over
\(x_t\) gives
\(\mathbb{E}[\rho_{\tilde r_{\mathbf{a}}}^z(x_t)]=1/2\), which is used in
Appendix~\ref{app:forward_disc}.

\subsection{Proof of \texorpdfstring{Proposition~\ref{prop:stationary}}{the Proposition on the Stationary Policy}}
\label{app:anchor}

Fix \(z\), \(x_t\), \(c\), and \(t\). Write \(\tilde\Delta=\tilde\Delta^z\).
By Proposition~\ref{prop:invariance} (proved in
Appendix~\ref{app:weighting}), the positive weight \(\omega(\bar\gamma)\) does not
change the pointwise minimizer. Hence, it suffices to minimize \(J^z\). By
Eq.~\eqref{eq:nft_square} with \(r=\tilde r_{\mathbf{a}}\), and using
\(v_\theta=v^{\mathrm{old}}+\delta_\theta^z\), the inner objective of
\(J^z\) is, up to a constant,
\begin{align}
\left\|
\delta_\theta^z
-
2\gamma\tilde\Delta
\right\|_2^2
+
\kappa
\left\|
v^{\mathrm{old}}
+
\delta_\theta^z
-
v^{\mathrm{ref}}
\right\|_2^2.
\end{align}
Setting the gradient with respect to \(\delta_\theta^z\) to zero yields
\begin{align}
(1+\kappa)\delta_\theta^{z,*}
=
2\gamma\tilde\Delta
-
\kappa
\left(
v^{\mathrm{old}}-v^{\mathrm{ref}}
\right),
\end{align}
and hence
\begin{align}
v_{\theta^*}
=
v^{\mathrm{old}}
+
\delta_\theta^{z,*}
=
\frac{
v^{\mathrm{old}}
+
2\gamma\tilde\Delta
+
\kappa v^{\mathrm{ref}}
}{
1+\kappa
},
\end{align}
which proves Eq.~\eqref{eq:anchored_opt}.

For the stationary policy, at a fixed point of the EMA update we
have \(\theta_{\mathrm{old}}=\theta\), and hence
\(v^{\mathrm{old}}=v_{\theta^*}=v^{\infty}\). Substituting into the above
expression,
\begin{align}
(1+\kappa)v^{\infty}
=
v^{\infty}
+
2\gamma\tilde\Delta^{z,\infty}
+
\kappa v^{\mathrm{ref}}
\quad
\Longrightarrow
\quad
v^{\infty}
=
v^{\mathrm{ref}}
+
\frac{2\gamma}{\kappa}
\tilde\Delta^{z,\infty}.
\end{align}
Under the conditions of Proposition~\ref{prop:normalization},
\(2\gamma\tilde\Delta^{z,\infty}
=(\gamma/Z_c(\mathbf{a}))\sum_i a_i\Delta_i^{z,\infty}\).
Finally, at \(\bar\gamma=0\), the hard-update iteration reads
\(v^{(k+1)}=(v^{(k)}+\kappa v^{\mathrm{ref}})/(1+\kappa)\), i.e.,
\(v^{(k+1)}-v^{\mathrm{ref}}=(v^{(k)}-v^{\mathrm{ref}})/(1+\kappa)\).

\subsection{Proof of \texorpdfstring{Proposition~\ref{prop:invariance}}{the Invariance Proposition} and Partial Weighting}
\label{app:weighting}

Under unlimited model capacity, the conditional model can represent
\(v_\theta(\cdot;z)\) independently for each \(z\). Therefore,
\begin{align}
\min_\theta
\mathbb{E}_{z\sim p(z)}
\left[
\omega(z)J^z(\theta)
\right]
\end{align}
decouples into the minimization of \(\omega(z)J^z\) for each \(z\). Since
\(\omega(z)>0\) is a constant for a fixed \(z\), the minimizer of
\(\omega(z)J^z\) coincides with that of \(J^z\) for \(p(z)\)-almost every \(z\).

Suppose instead that only the NFT terms are weighted by \(\omega=\omega(z)\).
The inner objective becomes, up to a constant,
\begin{align}
\omega
\left\|
\delta_\theta^z
-
2\gamma\tilde\Delta
\right\|_2^2
+
\kappa
\left\|
v^{\mathrm{old}}
+
\delta_\theta^z
-
v^{\mathrm{ref}}
\right\|_2^2,
\end{align}
whose minimizer is
\begin{align}
v_{\theta^*}
=
\frac{
\omega v^{\mathrm{old}}
+
2\omega\gamma\tilde\Delta
+
\kappa v^{\mathrm{ref}}
}{
\omega+\kappa
}.
\end{align}
At a fixed point \(v^{\mathrm{old}}=v_{\theta^*}=v^{\infty}\), this gives
\begin{align}
v^{\infty}
=
v^{\mathrm{ref}}
+
\frac{2\gamma\omega(z)}{\kappa}
\tilde\Delta^{z,\infty}.
\end{align}
For \(\omega(z)=\gamma^{-2}\), the coefficient becomes \(2/(\gamma\kappa)\).
Hence, a larger \(\gamma\) would lead to weaker specialization.

\subsection{Relation of the Self-Normalized Loss to the Original Adaptive Weighting}
\label{app:option2}

For any velocity \(v'\), define its \(x_0\) prediction by
\(x_0'=(v'-\phi_t x_t)/\psi_t\). By Eq.~\eqref{eq:v_affine},
\(x_0'-x_0=(v'-v)/\psi_t\). For the implicit policies with \(\beta=1/\gamma\),
\begin{align}
v_\theta^+-v
&=
\beta\left(\delta_\theta^z-\gamma\delta^z\right)
=
\frac{\delta_\theta^z-\gamma\delta^z}{\gamma},
\\
v_\theta^--v
&=
-\beta\left(\delta_\theta^z+\gamma\delta^z\right)
=
-\frac{\delta_\theta^z+\gamma\delta^z}{\gamma}.
\end{align}
Hence the \(x_0\) residuals of the implicit positive and negative policies are
\(e_+/\gamma\) and \(-e_-/\gamma\), respectively. The adaptive loss of the
original DiffusionNFT on the positive branch is
\begin{align}
\frac{
\|x_0^+-x_0\|_2^2
}{
\operatorname{sg}(\operatorname{mean}|x_0^+-x_0|)
}
=
\frac{1}{\gamma}
\frac{
\|e_+\|_2^2
}{
\operatorname{sg}(\operatorname{mean}|e_+|)
},
\end{align}
and similarly for the negative branch. Thus, with \(\xi=0\), the NFT part of
\(\ell^{\mathrm{SN}}\) equals \(\gamma\) times the original adaptive loss. For
the rectified flow schedule \(\alpha_t=1-t\), \(\sigma_t=t\), we have
\(\phi_t=1/t\) and \(\psi_t=-1/t\), and thus \(x_0'=x_t-tv'\), which recovers
the original form.

Finally, for any scalar \(u>0\),
\(\|ue\|_2^2/\operatorname{mean}|ue|=u\,\|e\|_2^2/\operatorname{mean}|e|\).
Hence, the self-normalized loss is homogeneous of degree one in the residual.
Its gradient
with respect to the network output, \(2e/(\psi_t\,n)\) for each branch, is
homogeneous of degree zero. Since the residuals are \(O(\gamma)\), the loss scale
is \(O(\gamma)\) while the output gradient is \(O(1)\) across \(\gamma\).

\subsection{Proof of \texorpdfstring{Theorem~\ref{prop:tilt}}{the Theorem}}
\label{app:tilt}

Fix \(c\), \(\mathbf{a}\), and \(t\), and omit \(c\) from the notation. Write
\(r=r_{\mathbf{a}}\) and, for \(u\ge 0\), let \(\mathbb{E}_u\),
\(\operatorname{Cov}_u\) denote posterior expectations and covariances under
\(\pi_{\mathbf{a}}^{u}\) given \(x_t\).

\paragraph{Tilted posterior.}
Since the forward kernel \(\pi_{t|0}(x_t\mid x_0)\) does not depend on the
clean-image distribution,
\begin{align}
p^{u}(x_0\mid x_t)
\propto
\pi_{\mathbf{a}}^{u}(x_0)\,\pi_{t|0}(x_t\mid x_0)
\propto
p_{\mathrm{ref}}(x_0\mid x_t)\,e^{u\,r(x_0)}.
\end{align}
Hence the posterior family \(\{p^u(\cdot\mid x_t)\}_{u}\) is an exponential
family with sufficient statistic \(r\), and for any integrable \(f(x_0)\),
\begin{align}
\frac{d}{du}\mathbb{E}_u[f\mid x_t]
=
\operatorname{Cov}_u(r,f\mid x_t)
=
\mathbb{E}_u\left[(r-\rho_u)f\mid x_t\right].
\label{eq:expfam_derivative}
\end{align}

\paragraph{Integral representation.}
Applying Eq.~\eqref{eq:expfam_derivative} to \(f=x_0\) gives
\(m_\tau-m_0=\int_0^\tau\operatorname{Cov}_u(r,x_0\mid x_t)\,du\). Since
\(v^{\pi}=\phi_t x_t+\psi_t\,\mathbb{E}_{\pi}[x_0\mid x_t]\) and
\(v^{\mathrm{ref}}=v^{\pi_{\mathrm{ref}}}\),
\begin{align}
v^{\pi_{\mathbf{a}}^{\tau}}
-
v^{\mathrm{ref}}
=
\psi_t
\int_0^\tau
\operatorname{Cov}_u(r,x_0\mid x_t)\,du.
\label{eq:integral_rep}
\end{align}

\paragraph{Derivative of the covariance.}
Differentiating
\(\operatorname{Cov}_u(r,x_0\mid x_t)=\mathbb{E}_u[(r-\rho_u)(x_0-m_u)\mid x_t]\)
and using Eq.~\eqref{eq:expfam_derivative},
\begin{align}
\frac{d}{du}\operatorname{Cov}_u(r,x_0\mid x_t)
&=
\mathbb{E}_u\left[(r-\rho_u)^2(x_0-m_u)\mid x_t\right]
\nonumber\\
&\quad
-
\rho_u'\,\mathbb{E}_u[x_0-m_u\mid x_t]
-
\mathbb{E}_u[r-\rho_u\mid x_t]\,m_u'
\nonumber\\
&=
\mathcal{K}_u(x_t),
\end{align}
since the last two terms vanish.

\paragraph{Residual bound.}
By Eq.~\eqref{eq:integral_rep},
\begin{align}
R_\tau
&:=
v^{\pi_{\mathbf{a}}^{\tau}}
-
v^{\mathrm{ref}}
-
\tau\psi_t\operatorname{Cov}_\tau(r,x_0\mid x_t)
\nonumber\\
&=
\psi_t
\int_0^\tau
\left(
\operatorname{Cov}_u-\operatorname{Cov}_\tau
\right)
du
\nonumber\\
&=
-\psi_t
\int_0^\tau
\int_u^\tau
\mathcal{K}_s\,ds\,du,
\end{align}
and therefore
\(\|R_\tau\|\le|\psi_t|\sup_{s\in[0,\tau]}\|\mathcal{K}_s\|
\int_0^\tau(\tau-u)\,du
=\frac{|\psi_t|\tau^2}{2}\sup_{s\in[0,\tau]}\|\mathcal{K}_s\|\).

\paragraph{Stationarity condition.}
Under the conditions of Proposition~\ref{prop:normalization},
\(\tilde\Delta^{z,\infty}=\Delta_{\mathbf{a}}^{z,\infty}/(2Z_c(\mathbf{a}))\) and, by
Eq.~\eqref{eq:delta_cov},
\(\Delta_{\mathbf{a}}^{z,\infty}
=\psi_t\operatorname{Cov}_{\pi^{\infty}}(r_{\mathbf{a}},x_0\mid x_t,c)\).
Substituting into Eq.~\eqref{eq:stationary} gives
Eq.~\eqref{eq:stationary_tau} with \(\tau=\gamma/(\kappa Z_c(\mathbf{a}))\). If
\(\pi^{\infty}=\pi_{\mathbf{a}}^{\tau}\) and forward consistency holds, then
\(v^{\infty}=v^{\pi_{\mathbf{a}}^{\tau}}\), and the difference between the two
sides of Eq.~\eqref{eq:stationary_tau} equals \(R_\tau\).

\paragraph{Gibbs variational principle.}
For any \(\pi\) absolutely continuous with respect to \(\pi_{\mathrm{ref}}\),
\begin{align}
\mathbb{E}_{\pi}[r]
-
\frac{1}{\tau}\mathrm{KL}(\pi\,\|\,\pi_{\mathrm{ref}})
=
\frac{1}{\tau}\log\mathbb{E}_{\pi_{\mathrm{ref}}}\left[e^{\tau r}\right]
-
\frac{1}{\tau}\mathrm{KL}(\pi\,\|\,\pi_{\mathbf{a}}^{\tau}),
\end{align}
which is uniquely maximized at \(\pi=\pi_{\mathbf{a}}^{\tau}\). This proves
Eq.~\eqref{eq:klrl}.

\paragraph{Linear-Gaussian case.}
If \((r,x_0)\) is jointly Gaussian under \(p_{\mathrm{ref}}(\cdot\mid x_t)\),
multiplying its density by \(e^{u r}\), the exponential of a linear function,
shifts the mean and leaves the covariance unchanged. The tilted posterior is
therefore Gaussian, its third central moments vanish, and
\(\mathcal{K}_u\equiv 0\). Hence \(R_\tau=0\).

\subsection{Proof of \texorpdfstring{Proposition~\ref{prop:tilt_properties}}{the Proposition on the Tilted Family}}
\label{app:tilt_properties}

Let \(A(\tau)=\log\mathbb{E}_{\pi_{\mathrm{ref}}}[e^{\tau r_{\mathbf{a}}}]\).
As for any exponential family, \(A'(\tau)=\mathbb{E}_{\pi_{\mathbf{a}}^{\tau}}[r_{\mathbf{a}}]\)
and \(A''(\tau)=\operatorname{Var}_{\pi_{\mathbf{a}}^{\tau}}(r_{\mathbf{a}})\ge 0\),
which gives the first part of (i). Moreover,
\(\mathrm{KL}(\pi_{\mathbf{a}}^{\tau}\,\|\,\pi_{\mathrm{ref}})
=\tau A'(\tau)-A(\tau)\), whose derivative is \(\tau A''(\tau)\ge 0\).

For (ii), \(\pi_{\mathbf{a}}^{\tau}\propto\pi_{\mathrm{ref}}
\exp(\sum_i\tau a_i r_i)\) is an exponential family with natural parameters
\(\tau a_i\) and sufficient statistics \(r_i\). Hence
\(\partial\,\mathbb{E}[r_j]/\partial(\tau a_i)=\operatorname{Cov}(r_i,r_j)\),
and the chain rule gives the claim. When \(\tau=\tau(\mathbf{a})\) depends on
\(\mathbf{a}\), the chain rule gives instead
\begin{align}
\frac{d\,\mathbb{E}_{\pi_{\mathbf{a}}^{\tau(\mathbf{a})}}[r_j]}{d a_i}
=\sum_k\operatorname{Cov}(r_k,r_j)\frac{\partial(\tau a_k)}{\partial a_i}
=\tau\operatorname{Cov}(r_i,r_j)
+\frac{\partial\tau}{\partial a_i}\operatorname{Cov}(r_{\mathbf{a}},r_j),
\end{align}
with covariances under \(\pi_{\mathbf{a}}^{\tau}\). For the default scale above
the floor,
\(\tau(\mathbf{a})=\gamma_{\max}\bar\gamma/(\kappa\zeta\sqrt{\mathbf{a}^{\top}\Sigma_c\mathbf{a}})\),
and thus \(\partial\tau/\partial a_i=-\tau(\Sigma_c\mathbf{a})_i/(\mathbf{a}^{\top}\Sigma_c\mathbf{a})\),
where \((\Sigma_c\mathbf{a})_i=\operatorname{Cov}_{\pi_{\mathrm{ref}}}(r_i,r_{\mathbf{a}})\).

For (iii), let \(F(\pi)=\sum_i a_i\mathbb{E}_{\pi}[r_i]
-\tau^{-1}\mathrm{KL}(\pi\,\|\,\pi_{\mathrm{ref}})\), which is the objective in
Eq.~\eqref{eq:klrl}. Suppose that \(\pi'\) dominates
\(\pi_{\mathbf{a}}^{\tau}\), i.e., it is no worse in every objective and
strictly better in at least one. If all \(a_i>0\), then
\(F(\pi')>F(\pi_{\mathbf{a}}^{\tau})\), which contradicts the maximality of
\(\pi_{\mathbf{a}}^{\tau}\). If some \(a_i=0\), a distribution strictly better
in every objective would still give \(F(\pi')>F(\pi_{\mathbf{a}}^{\tau})\),
which proves weak Pareto optimality.

\subsection{First-Order Trajectory of the Old Policy}
\label{app:trajectory}

\begin{proposition}[First-order trajectory of the old policy]
\label{prop:trajectory}
Consider the idealized iteration in which every iteration attains the optimum of
Eq.~\eqref{eq:anchored_opt}, the EMA acts on velocity fields,
\(v^{\mathrm{old},(0)}=v^{\mathrm{ref}}\), and forward consistency and the
conditions of Proposition~\ref{prop:normalization} hold. Then, to first order in
\(\tau\) and uniformly in the iteration count \(k\),
\begin{align}
\pi_{\mathrm{old}}^{z,(k)}(\cdot\mid c)\approx
\pi_{\mathbf{a}}^{\nu_k\tau(z,c)}(\cdot\mid c),
\qquad
\nu_k=1-\bar\eta^{\,k},
\qquad
\bar\eta:=\eta+\frac{1-\eta}{1+\kappa},
\label{eq:trajectory}
\end{align}
in the sense that their velocity fields agree up to \(O(\tau^2)\).
\end{proposition}

\begin{proof}[Proof]

Fix \(z\) and \(c\), write \(\tau=\tau(z,c)\), and let
\(C_0(x_t)=\operatorname{Cov}_{\pi_{\mathrm{ref}}}(r_{\mathbf{a}},x_0\mid x_t,c)\).
By Eq.~\eqref{eq:integral_rep}, for any \(u=O(\tau)\),
\begin{align}
v^{\pi_{\mathbf{a}}^{u}}
=
v^{\mathrm{ref}}
+
u\,\psi_t C_0
+
O(\tau^2).
\label{eq:first_order_tilt}
\end{align}
Suppose that \(v^{\mathrm{old},(k)}=v^{\mathrm{ref}}+\tau_k\psi_t C_0+O(\tau^2)\)
with \(\tau_k=O(\tau)\), which holds for \(k=0\) with \(\tau_0=0\). The image
distribution generated by \(v^{\mathrm{old},(k)}\) then equals
\(\pi_{\mathbf{a}}^{\tau_k}\) to first order, and its posterior covariance
equals \(C_0+O(\tau)\). Under the conditions of
Proposition~\ref{prop:normalization},
\(2\gamma\tilde\Delta^z=(\gamma/Z_c(\mathbf{a}))\psi_t\operatorname{Cov}(r_{\mathbf{a}},x_0\mid x_t)
=\kappa\tau\psi_t C_0+O(\tau^2)\), and Eq.~\eqref{eq:anchored_opt}
gives
\begin{align}
v_{\theta^*}
=
\frac{v^{\mathrm{old},(k)}+\kappa\tau\psi_t C_0+\kappa v^{\mathrm{ref}}}{1+\kappa}
+O(\tau^2)
=
v^{\mathrm{ref}}
+
\frac{\tau_k+\kappa\tau}{1+\kappa}\,\psi_t C_0
+O(\tau^2).
\end{align}
The EMA of velocity fields yields
\(v^{\mathrm{old},(k+1)}=v^{\mathrm{ref}}+\tau_{k+1}\psi_t C_0+O(\tau^2)\) with
\begin{align}
\tau_{k+1}
=
\eta\tau_k
+
(1-\eta)\frac{\tau_k+\kappa\tau}{1+\kappa}
=
\bar\eta\,\tau_k
+
(1-\bar\eta)\,\tau,
\qquad
1-\bar\eta
=
\frac{(1-\eta)\kappa}{1+\kappa}.
\end{align}
With \(\tau_0=0\), the solution is \(\tau_k=(1-\bar\eta^{\,k})\tau=\nu_k\tau\).
For a schedule \(\eta_k\), the same recursion with \(\bar\eta_k\) gives
\(\tau-\tau_{k+1}=\bar\eta_k(\tau-\tau_k)\), and hence
\(\nu_k=1-\prod_{j=0}^{k-1}\bar\eta_j\).
By Eq.~\eqref{eq:first_order_tilt} and forward consistency, the old policy at
iteration \(k\) agrees with \(\pi_{\mathbf{a}}^{\nu_k\tau}\) up to
\(O(\tau^2)\) in velocity. Since \(\bar\eta<1\), the \(O(\tau^2)\) errors
introduced at each iteration are contracted geometrically, and their
accumulation remains \(O(\tau^2)\) uniformly in \(k\).
\end{proof}

The progress factor \(\nu_k\) is shared by all control values and approaches
one geometrically with rate \(\bar\eta\) (Appendix~\ref{app:kappa}).

\paragraph{Exact convergence in the linear-Gaussian case.}
If \(\pi_{\mathrm{ref}}\) is Gaussian, \(r_{\mathbf{a}}\) is linear in \(x_0\),
the clipping is inactive, the group mean is replaced by the population mean,
and the solver is exact, the recursion above holds exactly for every \(\tau\).
The term \(\gamma\mathbb{E}[(2\tilde r_{\mathbf{a}}-1)\delta^z\mid x_t,c]\) is
then exactly the velocity change of the mean shift
\((\gamma/Z_c(\mathbf{a}))\operatorname{Cov}_{\pi_{\mathrm{ref}}}(x_0,r_{\mathbf{a}})\),
and the velocity field of a Gaussian is affine in its mean. Every iterate
therefore generates a Gaussian with the covariance of \(\pi_{\mathrm{ref}}\),
forward consistency holds at every iteration, and the old policy at iteration
\(k\) is \(\pi_{\mathbf{a}}^{\nu_k\tau}\). The iteration thus converges to
\(\pi_{\mathbf{a}}^{\tau}\) for every \(\bar\gamma\).

\subsection{Stationary Condition without Expansion}
\label{app:exact}

Proposition~\ref{prop:stationary} and Theorem~\ref{prop:tilt} use forward
consistency, and Theorem~\ref{prop:tilt} uses an expansion in \(\tau\). The
following statements use neither.

\begin{proposition}[Stationary condition without expansion]
\label{prop:exact}
Assume unlimited data and capacity, that every iteration attains the minimizer
of the expected loss, and that the iteration has a fixed point
\(v^\infty(\cdot;z)\). Let \(\pi^\infty\) be the distribution that
\(v^\infty\) generates with the sampler used in training. For the loss of
\cref{eq:loss_option1},
\begin{align}
\kappa\big(v^\infty-v^{\mathrm{ref}}\big)
=\gamma\,\mathbb{E}_{\pi^\infty}\big[(2\tilde r_{\mathbf{a}}-1)(v-v^\infty)\,\big|\,x_t,c\big].
\label{eq:exact_stationary}
\end{align}
For the self-normalized loss of \cref{eq:option2},
\cref{eq:exact_stationary} holds with the posterior reweighted by \(1/n\),
where \(n=n_+=n_-\) at the fixed point. For \(\xi\to0\), this weight is
proportional to \(1/m\) with \(m=\operatorname{mean}|v-v^\infty|\), except at
\(\bar\gamma=0\) without the lower bound, where it is constant. For both
losses, the following hold.
(i) At \(\bar\gamma=0\), \(v^\infty=v^{\mathrm{ref}}\) for every \(\mathbf{a}\).
(ii) If the clipping in \cref{eq:normalization} is inactive, the stationary
condition depends on the control and the hyperparameters only through
\(\mathbf{w}=\frac{G-1}{G}\,\tau(z,c)\,\mathbf{a}\), the natural parameter of the
tilted family \(\pi_{\mathrm{ref}}\exp(\mathbf{w}^\top\mathbf{r})\). It does not
depend on \(\omega(\bar\gamma)\), \(\bar\gamma_{\min}\), \(\eta\), or the
optimizer.
(iii) If \(\kappa=0\), the stationary condition does not depend on
\(\bar\gamma>0\).
(iv) If \(Z_c(\mathbf{a})\) is replaced by the within-group standard deviation
of \(r_{\mathbf{a}}\), then, for large groups, \(\mathbf{w}\) is divided by the
spread of \(r_{\mathbf{a}}\) under \(\pi^\infty\) instead of
\(\pi_{\mathrm{ref}}\), and thus depends on the stationary policy.
\end{proposition}

\begin{proof}
Eq.~\eqref{eq:general_min} does not use forward consistency
(Appendix~\ref{app:forward}). Adding the anchor as in Appendix~\ref{app:anchor}
gives \((1+\kappa)v_{\theta^*}=v^{\mathrm{old}}
+\gamma\mathbb{E}[(2\tilde r_{\mathbf{a}}-1)\delta^z\mid x_t,c]
+\kappa v^{\mathrm{ref}}\). Setting \(v^{\mathrm{old}}=v_{\theta^*}=v^\infty\)
gives \cref{eq:exact_stationary}. For the self-normalized loss,
\(\delta_\theta^z=0\) at a fixed point. Hence \(e_\pm=\mp\gamma\delta^z/\psi_t\),
and \(n_+=n_-=\bar n=:n\). Setting the output gradient of \cref{eq:option2} to
zero gives \cref{eq:exact_stationary} with the posterior reweighted by \(1/n\).
Here \(n=g|\psi_t|^{-1}m+\xi\), with \(g=\gamma\), or
\(g=\max(\gamma,\gamma_{\max}\bar\gamma_{\min})\) with the lower bound. For
\(g>0\) and \(\xi\to0\), the factor \(g|\psi_t|^{-1}\) does not depend on \(x_0\)
given \(x_t\) and cancels. Statement (i) follows from \(\gamma=0\). For (ii),
without clipping,
\(\gamma(2\tilde r_{\mathbf{a}}-1)=(\gamma/Z_c(\mathbf{a}))\mathbf{a}^\top(\mathbf{r}-\bar{\mathbf{r}})\).
The group mean satisfies
\(\mathbf{r}-\bar{\mathbf{r}}=\frac{G-1}{G}(\mathbf{r}-\bar{\mathbf{r}}_{-})\),
where the mean \(\bar{\mathbf{r}}_{-}\) of the other \(G-1\) samples is
independent of the sample and has expectation
\(\mathbb{E}_{\pi^\infty}[\mathbf{r}\mid c]\). Statements (iii) and (iv) follow
from \cref{eq:exact_stationary}.
\end{proof}

With forward consistency, \cref{eq:exact_stationary} reduces to
\cref{eq:stationary}. Without it, the term of Appendix~\ref{app:forward}
remains. With the default scale, \(\|\mathbf{w}\|_{\Sigma_c}
=\frac{G-1}{G}S\bar\gamma\) above the floor. The groups of \(G=8\) in our
experiments thus scale \(\tau\) by \(7/8\). The toy experiments center each
sample by the mean of the other samples, for which the factor is one. When the
clipping is active, \(\gamma_{\max}\) and \(\kappa\) still enter only through
\(\gamma_{\max}/\kappa\) for fixed \(\zeta\) and \(s_{\min}\). Normalizing
each reward by its own spread, as in ParetoSlider, gives
\(w_i=\gamma a_i/(\kappa\zeta s_i)\). With the reference spreads, this yields
\(\|\mathbf{w}\|_{\Sigma_c}=S\bar\gamma\sqrt{\mathbf{a}^\top R_c\mathbf{a}}\),
where \(R_c\) is the reward correlation matrix. It equals the default for a
one-hot \(\mathbf{a}\) and is smaller when \(\mathbf{a}\) mixes negatively
correlated rewards.

\subsection{Solution of the Stationary Condition at Every Strength}
\label{app:allstrength}

Theorem~\ref{prop:tilt} characterizes the stationary condition only to first
order in \(\tau\). In this section, we first show that this limitation cannot be
removed for the tilted distribution, since its residual is the gradient of a
posterior KL divergence. Then, we show that the stationary condition has a
closed-form solution at every strength when its conditional expectation is taken
along the reverse diffusion of the model. Throughout, we fix \(c\) and \(z\),
omit \(c\) from the notation, and write \(r=r_{\mathbf{a}}\),
\(\tau=\tau(z,c)\), and
\(A(u)=\log\mathbb{E}_{\pi_{\mathrm{ref}}}[e^{ur}]\).

\paragraph{Exact residual of Theorem~\ref{prop:tilt}.}
Let \(A_{x_t}(u)=\log\mathbb{E}_{\pi_{\mathrm{ref}}}[e^{ur}\mid x_t]\) be the
log-partition function of the tilted posterior \(p^u(\cdot\mid x_t)\) of
Appendix~\ref{app:tilt}. The computation of Appendix~\ref{app:tweedie} gives
\(\nabla_{x_t}\mathbb{E}_{\pi}[f\mid x_t]=(\alpha_t/\sigma_t^2)
\operatorname{Cov}_{\pi}(f,x_0\mid x_t)\) for every distribution \(\pi\) and
every integrable \(f(x_0)\). With \(\pi=\pi_{\mathrm{ref}}\) and \(f=e^{ur}\),
it yields \(\nabla_{x_t}A_{x_t}(u)=(\alpha_t/\sigma_t^2)(m_u-m_0)\), and hence
\begin{align}
v^{\pi_{\mathbf{a}}^{u}}-v^{\mathrm{ref}}
=\frac{\psi_t\sigma_t^2}{\alpha_t}\nabla_{x_t}A_{x_t}(u).
\label{eq:tilt_guidance}
\end{align}
Similarly, with \(\pi=\pi_{\mathbf{a}}^{\tau}\) and \(f=r\), it yields
\(\psi_t\operatorname{Cov}_\tau(r,x_0\mid x_t)
=(\psi_t\sigma_t^2/\alpha_t)\nabla_{x_t}\partial_\tau A_{x_t}(\tau)\). Since
\(\mathrm{KL}(p^\tau(\cdot\mid x_t)\,\|\,p_{\mathrm{ref}}(\cdot\mid x_t))
=\tau\partial_\tau A_{x_t}(\tau)-A_{x_t}(\tau)\), the residual of
Theorem~\ref{prop:tilt} is
\begin{align}
R_\tau=-\frac{\psi_t\sigma_t^2}{\alpha_t}\nabla_{x_t}
\mathrm{KL}\big(p^\tau(\cdot\mid x_t)\,\|\,p_{\mathrm{ref}}(\cdot\mid x_t)\big).
\label{eq:exact_residual}
\end{align}
The stationary condition thus keeps the part of the guidance toward
\(\pi_{\mathbf{a}}^{\tau}\) that raises the posterior expected reward and drops
the gradient of the KL divergence of the tilted posterior. Consequently, the
residual vanishes only if this divergence does not depend on \(x_t\), as in the
linear-Gaussian case.

Moreover, \(\pi_{\mathbf{a}}^{\tau}\) is the only candidate for a
forward-consistent solution. Suppose that \(v^\infty\) is the optimal velocity
field of \(\pi^\infty\), and let \(q_t\) and \(p_t\) be the distributions of
\(x_t\) under \(\pi^\infty\) and \(\pi_{\mathrm{ref}}\). Then
\(v^\infty-v^{\mathrm{ref}}
=(\psi_t\sigma_t^2/\alpha_t)\nabla_{x_t}\log(q_t/p_t)\), and
Eq.~\eqref{eq:stationary_tau} becomes
\(\nabla_{x_t}\log(q_t/p_t)=\tau\nabla_{x_t}\mathbb{E}_{\pi^\infty}[r\mid x_t]\)
for every \(t\). Letting \(t\to0\) gives
\(\pi^\infty\propto\pi_{\mathrm{ref}}e^{\tau r}\). Hence, when
\(R_\tau\neq0\), no velocity field satisfies both
Eq.~\eqref{eq:stationary_tau} and forward consistency. The conditional
expectation in the stationary condition then depends on how \(x_0\) and \(x_t\)
are coupled. Training couples them by adding noise to the samples of an ODE
sampler (\cref{prop:exact}), for which we have no closed form. In the following,
we instead couple them by the reverse diffusion of the model. Both couplings
give the posterior of Eq.~\eqref{eq:stationary_tau} whenever forward consistency
holds.

\paragraph{Trajectory form of the stationary condition.}
The forward process \(x_t=\alpha_tx_0+\sigma_t\epsilon\) has the marginals of
the linear diffusion \(dx_t=f_tx_t\,dt+g_t\,dw_t\) with
\(f_t=\dot\alpha_t/\alpha_t\) and \(g_t^2=-2\psi_t\sigma_t^2/\alpha_t\)
\citep{song2021score}. For the linear interpolation, \(g_t^2=2t/(1-t)\). For a
velocity field \(v\), we define its \emph{reverse diffusion} as the process
that starts from \(X_1\sim\mathcal{N}(0,I)\) and runs backward in time as
\begin{align}
dX_t=\big[2v(X_t,t)-f_tX_t\big]dt+g_t\,d\bar w_t,
\label{eq:reverse_diffusion}
\end{align}
where \(\bar w\) is a Brownian motion in reverse time. When \(v\) is the optimal
velocity field of a distribution \(\pi\), this process is the time reversal of
the forward process started from \(\pi\) \citep{song2021score}, which is the
memoryless process of \citet{domingoenrich2025adjoint}. In this case, the pair
\((X_0,X_t)\) has the law of \((x_0,x_t)\) with \(x_0\sim\pi\), and
conditional expectations given \(X_t\) are the posterior expectations used so
far.

By Appendix~\ref{app:guidance_interp}, Eq.~\eqref{eq:stationary_tau} reads
\(v^\infty=v^{\mathrm{ref}}+\tau(\psi_t\sigma_t^2/\alpha_t)
\nabla_{x_t}\mathbb{E}_{\pi^\infty}[r\mid x_t]\). We consider this condition
with the conditional expectation taken along the reverse diffusion of
\(v^\infty\) itself,
\begin{align}
v^\infty(x,t)&=v^{\mathrm{ref}}(x,t)
+\tau\frac{\psi_t\sigma_t^2}{\alpha_t}\nabla_x\rho^\infty(x,t),
\nonumber\\
\rho^\infty(x,t)&:=\mathbb{E}^\infty\big[r(X_0)\mid X_t=x\big],
\label{eq:stationary_traj}
\end{align}
where \(\mathbb{E}^\infty\) denotes the expectation under the reverse diffusion
of \(v^\infty\), and \(\pi^\infty\) denotes the distribution of \(X_0\) under
it. Eq.~\eqref{eq:stationary_traj} states that the stationary velocity field is
the reference velocity field guided by the gradient of the expected reward that
the guided model itself attains. This trajectory form is an idealization of
Eq.~\eqref{eq:stationary_tau}, with which it coincides whenever \(v^\infty\) is
forward consistent.

\begin{theorem}[Solution of the stationary condition at every strength]
\label{thm:allstrength}
Assume that \(v^{\mathrm{ref}}\) is the optimal velocity field of
\(\pi_{\mathrm{ref}}\), that \(r_{\mathbf{a}}\) takes values in \([0,1]\), and
that the reverse diffusions below are well posed and regular enough for
It\^o's formula and Girsanov's theorem. For every \(\tau>0\), the following
hold.

\noindent(i) Eq.~\eqref{eq:stationary_traj} is solved by
\begin{align}
\rho^\infty(x,t)
&=\frac{1}{2\tau}\log\mathbb{E}_{\pi_{\mathrm{ref}}}
\big[e^{2\tau r_{\mathbf{a}}}\mid x_t=x\big],
\nonumber\\
v^\infty&=\frac12\Big(v^{\mathrm{ref}}+v^{\pi_{\mathbf{a}}^{2\tau}}\Big),
\label{eq:allstrength_solution}
\end{align}
and every solution with a twice continuously differentiable \(\rho^\infty\)
has this form.

\noindent(ii) The expected weighted reward of this solution is
\begin{align}
\mathbb{E}_{\pi^\infty}[r_{\mathbf{a}}]
=\frac{A(2\tau)}{2\tau}
=\frac{1}{2\tau}\int_0^{2\tau}
\mathbb{E}_{\pi_{\mathbf{a}}^{u}}[r_{\mathbf{a}}]\,du.
\label{eq:allstrength_reward}
\end{align}
It is nondecreasing in \(\tau\) and tends to
\(\mathbb{E}_{\pi_{\mathrm{ref}}}[r_{\mathbf{a}}]\) as \(\tau\to0\). With
\(r^*\) the essential supremum of \(r_{\mathbf{a}}\) under
\(\pi_{\mathrm{ref}}\), it satisfies
\(r^*-\mathbb{E}_{\pi^\infty}[r_{\mathbf{a}}]\le\epsilon
+\frac{1}{2\tau}\log\big(1/\pi_{\mathrm{ref}}(r_{\mathbf{a}}\ge r^*-\epsilon)\big)\)
for every \(\epsilon>0\).

\noindent(iii) The solution stays close to the reference model in the sense that
\(\mathrm{KL}(\pi^\infty\,\|\,\pi_{\mathrm{ref}})
\le\frac{\tau^2}{2}\operatorname{Var}_{\pi^\infty}(r_{\mathbf{a}})
\le\frac{\tau^2}{8}\).

\noindent(iv) With \(c_\tau:=\exp\big(A(\tau)-\frac12A(2\tau)\big)\in(0,1]\),
the solution satisfies \(\pi^\infty\ge c_\tau\,\pi_{\mathbf{a}}^{\tau}\), and
hence the total variation distance satisfies
\(\mathrm{TV}(\pi^\infty,\pi_{\mathbf{a}}^{\tau})\le1-c_\tau
=\frac{\tau^2}{2}\operatorname{Var}_{\pi_{\mathrm{ref}}}(r_{\mathbf{a}})+O(\tau^3)\).
\end{theorem}

\paragraph{Interpretation.}
By (i), the velocity field of the solution is the average of the reference
velocity field and that of the tilted distribution at twice the inverse
temperature. By (ii), its expected weighted reward is that of the tilted family
averaged over inverse temperatures from \(0\) to \(2\tau\). The solution
therefore agrees with \(\pi_{\mathbf{a}}^{\tau}\) for small \(\tau\), where
\(A(2\tau)/(2\tau)-A'(\tau)=\tau^2A'''(0)/6+O(\tau^3)\) and (iv) bounds the
distance, which is consistent with Theorem~\ref{prop:tilt}. Outside the assumption
\(r_{\mathbf{a}}\in[0,1]\), if \((r_{\mathbf{a}},x_0)\) is jointly Gaussian
under \(\pi_{\mathrm{ref}}\), then
\(v^{\pi_{\mathbf{a}}^{u}}-v^{\mathrm{ref}}\) is linear in \(u\), and
Eq.~\eqref{eq:allstrength_solution} gives
\(v^\infty=v^{\pi_{\mathbf{a}}^{\tau}}\) at every strength.

For large \(\tau\), the solution differs from \(\pi_{\mathbf{a}}^{\tau}\) in
general. By (ii), the expected weighted reward still rises monotonically
with \(\bar\gamma\), and its gap to the maximum \(r^*\) vanishes as
\(\bar\gamma\) grows. By Markov's inequality,
\(\pi^\infty(r_{\mathbf{a}}\le r^*-\delta)
\le(r^*-A(2\tau)/(2\tau))/\delta\) for every \(\delta>0\). The solution thus
concentrates on the maximizers of the weighted reward as \(\bar\gamma\) grows.
Since these maximizers change with \(\mathbf{a}\), we expect the transition
along \(\mathbf{a}\) to sharpen. When the variance of \(r_{\mathbf{a}}\)
decreases along the tilted family, \(A'\) is concave, and the average in
Eq.~\eqref{eq:allstrength_reward} is at most
\(\mathbb{E}_{\pi_{\mathbf{a}}^{\tau}}[r_{\mathbf{a}}]\). The solution then
undershoots the tilted family, as the implicit Euler interpretation of
Appendix~\ref{app:tilt_disc} predicts. For a reward that equals one with
probability \(p\) under \(\pi_{\mathrm{ref}}\) and zero otherwise,
Eq.~\eqref{eq:allstrength_reward} gives the success probability
\(\log(1-p+pe^{2\tau})/(2\tau)\).

\paragraph{Relation to training.}
Like Theorem~\ref{prop:tilt}, Theorem~\ref{thm:allstrength} does not show that
training reaches the solution, which would require a stability analysis. Two
differences from training also remain. First, training generates \(x_0\) with an
ODE sampler and adds noise to it, which agrees with the reverse diffusion only
under forward consistency. For the same reason, an ODE sampler with
\(v^\infty\), which we use in all experiments, does not generate
\(\pi^\infty\) in general. Second, Eq.~\eqref{eq:stationary_traj} inherits the
conditions of Eq.~\eqref{eq:stationary_tau}, namely large groups, inactive
clipping, and the unnormalized loss. We therefore compare the solution with
trained models in the toy experiments, where
Eq.~\eqref{eq:allstrength_reward} can be evaluated without any fitted parameter
(Table~\ref{tab:toy_gain}).

\begin{proof}
For a velocity field \(v\) and a function \(h(x,t)\), let
\begin{align}
\mathcal{G}^vh:=-\partial_th-\big(2v-f_tx\big)^{\top}\nabla_xh
+\frac{g_t^2}{2}\Delta_xh.
\end{align}
By It\^o's formula, \(h(X_t,t)\) is a local martingale in the direction of
generation under the reverse diffusion of \(v\) if and only if
\(\mathcal{G}^vh=0\). We write \(\mathbb{P}^{\mathrm{ref}}\) and
\(\mathbb{P}^\infty\) for the laws of the reverse diffusions of
\(v^{\mathrm{ref}}\) and \(v^\infty\), and use
\(\psi_t\sigma_t^2/\alpha_t=-g_t^2/2\).

\emph{Statement (i).} Let \((v^\infty,\rho^\infty)\) solve
Eq.~\eqref{eq:stationary_traj}. By its definition, \(\rho^\infty(X_t,t)\) is a
martingale under \(\mathbb{P}^\infty\), and thus
\(\mathcal{G}^{v^\infty}\rho^\infty=0\). Since
\(2v^\infty=2v^{\mathrm{ref}}-\tau g_t^2\nabla_x\rho^\infty\), this equation
reads
\begin{align}
\mathcal{G}^{v^{\mathrm{ref}}}\rho^\infty
+\tau g_t^2\|\nabla_x\rho^\infty\|^2=0.
\label{eq:allstrength_hjb}
\end{align}
The quadratic term is removed by the transformation
\(\varphi:=e^{2\tau\rho^\infty}\), for which
\(\mathcal{G}^{v^{\mathrm{ref}}}\varphi
=2\tau\varphi\big(\mathcal{G}^{v^{\mathrm{ref}}}\rho^\infty
+\tau g_t^2\|\nabla_x\rho^\infty\|^2\big)=0\). Since \(\rho^\infty\in[0,1]\),
\(\varphi(X_t,t)\) is a bounded martingale under \(\mathbb{P}^{\mathrm{ref}}\)
with \(\varphi(X_0,0)=e^{2\tau r(X_0)}\). Under
\(\mathbb{P}^{\mathrm{ref}}\), the pair \((X_0,X_t)\) has the law of
\((x_0,x_t)\) with \(x_0\sim\pi_{\mathrm{ref}}\), and therefore
\(\varphi(x,t)=\mathbb{E}_{\pi_{\mathrm{ref}}}[e^{2\tau r}\mid x_t=x]\), which
proves the uniqueness. Conversely, define \(\varphi\) by this conditional
expectation, \(\rho^\infty:=\log\varphi/(2\tau)\), and \(v^\infty\) by the
first line of Eq.~\eqref{eq:stationary_traj}. Then \(\varphi(X_t,t)\) is a
martingale under \(\mathbb{P}^{\mathrm{ref}}\), the computation above gives
\(\mathcal{G}^{v^\infty}\rho^\infty=0\), and \(\rho^\infty(X_t,t)\) is a bounded
martingale under \(\mathbb{P}^\infty\) with \(\rho^\infty(X_0,0)=r(X_0)\).
Hence, \(\rho^\infty(x,t)=\mathbb{E}^\infty[r(X_0)\mid X_t=x]\), and
Eq.~\eqref{eq:stationary_traj} holds. Finally,
\(\rho^\infty=A_{x_t}(2\tau)/(2\tau)\), and Eq.~\eqref{eq:tilt_guidance} with
\(u=2\tau\) gives
\(\tau(\psi_t\sigma_t^2/\alpha_t)\nabla_x\rho^\infty
=\frac12(v^{\pi_{\mathbf{a}}^{2\tau}}-v^{\mathrm{ref}})\).

\emph{Statement (ii).} Since \(\rho^\infty(X_t,t)\) is a martingale under
\(\mathbb{P}^\infty\),
\(\mathbb{E}_{\pi^\infty}[r]=\mathbb{E}^\infty[\rho^\infty(X_1,1)]\). At
\(t=1\), \(x_1\) is independent of \(x_0\) under the forward process, and thus
\(\rho^\infty(\cdot,1)=A(2\tau)/(2\tau)\). The integral form follows from
\(A(0)=0\) and \(A'(u)=\mathbb{E}_{\pi_{\mathbf{a}}^{u}}[r]\)
(Appendix~\ref{app:tilt_properties}). The same appendix gives
\(\frac{d}{du}\big(A(u)/u\big)=\big(uA'(u)-A(u)\big)/u^2
=\mathrm{KL}(\pi_{\mathbf{a}}^{u}\,\|\,\pi_{\mathrm{ref}})/u^2\ge0\), and
\(A(u)/u\to A'(0)\) as \(u\to0\). The last bound follows from
\(e^{A(2\tau)}\ge\pi_{\mathrm{ref}}(r\ge r^*-\epsilon)\,e^{2\tau(r^*-\epsilon)}\).

\emph{Statements (iii) and (iv).} The two reverse diffusions share the initial
distribution and the diffusion coefficient, and their drifts differ by
\(\tau g_t^2\nabla_x\rho^\infty\). By Girsanov's theorem,
\begin{align}
\log\frac{d\mathbb{P}^\infty}{d\mathbb{P}^{\mathrm{ref}}}
=\tau\int g_t\nabla_x\rho^\infty\cdot d\bar w_t
-\frac{\tau^2}{2}\int_0^1g_t^2\|\nabla_x\rho^\infty\|^2\,dt,
\end{align}
where \(\bar w\) is the Brownian motion of \(\mathbb{P}^{\mathrm{ref}}\) and
the integrals run over the trajectory. By It\^o's formula and
Eq.~\eqref{eq:allstrength_hjb}, the stochastic integral equals
\(\rho^\infty(X_0,0)-\rho^\infty(X_1,1)
+\tau\int_0^1g_t^2\|\nabla_x\rho^\infty\|^2\,dt\), and therefore
\begin{align}
\log\frac{d\mathbb{P}^\infty}{d\mathbb{P}^{\mathrm{ref}}}
=\tau\Big(r(X_0)-\frac{A(2\tau)}{2\tau}\Big)
+\frac{\tau^2}{2}\int_0^1g_t^2\|\nabla_x\rho^\infty\|^2\,dt.
\label{eq:allstrength_density}
\end{align}
Taking the expectation under \(\mathbb{P}^\infty\) and using (ii) gives
\(\mathrm{KL}(\mathbb{P}^\infty\,\|\,\mathbb{P}^{\mathrm{ref}})
=\frac{\tau^2}{2}\mathbb{E}^\infty\int_0^1g_t^2\|\nabla_x\rho^\infty\|^2\,dt\).
The integrand is the quadratic variation rate of the martingale
\(\rho^\infty(X_t,t)\) under \(\mathbb{P}^\infty\), which runs from the constant
\(\rho^\infty(\cdot,1)\) to \(r(X_0)\). The expectation of the integral is
therefore \(\operatorname{Var}_{\pi^\infty}(r)\), which is at most \(1/4\). Since
\(\pi^\infty\) and \(\pi_{\mathrm{ref}}\) are the distributions of \(X_0\) under
the two laws, the data processing inequality gives (iii). For (iv), the last
term of Eq.~\eqref{eq:allstrength_density} is nonnegative. Taking the
conditional expectation of the density given \(X_0\) under
\(\mathbb{P}^{\mathrm{ref}}\) thus gives
\(d\pi^\infty/d\pi_{\mathrm{ref}}\ge e^{\tau r-A(2\tau)/2}
=c_\tau\,d\pi_{\mathbf{a}}^{\tau}/d\pi_{\mathrm{ref}}\). The constant satisfies
\(c_\tau\le1\) since \(A\) is convex with \(A(0)=0\). Writing
\(\pi^\infty=c_\tau\pi_{\mathbf{a}}^{\tau}+(1-c_\tau)\nu\) with a probability
distribution \(\nu\) gives the bound on the total variation distance, and
\(A(\tau)-\frac12A(2\tau)=-\frac{\tau^2}{2}A''(0)+O(\tau^3)\) gives its
expansion.
\end{proof}

\end{document}